\documentclass[12pt]{amsart}
\usepackage{amsbsy,amssymb,amsmath,amsthm,amscd,amsfonts,latexsym,amstext,delarray,
amsmath,graphicx} 
\usepackage{qtree}
\usepackage[margin=.8in]{geometry}
\usepackage{color}
\usepackage[all]{xy}
\usepackage{tipa}

\newtheorem{thm}{Theorem}[section]
\newtheorem{prop}[thm]{Proposition}
\newtheorem{cor}[thm]{Corollary}
\newtheorem{lem}[thm]{Lemma}
\newtheorem{conj}[thm]{Conjecture}
\newtheorem{defn}[thm]{Definition}
\newtheorem{rem}[thm]{Remark}
\newtheorem{ex}[thm]{Example}

\usepackage[normalem]{ulem}

\usepackage[]{mdframed}

\usepackage{bigstrut}

\usepackage[utf8]{inputenc}
\usepackage{graphicx,hyperref}
\usepackage{subfiles}
\usepackage{wrapfig}
\usepackage{amsmath}
\usepackage{amssymb}
\usepackage{paracol}
\usepackage{multicol}
\usepackage{adjustbox}
\usepackage[inkscapeformat=png]{svg}

\usepackage[square,numbers]{natbib}
\usepackage[utf8]{inputenc}
\usepackage{xcolor}
\usepackage{soul}
\usepackage{tikz}
\usepackage{latexsym,amscd,amssymb,epsfig}
\usepackage{caption}
\usepackage{pgfplots}
\usepackage{pgfplotstable}
\pgfplotsset{compat=1.7}
\calclayout
\usetikzlibrary{calc}
\usetikzlibrary {positioning}
\usepackage[linguistics]{forest}
\usepackage{bbm}
\usepackage{mathtools}
\forestset{
  nice empty nodes/.style={
    for tree={calign=fixed edge angles, calign angle=50},
    delay={where content={}{shape=coordinate,
    for current and siblings={anchor=north}}{}}
  }
}

\numberwithin{equation}{section}

\def\F{{\mathbb F}}

\def\Z{{\mathbb Z}}
\def\N{{\mathbb N}}
\def\R{{\mathbb R}}
\def\C{{\mathbb C}}

\def\cE{{\mathcal E}}

\def\cI{{\mathcal I}}

\def\cK{{\mathcal K}}
\def\cL{{\mathcal L}}
\def\cM{{\mathcal M}}

\def\cO{{\mathcal O}}
\def\cP{{\mathcal P}}

\def\cS{{\mathcal S}}

\def\cV{{\mathcal V}}
\def\cW{{\mathcal W}}

\def\bI{{\mathbb I}}

\def\fM{{\mathfrak M}}
\def\fT{{\mathfrak T}}
\def\fF{{\mathfrak F}}

\def\fB{{\mathfrak B}}

\def\fL{{\mathfrak L}}
\def\fH{{\mathfrak H}}
\def\fs{{\mathfrak s}}
\def\fv{{\mathfrak v}}

\title[Externalization: Morphosyntax]{Externalization: spectral encoding of morphosyntax, parameter setting, and vocabulary insertion}
\author{Isabella Senturia and Matilde Marcolli}
\date{\today}

\address{Department of Linguistics, 
Yale University, New Haven, CT 06511, USA}
\email{isabella.senturia@yale.edu}

\address{Department of Mathematics and Department of Computing and Mathematical Sciences, 
California Institute of Technology, Pasadena, CA 91125, USA}
\email{matilde@caltech.edu}

\begin{document}

\begin{abstract}
This paper develops some aspects of Externalization within the mathematical model of Minimalism
in generative linguistics, where Externalization is broadly understood as the bridge between the
universal core mechanism of structure formation (Merge action on workspaces) to language specific
parametric filtering, planarization, and vocabulary insertion. We encode the syntactic and morphological
objects, through spectral graph theory applied to the leaf-distance-matrix (for the syntactic case) and 
vertex-distance-matrix (for the morphological case), as points in Euclidean spaces, so that the filtering by syntactic
and morphological parameters can be implemented as separation of points via hyperplane arrangements.
In order to incorporate word-order parameters in syntax and ordering of morphemes in morphology,
we use the sign structure of the spectrum to also encode choices of planar structures. The tree-size
limits to the faithfulness of the spectral embedding are compatible with reasonable bounds on the 
size of typical structures needed for setting parameters by positive examples in a learning process. 
We use our previous model of the syntax-morphology interface as a way of modeling the combined
filtering action of syntactic, morphological, and morphosyntactic parameters and vocabulary insertion
as a morphology-vocabulary correspondence in Externalization, compatible with a refinement
of the syntax-morphology correspondence described in our previous work. 
\end{abstract}
\maketitle

\setcounter{tocdepth}{3}
\tableofcontents

\section{Introduction}\label{IntroSec}

We develop aspects of a mathematical model of Externalization, within the framework of the
mathematical formulation of Merge and the Minimalism introduced by the second author,
Chomsky and Berwick, \cite{marcolli_mathematical_2024}.
The results obtained in this paper and the overall approach to modeling Externalization are developed in parallel 
with a companion paper on Externalization, by the second author, Huijbregts, and Berwick, \cite{marcolli-huijbregts_berwick} though this paper 
can be read independently and crucially relies on our previous work on morphosyntax, \cite{senturia_algebraic_2025}.
In particular, we focus primarily on filtering via syntactic, morphological, and morphosyntactic parameters, 
and on vocabulary insertion. We also discuss some aspects of planarization (word order).
We first discuss filtering by parameters of the morphosyntactic 
trees, in the mathematical formulation we developed in our previous work. 
In this approach to Externalization, one
can mathematically formalize parameter setting as a problem of learning
an arrangement of separating hyperplanes, using spectral encoding of
syntactic trees. We show that the leaves distance matrix provides the
most suitable linear algebra encoding of syntactic trees and that the
encoding can be extended to morphological trees, under a reasonable
linguistic assumption on the size of the morphological data. 
In particular, we present a procedure for evaluating morphological and syntactic 
parameters based on deconstructing via the contraction form of the coproduct 
$\Delta^c$ the morphosyntactic trees into a syntactic tree $T\in \mathcal{SO}$ 
and a morphological forest $F=M_1\sqcup \cdots \sqcup M_{\# L(T)}$ comprised of morphological 
trees $M_\ell \in \mathcal{MO}$ at the leaves of $T$. Then, by encoding via their spectra the
 syntactic tree and morphological forest as vectors in separate Euclidean spaces, 
 evaluation on their respective syntactic and morphological 
 parameters is reduced to a learnable problem of separating hyperplanes. 
 We discuss how morphosyntactic parameters are implemented through the
 morphosyntactic correspondence $\Gamma_{SM}$.
 With respect to Vocabulary Insertion, a language-dependent correspondence 
 $\Gamma_{SMV}$ operates as matching algorithm for vocabulary items to morphological structures
 and the set $\cS\cO_0$ of abstract lexical data and syntactic features. 
 The operadic insertions $\gamma_{\cS\cO,\cM\cO}$ that describe the consistent matching of
 syntactic and  morphological data in morphosyntactic objects induces a similar insertion
 for vocabulary items that gives rise to the externalization-ready language-specific filtered 
 and planarized syntactic objects.
We also discuss planarization (word order structures) in terms of how to accommodate
 different rules for word order in syntax and morpheme-ordering. 
  A more extensive discussion of planarization is in the companion
 Externalization paper \cite{marcolli-huijbregts_berwick}.

\subsection{Mathematical Minimalism, Externalization and parameters}

The program to mathematically model the language faculty is comprised of a series of components. The set of
{\em syntactic objects} (full, binary, rooted, nonplanar, undirected trees whose internal vertices are unlabeled 
and whose leaves are labeled with lexical items and syntactic features) is structured as the
free non-associative commutative magma generated by the finite set of lexical items and syntactic features.
The set of {\em workspaces} (forests whose components are syntactic objects) is structured as the free associative
commutative monoid generated by the syntactic objects. 
The {\em linear span of workspaces} is structured as the free commmutative associative algebra
generated as a vector space by the workspaces and as an algebra by the syntactic objects. It has a
grading by number of leaves. It also carries a {\em Hopf algebra} structure where the coproduct 
accounts for the extraction of accessible terms that is necessary to model Merge compatibly with
the idea of a copy theory of movement. The {\em Merge action} on workspaces is realized as a 
Hopf algebra Markov chain on this Hopf algebra of workspaces. 
Some aspects of this model are outlined here in Section \ref{sec:syntax}, but 
see \cite{marcolli_mathematical_2024} for a full description of the system.

With the goal of a complete mathematical characterization of the language faculty, the question 
of parameter learnability within the larger process of Externalization must be addressed. A
preliminary discussion of Externalization and parameters was included in Chapter~1 of 
\cite{marcolli_mathematical_2024}. The goal of this paper and the companion paper
\cite{marcolli-huijbregts_berwick} is to build on the formulation outlined there and address
further important aspects, such as mechanisms for parameter setting and learnability,
a geometric formulation of parameters in terms of hyperplane arrangements, how to
account for the respective roles of syntactic, morphological, and morphosyntactic data 
in parametric variation, and how to optimize the use of spectral data of syntactic objects
to model parameter setting. 

\subsubsection{Morphology}
Morphology and the morphology-syntax interface, within this mathematical model of Minimalism, is described in \cite{senturia_algebraic_2025}. The formulation of morphology and its interaction with syntax 
begins by generating morphological structures, 
whose internal nodes are labeled with feature bundles and whose leaves house individual morphological features, 
in workspaces that are separate but mathematically-related to those of syntactic structures. 
The morphosyntax interface associates these morphological structures to the leaves of the syntactic objects via a correspondence. The resultant morphosyntactic objects have the mathematical structure of an 
{\em algebra over an operad} and a {\em correspondence between algebras over an operad}. 
After undergoing Agree (for which a mathematical formalization will be addressed in future work), 
the structures become language-dependent as vocabulary insertion and planarization take place in
Externalization, so that the resulting morphosyntactic structures have a set of features at the leaves
(morphemes, lexical items, morphological and syntactic features), endowed with a fixed linear order. 
In addition to the assignment of (language dependent) linear order, 
the language-dependent morphosyntactic structures must also be externalized via a filtering 
process based on the language-specific values of other syntactic, morphological and morphosyntactic 
parameters, not directly connected to word order structure. These filters select, among all the
possible structured freely formed by Merge and its interaction with morphology, those that are
viable within individual languages, that have their own morphosyntactic, phonological, and semantic constraints.

\subsubsection{Parameters}
Parameters encode cross-linguistic observable differences by characterizing various dimensions of syntactic and morphological variation at levels as low as features or morphemes or as high as phrases or movement constraints. 
Part of the difficulty in formulating the linguistic problem of parameter-setting and learnability lies in the deeply interconnected nature of parameters---many of the known parameters are tied to others, so that a particular 
valuation in a language of one given parameter can affect the valuations of multiple other parameters.
Specific logical relationships between parameters have been represented through Boolean implications 
in previous work of Longobardi and collaborators, such as \cite{crisma_what_2025}. Additional relations are
detectable through various mathematical methods of data analysis, see for instance \cite{port_karidi_marcolli-2022}.

In addition to the problem of relations between parameters, a full list of syntactic parameters is not known,
and not even an a priori theoretical bound on a sufficient number has been obtained so far. 
In fact, one of the new results of the model of Externalization we discuss in this paper and in its companion 
paper \cite{marcolli-huijbregts_berwick} is a theoretical upper bound on the number of parameters. 
Although far from being a sharp bound, this shows that there are a priori mathematical constraints 
on how large the number of parameters can grow as a function of the number of features.  It is a significant
theoretical step to have a priori structural bounds on the number of parameters, even though these bounds
are not sharp. This is discussed more at length in \cite{marcolli-huijbregts_berwick}. 

While the list of known (morpho)syntactic parameters can seem very extensive (see for example the hierarchies of parameters described in \cite{roberts_parameter_2019}), the high level of interdependency of many of these parameters means that the number of individual independent parameters can be greatly reduced after removing parameters which are entirely dependent on others, for instance those parameters which can be expressed solely in terms of other 
parameters through Boolean relations. This analysis has been done in \cite{ceolin_2021} in the case of the
Longobardi's LanGeLin collaboration dataset of $94$ syntactic parameters (recorded across $58$ languages), 
showing that only $13$ of these parameters are truly independent. 
Such a large drop in dimensionality is consistent with dimensionality drops for syntactic parameters observed 
via methods of topological data analysis in \cite{port_karidi_marcolli-2022}. In principle there may be additiona
relations between parameters, detectable through data analysis methods, but not expressed by a direct
Boolean relation between them: Boolean functions may be related not just directly through identities of
Boolean algebra, but by other more subtle relation (like Fourier analysis, mutual information relations, relations
from geometry over $\F_2$, etc.) These are all reasons why, in an approach that directly aims at tackling relations
between parameters, the problem of obtaining a complete description of a set of independent variables and
its geometry isn extremely complicated. 

In this work we consider parameters to be binary, meaning that parameter setting for a language $\cL$ (which parameters $\cL$ does and does not conform to), over the set of all parameters $\mathcal{P}$, can be represented as a vector $v=v_\cL \in \mathbb{F}^{|\mathcal{P}|}$, where $\mathbb{F} = \{0,1\}$. The $i^{th}$ entry $v_i\in v$ is $1$ if $\cL$ adheres to parameter $p_i \in \mathcal{P}$ (meaning that $p_i$ is expressed in $\cL$) and $0$ otherwise. The ability to embed parameter configurations of specific languages within vector spaces has enabled the topological, algebraic, geometric, and  complexity-theoretical analysis of syntactic parameters via these binary vectors (see \citealp{marcolli_syntactic_2016,shu_syntactic_2017,park_prevalence_2017,shu_phylogenetics_2017}, among others).

A ternary ``underfined" state is used in the LanGeLin
data of syntactic parameters, to capture the cases where the entailment via Boolean relations can render 
a parameter undefined as effect of the value of other parameters. However, the binary hypothesis is justified here, 
since the method we implement for parameter setting is aimed at capturing the case of independent
parameters for which binary values suffice, or equivalently $\pm$ values for expressed or not expressed.

\subsubsection{Word order parameters}

We momentarily focus here only on the case of syntactic objects (rather than morphological and
morphosyntactic) in discussing word order, although a similar question of ``linearization" (planar
embedding of the tree structure) applies to morphological trees and to morphosyntactic trees. We
will return to discuss how planarization behaves at these different levels. For now we consider 
syntactic objects $T \in \cS\cO=\fT_{\cS\cO_0}$, that is, non-planar full binary rooted trees with
leaves decorated by lexical items and syntactic features in a finite set $\cS\cO_0$. 
We make an important distinction here between {\em word order parameters}, namely parameters that
set rules for planarization of the non-planar syntactic objects and consequently of linear ordering
of the lexical items at the leaves, and other parameters that do not involve word order. 
An example of word order parameters would be {\em head directionality}, while an example of other
parameters would be {\em pro-drop}. Note that here we use the term ``word order parameters" strictly
to denote those parameters that affect the assignment of planarization of nonplanar trees, and
we do not include parameters that affect word order only as an indirect consequence.
In this sense, for instance, we would not regard {\em wh in situ} as a word order
parameter, because it has the effect of limiting movement (which takes place on the {\em nonplanar} 
trees) and does not in itself dictate planarization rules. 

The fact that word order parameters are structurally different from other parameters is not just
a property of the mathematical model. It was observed in \cite{longo_treves} that word order
parameters differ from other parameters in the fact that the strength of the available evidence 
for either value $\pm$ appears to be the same (they call these type 1b parameters and they give
as an example the OV/VO ordering), contrary to other
parameters where either positive evidence is only available for the $+$ (expressed) value, 
with the $-$ (inexpressed) value assumed to be the default (what they call type 2 parameters),
or where positive evidence is in principle available for both $\pm$ values, but is much more prominent 
for the $+$ value, often associated to learning of some morphological data. From the point of view
of the mathematical model, the difference between the assignment of planarization (word order)
and the filtering by other parameters rely on different geometric construction, as
discussed in Chapter~1 of  \cite{marcolli_mathematical_2024}, with planarization providing
a section and other parameter describing a projection of the noncommutative magma of
planar full binary trees. While for non-word-order parameters one can argue that, in our
model, the $-$ default is natural (the free symmetric Merge dynamical system, in the form
of the directed weighted graph of the Merge Hopf algebra Markov chain is present but
inactive until positive examples activate parts of it, in a language specific way), there is no
default choice of planarization and the choice of one is determined by evidence (involving
several parameters, in general). 

In this paper we will focus mostly on the parameters that are {\em not} dealing with word order,
while word order parameters are discussed more at length in \cite{marcolli-huijbregts_berwick}. 
We will, however, discuss some aspects of planarization, in particular how to simultaneously handle 
word order rules for syntax and morpheme-ordering rules in morphology, and how to encode
the set of possible planarizations along with the tree topologies for the purpose of filtering
according to parameters. We discuss word order parameters in \S \ref{WordOrdSec}, Elsewhere,
we focus for simplicity only on non-word-order ones, meaning parameters that can be described as 
filters on the non-planar syntactic objects, and do not participate in determining a planarization.

\subsubsection{Parameter learning} 
Learning which parameters a language $\cL$ does or does not adhere to can be thought of as, for every parameter $p_i$, learning a partition on the set of trees with a given set of leaves labels into those trees conforming to $p_i$ and those that do not. Thus, a parameter is a language-specific filter on the set of syntactic objects, which depends on the features present
at the leaves and selects among the possible tree topologies on the given set of labelled leaves (non-word-order case)
and on the planarizations (word-order case). 

In fact, a parameter can be conceptualized as a local configuration within a syntactic tree, and there have been linguistic proposals that parameters  are actually small trees themselves \citep{fodor_setting_2001}. With this lens, the partition of trees conforming to a certain parameter is the set of trees containing that parameter's subtree instantiation. This
viewpoint is not necessary for our formulation, but it is interesting to note its compatibility with our approach.

This paper mathematically formulates the problem of filtering in Externalization the freely formed structures produced by
Merge, according to syntactic parameters. We approach the question through the lens  
of spectral graph theory, a field concerned with the analysis of combinatorial graphical structures via their spectral properties, that has only recently been applied to analyzing syntactic properties of linguistic trees \cite{senturia_spectra_2022}. 

In the context of parameter setting and learnability, the utility of spectral graph theory in mathematically 
framing the problem was proposed by \cite{marcolli_mechanism_2024} and is developed, in somewhat 
different forms. in both this paper and the companion paper \cite{marcolli-huijbregts_berwick}. 

Spectral graph theory enables each unique (nonplanar) tree structure to be represented with a unique point in Euclidean space: each nonplanar $n$-leaved full binary tree is represented as a point in an $n$-dimensional Euclidean space, 
by first encoding the tree through a matrix of size $n\times n$ capturing the distances between each pair of leaves, and then calculating the spectrum of that matrix. In other words, the $n$ coordinates of the point representing a given $n$-leaved tree are given by the $n$ eigenvalues in the spectrum of that distance matrix.

For the number of leaves satisfying $n\leq 16$, it is known that the distance matrix spectrum suffices to uniquely
reconstruct the tree \citep{frederickamatsen_ubiquity_2011}. Thus, this provides a good encoding of syntactic
objects up to a reasonably large size, as points in a Euclidean space. Our use of the distance matrix here
improves on the proposal in \cite{marcolli_mechanism_2024}, also followed in \cite{marcolli-huijbregts_berwick},
of using the adjacency matrix, which only encodes faithfully the syntactic trees with up to $7$ leaves. 
The question of whether small sizes of up to $7$ leaves would suffice to set parameters, described in terms
of a locality property for parameters, is discussed in \cite{marcolli-huijbregts_berwick}. We note here that
allowing syntactic objects with up to $16$ leaves should certainly suffice for the detection of positive
example for any of the parameters, during a process of language acquisition. 

We also clarify here another aspect of the embedding of syntactic objects as points of Euclidean spaces,
namely how to encode different assignments of features at the leaves. We use here the 
ordering of the spectrum (i.e.~the assignment of eigenvalue $\lambda_i$ to dimension $j$) to encode the
different assignments as labels at the leaves of the features relevant for the given parameter, namely 
their location in the tree (which feature is housed in which syntactic leaf). 

Once the syntactic objects are encoded in this way as points in Euclidean spaces, 
the question of which tree structures are accepted by a given language on the basis 
of a specific (non-word-order) parameter becomes the question of separating the points 
representing acceptable tree structures with respect to that parameter from those that 
are not acceptable. As proposed in \cite{marcolli_mechanism_2024}, this separation 
occurs via learning a hyperplane arrangement.  

Thus, parameter-learning is reduced to learning a collection of functions indexed by $\mathbb{N}$ (with $n\in \N$ the number of leaves), whose domain consists of all the sets of $n$-features and the codomain is the set of 
hyperplane arrangements in $\R^n$. These functions assign to a (multi)set $\Phi$ of $n$ features a hyperplane 
arrangement that separates the set of points encoding the syntactic objects on $n$ leaves labelled by the 
elements of $\Phi$ into
those that are compatible (pass the filtering) with syntactic parameters determined by the given 
set of features and those that aren't (are rejected by the filtering).   

Since we deal here with {\em nonplanar} trees and non-word-order parameters, the set of points in $\R^n$
that the hyperplane arrangement separates consists of at most $n! (2n-3)!!$ points, where $(2n-3)!!$ is the
number of inequivalent non-planar full binary rooted trees with labelled leaves, and $n!$ is the number
of all possible assignments of the features in $\Phi$ to the $n$ leaves (the actual number may be smaller
due to symmetries of the tree). In contrast, the number of {\em planar} full binary rooted trees is given by 
$C_{n-1}$, the $(n-1)$st Catalan number.

\subsubsection{Parameters and morphosyntax}

The linguistic literature on parametric variation and syntactic parameters encompasses 
parameters that may be viewed as syntactic as well as parameters that one may regard 
as morphosyntactic or morphological. There is in general no sharp distinction between these 
cases. However, within the mathematical model, there are some differences in the
algebraic structure of syntax and that which governs morphology and the interface between
morphology and syntax, as described in our work \cite{senturia_algebraic_2025}. Thus,
within this framework it becomes important to distinguish between morphological, syntactic, 
and morphosyntactic parameters, and show how all of them can be accommodated.

As previously mentioned, and shown explicitly in \cite{senturia_algebraic_2025}, 
morphosyntactic trees are comprised of syntactic trees constructed independently 
through the action of Merge on syntactic workspaces and morphological trees and
morphological workspaces constructed independently in terms of a similar 
combination of a magma operation and a coproduct. Morphosyntactic trees can then
be described as assembled via an operadic insertion operation which associates 
morphological trees to the leaves of the syntactic trees following the constraints
of a morphosyntactic correspondence. As such, evaluation of morphological or syntactic 
parameters must be done by considering their effect on the morphological and syntactic 
substructures, respectively, of the morphosyntactic trees. 

To evaluate syntactic parameters, we utilize the contraction coproduct $\Delta^c$ 
of \cite{marcolli_mathematical_2024} to decompose each morphosyntactic tree into 
its syntactic and morphological parts. The coproduct produces a sum of terms,
with each term consisting of a tensor product that has on the left side 
a forest of subtrees and on the right side the remaining tree after all those subtrees 
have been contracted to their root node. 
One unique term $(M_1\sqcup \cdots \sqcup M_n)\otimes T$ 
of $\Delta^c$ will consist of the forest of the $n$ morphological subtrees $M_i$
in the left channel and the syntactic subtree $T$ with $n$ leaves in the right.

Filtering with respect to parameters then corresponds to separately mapping 
each morphological tree $M_i$ and the syntactic tree $T$ to respective
spectral encoding as points in Euclidean spaces and evaluating their position 
with respect to learned hyperplane arrangements implementing the parameters. 

In order to evaluate the morphological parameters, by embedding the morphological
trees $M_i$ in Euclidean spaces, one needs a somewhat different form of spectral
embedding than in the case of the syntactic tree, due to the fact that, unlike
syntactic trees, the morphological trees are not always full (they can have 
non-branching vertices). The non-branching vertices correspond to labeling
by sets of morphological features that are not entirely determined by the
labeling of their descendants (though they contain those). 

In order to keep track of the existence of non-branching vertices (which does not occur in syntax,  but are
needed  to implement the Distributed Morphology operations), one cannot just
use the leaf-distance matrix. A more refined distance matrix that records distances
between any pair of vertices, including the internal non-leaf vertices, can be used
instead. One can then represent a morphological tree $M$ as a point in a Euclidean
space $\R^N$, with $N$ the total number of vertices of $M$, through the spectrum
of this vertex-distance matrix. A drawback is that in this case the encoding is
faithful only for trees $M$ with up to $N=16$. Since $N$ is here the total number
of vertices not just of leaves, these are much smaller trees. The first example
of non-isomorphic (non-full) binary trees with the same spectrum of the 
 vertex-distance matrix occurs for just $6$ leaves, and $17$ vertices \cite{mckay_spectral_1977}. 
 Thus, the model we develop here has a linguistic implication, that morphological
 parameters should depend on a more limited number of features than syntactic 
 parameters, when the leaves carry single features, and there is an a priori bound
 on how many additional features can occur at non-branching vertices. Under such
 assumptions, morphological parameters would completely set on the basis of 
 positive evidence involving up to $5$ leaf-features. We will discuss these implications
 more in detail, including a more specific discussion of the bounds on sizes of
 feature bundles, which come primarily from the syntax-morphology correspondence
 between syntactic features, morphological feature bundles, and their realizations
 through morphological objects.  
 
 On the other hand, morphosyntactic parameters---those pertaining to both the syntactic 
and morphological subtrees of the morphosyntactic tree---would correspond to constraints 
on the family of functions $\mathcal{L_{SO,MO}}$ (introduced and defined in \cite{senturia_algebraic_2025})
that are expressly responsible for the assembly of the morphosyntactic trees. 
These functions, for each morphosyntactic tree, are aware of the set of morphological 
trees $M_i \in \widetilde{\mathcal{MO}}$ as well as the syntactic tree $T \in \mathcal{SO}$ that comprise the larger morphosyntactic tree, and the insertion instructions for the forest of the morphological 
structures into the syntactic structure to yield the morphosyntactic tree. They also explicitly depend
on a morphosyntactic correspondence $\Gamma_{SM}$ that details the compatibility between
syntactic and morphological data. Thus, genuinely morphosyntactic parameters can be seen
also as constraining the correspondence $\Gamma_{SM}$. Moreover, as discussed in 
\cite{senturia_algebraic_2025}, prior to Externalization, the boundary between syntax and
morphology is movable and the operations of fusion and fission of Distributed Morphology
can be seen as exactly the operations that push this boundary in either direction. However,
Externalization also should impose language-specific constraints on the amount of flexibility
allowed in this morphology-syntax boundary: the distinction between analytic, synthetic, or
polysynthetic languages can be seen as different parametric settings on the position of
the morphology-syntax boundary. 
We detail each of these cases of parameters in later sections.

We begin by reviewing the main aspects of the syntactic and morphological formalisms presented in \cite{marcolli_mathematical_2024} and \cite{senturia_algebraic_2025} that we will need in 
the rest of this paper.

\section{Background}\label{sec:background}

\subsection{The mathematical model of syntax}\label{sec:syntax}

We adopt here a mathematical model of the core computational structure of syntax (structure
formation and movement), prior to its embodiment in any specific language, in the form developed
 in \cite{marcolli_mathematical_2024}. 
 The main algebraic structure involved in this framework is a Hopf algebra coproduct, responsible for the extraction
 of accessible terms from syntactic objects, that is needed for the core generative procedure,  
 the Merge operation, 
 underlying the compositional structure of syntax, responsible for both the building of syntactic trees
 and as their transformation under movement operations. 
 A brief summary of how Merge operates can be articulated in the following way:
\begin{itemize}
\item {\em Syntactic objects} are built by successive iterations of a non-associative commutative binary operation $\fM$,
starting from a finite set $\cS\cO_0$ of lexical items and syntactic features. The resulting set $\cS\cO$ of
lexical items is the free non-associative commutative magma generated by $\cS\cO_0$,
$$ \cS\cO={\rm Magma}_{na,c} (\cS\cO_0,\fM) $$
and as such it can be identified with the set $\fT_{\cS\cO_0}$ of non-planar full binary rooted trees with
leaves decorated by elements of $\cS\cO_0$.
\item {\em Workspaces} are forests, namely disjoint unions  $F=\sqcup_a T_a$
    whose components $T_a\in \cS\cO$ are syntactic objects. The set $\fF_{\cS\cO_0}$  of workspaces
    has a product operation $\sqcup$ that combines two workspaces into a single one. With this
    operation it can be identified with the free commutative monoid generated by the set $\cS\cO$,
    $$ \fF_{\cS\cO_0}={\rm Monoid}_{c} (\cS\cO,\sqcup) \, . $$
    In particular, $\sqcup$ can be seen as the operation that forms workspaces, by placing 
    syntactic objects together to form a workspace.
       \item {\em Merge} is a dynamical system acting on workspaces: it takes a workspace as input and it outputs a 
    sum of possible resulting workspaces (all the structures obtainable from the input in a single Merge move).
    Structure formation and movement are achieved by iteration of this Merge action. At each step, the current
    workspace that Merge is acting on is likened to a scratchpad, where steps of derivations take place, transforming
    the workspace, starting with an unstructured collection of lexical items, until a single final completed sentence
    structure is obtained. 
    \item The vector space $\cV(\fF_{\cS\cO_0})$
    spanned by the set $\fF_{\cS\cO_0}$  of forests (workspaces) is a commutative associative algebra
    with respect to the product $\sqcup$, and is a {\em bialgebra} (and in fact a Hopf algebra) with respect to a 
    coproduct operation that extracts all the available material for computation in a workspace, namely all
    the accessible terms $T_v \subset T$ of components of the workspace, with $T_v$ the full subtree of $T$ below
    one of the vertices. The coproduct takes the form
    \begin{equation}\label{coprod}
    \Delta(T) = \sum_{\underline{v}} F_{\underline{v}} \otimes T/F_{\underline{v}} \, ,
    \end{equation}
    and with $\Delta(F)=\sqcup_a \Delta(T_a)$ for $F=\sqcup_a T_a$, 
 where $\underline{v}=\{ v_1, \ldots, v_r \}$ are vertices with non-overlapping accessible terms $T_{v_i}$ and
 $F_{\underline{v}}=T_{v_1}\sqcup \cdots \sqcup T_{v_r}$ is the extracted material, with $T/F_{\underline{v}}$
 the corresponding cancellation of the deeper copies. 
 \item {\em The coproduct operation} $\Delta$ in fact comes in three flavors: {\em contraction $\Delta^c$, deletion $\Delta^d$, and remainder  $\Delta^\rho$} coproducts, corresponding to the three distinct varieties of the quotient operation $/$, denoted $/^c,/^d,$ and $/^\rho$, respectively. These three forms of the coproduct have somewhat different algebraic properties, a detailed discussion of which is not directly relevant to our purposes here.  
 They enable cancellation of the deeper copies in three different ways. These three varieties are outlined in this paper in Section \ref{sec:decomp}. 
    \item The Merge action on workspaces is then formulated as a composition of operations 
    \begin{equation}\label{MergeSS}
\fM_{S,S'} =\sqcup \circ (\fB\otimes {\rm id}) \circ \delta_{S,S'} \circ \Delta, 
\end{equation}    
    where (reading from right to left with $\circ$ indicating composition of functions) 
\begin{enumerate}
    \item first the coproduct $\Delta$ extracts all accessible terms, making them 
    available for use in structure formation.
    \item then $\delta_{S,S'}$ searches over all the extracted terms in the coproduct for a
    specific pair of syntactic objects $S$ and $S^\prime$ to act on, and eliminates all
    terms that are not of the form $S\sqcup S'\otimes F'$ for some forest $F'$.
    \item the remaining terms are acted upon by the operator $(\fB\otimes {\rm id})$
    resulting in terms of the form $\fB(S\sqcup S')\otimes F'$, where the operator $\fB$
    grafts a forest to a common root
    $$ \fB : S \sqcup S' \mapsto \Tree[ $S$ $S'$ ] $$
    \item finally  $\sqcup$ reassembles the new workspace $\fB(S\sqcup S')  \sqcup F'$.
 \end{enumerate}  
 \item This action of the Merge operations $\fM_{S,S'}$ of \eqref{MergeSS} gives rise to three
 possible cases: External Merge, Internal Merge, and Sideward Merge. (These are not detailed here, but see \cite{marcolli_mathematical_2024} for a complete description, as well as \cite{marcolli_hypermagmas_2025}.)
 \item When all the possible choices of syntactic objects $S$ and $S^\prime$ are considered,
 the Merge operation can be assembled into a single finite sum 
 \begin{equation}\label{MergeK}
\cK=\sum_{S,S'} \fM_{S,S'} =\sqcup \circ (\fB\otimes {\rm id}) \circ \Pi_{(2)} \circ \Delta, 
\end{equation}   
where $\Pi_{(2)}$ is the projection that selects the terms with two components in the
left channel of the coproduct. The map \eqref{MergeK} is a Hopf algebra Markov chain.
    \end{itemize}
    
 We refer the reader to \cite{marcolli_mathematical_2024} for a more detailed account
 of this model of syntax and the Merge action.

\subsection{Morphology}\label{sec:morph}

We also summarize here briefly how the interface between syntax and morphology can be
modeled within the same mathematical framework, following the results of our previous
work \cite{senturia_algebraic_2025}.

 The following is a quick summary of the various components of the morphology-syntax interface as given in \cite{senturia_algebraic_2025}, and the successive steps of the construction.
  We refer the interested reader to that paper in order to acquire a more detailed understanding of the mathematical machinery and the interfacing systems of these components. It is important to stress that when we describe
  some parts of the model as existing independently and list successive steps of their construction, we do 
  not refer to any temporal notion of simultaneity and ordering 
  of constructions and operations, but rather we highlight the {\em decoupling} of mechanisms that can 
  be modeled independently, and the interfaces that allow them to interact. 
  
 \begin{enumerate}
 \item Syntactic and morphological {\em workspaces} exist simultaneously and independently:
\begin{enumerate}
    \item {\em Syntax:} As described in Section \ref{sec:syntax} above, the workspaces are forests whose components are syntactic objects (the elements of
    the free non-associative commutative magma generated by the set of lexical items and syntactic features).
    The linear span of workspaces has a coproduct that extracts accessible terms for structure formation and movement
    realized by Merge. The Merge action on workspaces 
    has the form of a Hopf algebra Markov chain with respect to the coproduct
    that extracts accessible terms and the product that forms workspaces, as we recalled.
    This is the mathematical model of Merge developed in \cite{marcolli_mathematical_2024}.
    
    \item {\em Morphology:} Morphological trees are built in two steps, first as in the case of syntax, 
    a free non-associative commutative magma, 
    $$ \cM\cO={\rm Magma}_{na,c} (\cM\cO_0,\fM_{morph})\, , $$
    as binary tree structures with elements of a finite set $\cM\cO_0$ of morphological features 
    (some of which are valued, some of which are not) at the leaves. The difference with syntax
    is that, in the formation of workspaces, we now 
    include components that are not just the elements of this magma (unlike syntax) but include
    additional {\em extended morphological objects} $\widetilde{{\cM\cO}}$ which are also binary
    rooted trees with leaves labelled by $\cM\cO_0$ but possibly non-full, namely with some
    non-branching vertices. Such trees can be produced from the elements of the magma
    $\cM\cO$ as the trees occurring in the right channel of the coproduct $\Delta^\rho$ applied
    to elements of $\cM\cO$. We denote by $\widetilde{{\cM\cO}}$ the enlargement of 
    $\cM\cO$ by these extended morphological objects. The right-channel output of $\Delta^\rho$
    is the result of extraction and elimination of some of the features at the leaves of morphological
    objects in $\cM\cO$: considering such objects makes it possible to model operations of
    Distributed Morphology that perform this type of elimination of features. 
\item The set of {\em extended morphological workspaces} is obtained as the commutative monoid
generated by the elements of $\widetilde{{\cM\cO}}$
$$ \cW_\cM = {\rm Monoid}_c(   \widetilde{{\cM\cO}}, \sqcup) $$
namely forests whose components are non-fulll (internal vertices of valence $\leq 2$)
non-planar binary trees with labellled leaves. 
\item     The resulting linear space $\cV(\cW_\cM)$ spanned by 
    these {\em extended morphological workspaces} then has a resulting Hopf algebra structure $(\cV(\cW_\cM), \sqcup, \Delta)$ with product $\sqcup$ and coproduct $\Delta^\rho$ (and with antipode determined by these data).
\end{enumerate}
\item {\em Morphosyntactic trees} can be obtained as operadic insertion of morphological trees at the leaves of syntactic
trees in a way that satisfies a compatibility rule described as a correspondence $\Gamma_{SM}$ 
between the syntactic features labeling the leaves of the syntactic trees and the morphological
feature bundles labeling the roots of the morphological trees.  Syntactic objects form an algebra over an operad
(as shown in \cite{marcolli_mathematical_2024} and in \cite{marcolli_theta_2025}), and so do the 
morphosyntactic trees and the correct mathematical
structure that describes this insertion of morphological trees into syntactic trees can be formulated as 
a {\em correspondence} of algebras over an operad. This insertion map of morphological feature bundle structures into the leaves of a syntactic object is denoted $\gamma_{\cS\cO,\cM\cO}$, where 
$\gamma_{\cS\cO,\cM\cO}(T,M_1,\ldots, M_n)$ is the morphosyntactic tree obtained from a syntactic
tree $T$ with $n$ leaves with $n$ (extended) morphological trees $M_i$ at the leaves, with feature
bundles matching the syntactic features through the correspondence $\Gamma_{SM}$.
\item {\em Morphosyntactic workspaces} are forests whose components are 
morphosyntactic trees, where the morphological structures inserted at the leaves of the syntactic trees also include
the extended morphological objects. One denotes by $\cW_{\cM\cS}$ the
set of forests whose components are morphosyntactic trees and by $\cV(\cW_{\cM\cS})$ their linear span.

\item {\em Assembling operators.}  The syntactic trees can then be understood as
defining a family of operations that map morphological to morphosyntactic workspaces, 
$$ \cK_T = \sum \fM^T_{M_1,\ldots, M_n}\, ,  $$
where, given $T\in \cS\cO$ and $M_i\in \widetilde{{\cM\cO}}$ the linear maps $\fM^T_{M_1,\ldots, M_n}:
\cV(\cW_\cM) \to \cV(\cW_{\cM\cS})$ are given by 
$$ \fM^T_{M_1,\ldots, M_n} =\sqcup \circ (\gamma_{\cS\cO,\cM\cO}(T,M_1,\ldots, M_n) \otimes {\rm id}) \circ
\delta_{M_1,\ldots, M_n} \circ \Delta^\rho $$
that act on morphological workspaces producing morphosyntactic workspaces.
The set of all these linear operators interfacing syntactic objects with morphological trees and hence building resulting morphosyntactic structures is denoted by $\fL_{\cS\cO,\cM\cO}$.
Note that, while they appear similar to the Merge operations in syntax, the $\fM^T_{M_1,\ldots, M_n}$
rely on already built syntactic objects and,  unlike Merge, do not give rise to a dynamical
system, since they do not map a space to itself, hence they cannot be iterated. They just produce assembled
morphosyntactic objects. 

\item {\em Distributed Morphology:} post-syntactic morphological operations of fission, fusion, impoverishment, and obliteration now can be seen as transformations of morphosyntax trees, or more precisely as acting on
the assembling operators in $\fL_{\cS\cO,\cM\cO}$. They are ``post-syntactic" in the sense that they act after
syntactic trees are interfaced with morphological trees in the formation of morphosyntactic objects, but are 
still acting prior to Externalization. These Distributed Morphology operations in fact reduce to just the fission 
and fusion operation and the coproduct $\Delta^\rho$, with impoverishment and obliteration obtainable from
combinations of these. Moreover, fissions and fusions acting on the set of assembling operators have
the effect of moving the boundary between syntax and morphology, upward or downward in the
morphosyntactic objects, giving rise to a flexible morphology-syntax interface.  
\end{enumerate}

The system of Distributed Morphology, in addition to manipulating feature bundles (and through our framework, their corresponding hierarchical tree structures), performs Vocabulary Insertion in order for the feature bundles to be realized as morphemes. This was not addressed in \cite{senturia_algebraic_2025}, because the language-specific nature of morphemes can be considered to be a component of the process of Externalization, where universal language-independent I-language structures become specialized to specific languages, and 
language-dependent information like morphemes are incorporated. In our theory, vocabulary insertion occurs after morphosyntactic structures are specified for a particular language, filtered out for adherence to the specific set of  parameters that are expressed in that language, and planarized. In the following sections, we describe the three processes: parameter filtering, planarization of morphosyntactic trees, and finally vocabulary insertion.

The determining of this relative order of these three steps comes from the following observations.
It is generally accepted that syntactic and morphological parameters are more diachronically stable than lexicon
with morphosyntactic variation providing a good encoding of language history (see \cite{GuaLongo}, 
\cite{Longo2001}, \cite{Longo2003} \cite{LongoGua}).
This can also be seen as suggesting that strictly morphosyntactic parameters are more concerned with structure than vocabulary items, a natural consequence of which is that morphosyntactic parameters act on morphological and morphosyntactic structures rather than on vocabulary items. This means that inputs of these parameters should 
be the structures themselves, as opposed to the lexical items replacing those structures in the Externalization process. 

One can also observe that word-internal morphemes and subwords of lexical items often have predetermined 
linear orderings with respect to one another. In the setting of Distributed Morphology this is phrased as mirror
principle \cite{Baker}, with morphological derivations reflecting syntactic derivations, with words built into  
syntax via head movement, with affixes corresponding to hierarchical functional heads with their linear surface 
order mirroring the strict hierarchical order of syntactic structure, in an already planarized syntactic tree. 
This in turn suggests that the morphosyntactic structures which are the input to vocabulary 
insertion need already be planarized at the stage of Externalization where vocabulary insertion takes place.


In order to describe the first process, parameter filtering, we must first introduce the mathematics necessary for our formulation: graph theory and spectral graph theory.

\section{Spectral graph theory--preliminaries} \label{SpecSec}

Morphosyntactic trees must first be defined mathematically as graphs (non-full non-planar binary rooted trees), prior to representing these trees via matrices and subsequently eigenvalues. We first recall some general facts and graphs
and spectral data associated to graphs that we will need for our application to syntactic and morphological trees. 

\subsection{Graphs and trees}

Graphs are widely applicable tools in numerous disciplines, including computer science, mathematics, biology, chemistry, engineering, among others. The usual combinatorial definition of graphs is in terms of vertices and edges.  Namely, we define a graph $G = (V(G),E(G))$, where  $V(G) = \{v_1, v_2,...,v_n\}$ is a set of $n$ \textit{vertices}, $E(G)=\{e_1= (v_a, v_b), \dots, e_m=(v_p, v_q) \}$ is a set of $m$ \textit{edges}. (We are assuming here that graph do not have multiple edges with the same boundary vertices.) If the edges are undirected, the edge pair (the edge boundary) $\{ v_i, v_j \}$ is unordered, whereas if the edge is directed, the edge pair is ordered $(s(e), t(e))$, as source and target vertices. We
also assume all the graphs we consider are finite: $V(G)$ and $E(G)$ are finite sets. 

The \textit{degree} $d_v$ of a vertex $v$ is the number of edges connected to that node. A \textit{leaf} is a node of degree 1. The set of leaves of a graph $G$ is denoted $L(G).$ Two \textit{adjacent} vertices are connected by an edge. A \textit{path} from some vertex $v_i$ to another $v_j$ is the sequence of edges connecting adjacent nodes between $v_i$ and $v_j$. A graph is \textit{connected} if there is a path from every node to every other node. 

The class of \textit{trees} is the class of connected graphs $T=(V,E)$ with {\em no loops}, defined by the existence of exactly one path connecting any two distinct vertices $v_1, v_2 \in V$. A \textit{directed tree} is a tree with directed edges. A \textit{rooted} tree is a tree for which a specific node has been designated as the root, and in this work we use the convention that the root is graphed at the top and that all the edges are directed away from the root. We refer to the set of nodes adjacent to, and below, another node $v$ as the children of $v$. In particular, we will be focusing on
binary rooted trees, where all the non-leaf and non-root vertices have valence $3$ (with two children nodes
and an incoming edge), the root has valence $2$ (two children nodes) and the leaves have just one incoming edge.

We say that a tree is \emph{planar} if it is
endowed with an embedding in $\R^2$. A tree is planarly embedded if for all $v$, the children of $v$ have a linear order. 

We grade the set $\fT$ of all rooted binary trees by the number of leaves, so that 
$\fT=\cup_n \fT_n$ with $\fT_n$ the set of trees with $n\in \N$ leaves. 

Mathematicians have explored different ways to represent graphs, outside of the canonical picture of nodes and edges. Spectral graph theory explores algebraic representations of graphs by mapping graphs to various matrix representations, and investigating which properties of the graph are captured by the spectrum of the associated matrix. It provides an approach to both explore what sorts of graphical properties (e.g. connectedness, chromatic number, etc.) can be captured algebraically, and what new and otherwise-unperceived properties emerge by virtue of the algebraic representation. In what follows, we give a brief introduction to matrices associated to graphs,
before moving on to spectral graph theory.

\subsection{Graph to matrix maps}

Spectral graph theory explores the link between algebra and graph theory by examining algebraic (eigenvalues and eigenvectors) properties of matrix representations of graphs and how they reflect or represent combinatorial properties of these graphs. The work of \cite{spielman_sagt_2019}, \cite{chung_spectralgraph_1997} and \cite{godsil_algebraicgraph_2001} forms the basis of the following discussion. We construct a mapping from a graph $G = (V,E)$, with $n$ vertices to a matrix $M \in \mathbb{F}^n \times \mathbb{F}^n$, where $\mathbb{F}$ is the field over which the entries of $M$ are defined. In this paper, we assume that $\F$ is the field of real numbers $\mathbb{R}$. An entry $m_{ij}$ of $M$ typically contains information about the pair of vertices $v_i, v_j$, or the edge connecting them. Shifting between two different mathematical representations, a graph and a matrix, of the same mathematical object, allows both graphical/combinatorial and algebraic exploration of this object, permitting discovery of connections across these subfields that can be used to capture formerly unascertainable properties of the graph.

A number of possible matrix representations are available for graphs, including the adjacency matrix $A_G$ and distance matrix $D_G$ \citep{mckay_spectral_1977}.

\begin{defn}
Given a graph $G=(V,E)$, we define the entries of the {\normalfont adjacency matrix} $A_G \in \mathbb{N}^{\vert V\vert} \times \mathbb{N}^{\vert V\vert}$ as follows:

$$a_{ij} = \begin{cases} 
      1 & \text{if } (v_i,v_j) \in E\\
      0 & \text{otherwise}
   \end{cases}$$

\end{defn}

In the case of undirected graphs, the adjacency matrix will be symmetric, whereas digraphs' adjacency matrices 
are typically not symmetric.

\begin{defn}
Given $G=(V,E)$, let the {\normalfont diagonal degree matrix} $B_G \in \mathbb{N}^{\vert V\vert} \times \mathbb{N}^{\vert V\vert}$ be defined as:

$$b_{ii} = \sum_{v_j \in V} \mathbb{I}(\{v_i,v_j\}) = d_{v_i} ,$$

where the indicator function $\mathbb{I}(\{v_i,v_j\})$ is 1 when the edge $\{v_i,v_j\}$ exists, and 0 otherwise.
\end{defn}

Thus, $B_G$ is the diagonal matrix with the degrees of vertices on the diagonal. 

Given these two matrix representations of a graph, we can now define the graph Laplacian. 

\begin{defn}
Let $G=(V,E)$ be a graph with adjacency matrix $A_G$ and diagonal degree matrix $B_G$. The {\normalfont Laplacian} is defined as 
        $$L_G = B_G - A_G$$
\end{defn}

In the following example, we give an undirected binary tree with five nodes and construct its adjacency, diagonal and Laplacian matrix representations.

\begin{ex}\label{tree1}{\rm

For the undirected rooted binary tree $T = (V,E)$ with $V = \{1,2,3,4,5\}$,  $E = \{\{1,2\},\{1,3\},\{3,4\},\{3,5\}\}$

$$T = \begin{forest}for tree=nice empty nodes
        [$1$ [$2$] [$3$[$4$] [$5$]]]
    \end{forest}$$

\begin{equation*}
   A_G =   \begin{pmatrix}  
    0 & 1 & 1 & 0 & 0 \\
    1 & 0 & 0 & 0 & 0 \\
    1 & 0 & 0 & 1 & 1 \\
    0 & 0 & 1 & 0 & 0 \\
    0 & 0 & 1 & 0 & 0 \\
\end{pmatrix},\hspace{.1cm}
B_G = \begin{pmatrix}
    2 & 0 & 0 & 0 & 0 \\
    0 & 1 & 0 & 0 & 0 \\
    0 & 0 & 3 & 0 & 0 \\
    0 & 0 & 0 & 1 & 0 \\
    0 & 0 & 0 & 0 & 1 \\
\end{pmatrix}
\end{equation*}
\begin{equation*}
L_G = B_G - A_G= \begin{pmatrix}  
\phantom{-}2 & -1 & -1 & \phantom{-}0 & \phantom{-}0 \\
-1 & \phantom{-}1 & \phantom{-}0 & \phantom{-}0 & \phantom{-}0 \\
-1 & \phantom{-}0 & \phantom{-}3 & -1 & -1 \\
\phantom{-}0 & \phantom{-}0 & -1 & \phantom{-}1 & \phantom{-}0 \\
\phantom{-}0 & \phantom{-}0 & -1 & \phantom{-}0 & \phantom{-}1 \\
\end{pmatrix}
\end{equation*}

}
\end{ex}

In the context of syntax and learning syntactic parameters, the use of the adjacency matrix is
discussed in \cite{marcolli-huijbregts_berwick}. We argue here that the {\em distance matrix},
in two slightly different forms for syntactic and morphological objects, provides a better
encoding.

The syntactic trees from \cite{marcolli_mathematical_2024} are unlabeled outside 
of the leaves (the labelings of the internal nodes are determined via a head function \cite{marcolli_mathematical_2024}). The set $\cS\cO_0$ of leaf labels contains lexical items and syntactic features, and therefore most important in the formulation and evaluation of syntactic parameters is the relationships between these labeled leaves. This strongly suggests that the matrix that is most suitable for representing syntactic trees should be a distance matrix
that records distances between leaves, rather than distances between all nodes. We will see that indeed this
encoding has many desirable properties and is less restrictive than the one based on the adjacency matrix
used in \cite{marcolli-huijbregts_berwick}. 

\subsection{Distance matrices for trees}
We now define these two distance matrices.

\begin{defn}
    Given a connected graph $G=(V,E)$ with $\vert V \vert = N,$ with a chosen enumeration of the set of
    vertices $V=\{ v_1, \ldots, v_N \}$.
        The entries of the {\normalfont vertex distance matrix} (VDM) $D_G \in M_{N\times \N}(\Z)$ are 
        non-negative integers $d_{ij}$ given by the length of the shortest path between the 
    nodes $v_i$ and $v_j$, with $d_{ii}=0$ and $d_{ij}>0$ for every $i\neq j$.

When the graph is a tree $T=(V,E)$ one also considers the 
 {\normalfont leaves distance matrix} (LDM), which is the principal submatrix of the vertex distance matrix, 
 where the rows and columns are indexed by the leaves.
\end{defn}

\begin{ex}{\rm

For the undirected rooted binary tree $T = (V,E)$ as in Example \ref{tree1} ($V = \{1,2,3,4,5\}$,  $E = \{\{1,2\},\{1,3\},\{3,4\},\{3,5\}\}$), we re-enumerate the nodes, to see more clearly the relationship between the two types of distance matrices:

\begin{center}
\begin{forest}for tree=nice empty nodes
        [$4$ [$1$] [$5$[$2$] [$3$]]]
    \end{forest}
\end{center}
Then the distance matrix $D_T$ and the distance matrix on leaves $D_{L(T)}$ (the submatrix $D_T[1-3][1-3]$, that is, the first through third rows and columns of $D_T$) are as follows:

\begin{equation*}
   D_T = \begin{pmatrix} 
    0 & 3 & 3 & 2 & 2 \\
    3 & 0 & 2 & 2 & 1 \\
    3 & 2 & 0 & 2 & 1 \\
    2 & 2 & 2 & 0 & 1 \\
    2 & 1 & 1 & 1 & 0 \\
\end{pmatrix},\hspace{.1cm}
D_{L(T)} = \begin{pmatrix} 
    0  & 3 & 3 \\
     3  & 0 & 2 \\
     3  & 2 & 0 \\
\end{pmatrix}
\end{equation*}
}

\end{ex}

\medskip

In the case of syntactic objects, due to the nature of the different kinds of vertices involved, one can also
refer to the vertex distance matrix as the \textit{accessible terms distance matrix} and the leaves 
distance matrix as the \textit{features distance matrix}. 
We will show that the leaves distance matrix suffices for the purposes of the
filtering by syntactic parameters. 

In the case of the extended morphological trees, where the binary trees are not necessarily full, and
one needs to account for the presence of the non-branching internal vertices, we will need to use the
vertex distance matrix, which involves all vertices, not just the leaves. In the morphology setting we 
will simply refer to this matrix as the \textit{vertex distance matrix} (VDM), since morphology does 
not have movement, hence it does not have a notion of accessible terms. 

Having mapped a syntactic tree to a graph, and then that graph to a matrix representation (either adjacency,  or the Laplacian, or one of the two types of distance matrix), we use spectral theory in linear algebra to associate a set of $n$ 
numbers to an $n$-dimensional matrix.

\subsection{Spectral Theory}

Spectral graph theory is the theory of eigenvalues and eigenvectors of matrices associated to the graphs, 
which are the basis of the descriptions of graphs in terms of algebraic properties.

For a matrix $M \in M_{n\times n}(\C)$ acting on $\C^n$
a vector $\psi \in \mathbb{C}^n \smallsetminus \{ 0 \}$ is an {\em eigenvector} with {\em eigenvalue} 
$\lambda \in \mathbb{C}$ if $M\psi = \lambda\psi$. In particular, 
a real, symmetric matrix $M=M^t \in M_{n\times n}(\R)$ has $n$ real eigenvalues. 
Let ${\rm Spec}(M)=\{ \lambda_1, \ldots, \lambda_n \}$ be the spectrum of $M$,
the set of eigenvalues counted with their multiplicity (the dimension of the space of eigenvectors). 
The set is unordered, but one can choose an enumeration with $\lambda_1 \geq\lambda_{2} 
\geq ...\geq \lambda_n$.

\begin{defn}\label{eigenvec}
Let $G=(V,E)$ be a finite graph and $M_G$ a matrix representation of $G$. Then the $M_G$-spectrum of $G$
(adjacency-spectrum, Laplace-spectrum, distance-spectrum) is the set $\Lambda_M(G):={\rm Spec}(M_G)$. The map
$G \mapsto \Lambda_M(G)$ is the spectral encoding of the graph $G$. We will simply write $\Lambda(G)$ when
the choice of matrix representation $M_G$ is fixed.
\end{defn}

\smallskip

Eigenvectors determine directions in the linear space that are preserved (up to a dilation by the eigenvalue)
under the action of $M$. A diagonalizable matrix is equivalent to a matrix with the eigenvalues on the
diagonal after base change to the basis of eigenvectors. 

Matrix representations of a graph vary with node labeling, as the node labels determine the position of node information in the matrix. However, the spectrum is \textit{invariant} under permutation of the rows and columns of the matrix, so
the map $G \mapsto \Lambda_M(G)$ is well defined regardless of the choice of ordering of vertices of $G$.

For this reason, the spectrum of a graph is a useful way to explore properties of a graph. As isomorphic graphs have the same spectrum, these representations can  be  useful in studying the graphs because they move beyond surface-level distinctions (such as node labeling) and highlight more inherent structural features of the graph not initially visible.

Spectral graph theory explores properties of these eigenvalues extracted from the matrix of a graph to uncover combinatorial properties of the graph. The work \cite{senturia_spectra_2022} was the first undertaking in exploring the spectral properties of tree graphs defined via various syntactic constraints, in an effort to connect syntactic properties of trees to spectral properties of their matrix representations.

In this work, we will utilize the spectrum of a syntactic tree’s LDM matrix as a way to encode an $n$-leaved tree 
as a point (a vector) in an $n$-dimensional Euclidean space $\mathbb{R}^n$, where the coordinates of the
point (the entries of the vector) are the eigenvalues (a priori enumerated in non-increasing order). We will similarly
encode morphological trees as vectors with coordinates the eigenvalues of the VDM matrix involving all
vertices. 

Note that until this point, we have been discussing matrix representations which embed completely unlabeled trees. However, we will need to extend this encoding to trees whose non-leaf nodes are unlabeled, but whose leaves bear labels (syntactic features, lexical items, etc.). Before discussing the details of our embedding procedure, we review relevant past work pertaining to the distance matrix representation of trees.

\subsection{Distance matrix spectrum} \label{LDMSpecSec}

The relationship between tree graphs and their spectra has been explored extensively. The adjacency and Laplacian spectra have been found to be constructible directly from the tree graph and its derivations: \cite{damnjanovic_assigned_2022} gives a closed-form solution for calculating the distance spectrum of a rooted tree via determining the characteristic polynomial by assigning rational functions to each node of the tree in a recursive fashion, starting from the leaves and progressing upwards. As also discussed in \cite{marcolli-huijbregts_berwick}, 
this connects to the recursive structure-building process captured by Merge as defined in \cite{marcolli_mathematical_2024}, as the recursive construction of these polynomials corresponds directly to the the recursive construction of binary syntactic tree structures via the creation of one new root node and two new edges, each of which connects to one of the two root nodes of the two trees input to Merge. For this reason, the adjacency matrix
is used in \cite{marcolli-huijbregts_berwick} as spectral encoding of syntactic trees. We will show here the
advantages of using the distance matrix.

Less is known about the relationship between the eigenvalues of the distance matrix representation’s spectrum and the combinatorial structure of a tree. In general, the characteristic polynomial of the distance matrix representation of a rooted tree has not been shown to be derivable with a closed-form solution in the same fashion as the adjacency and Laplacian, and it has been more difficult to determine the distance spectrum via combinatorial properties of the tree  \citep{aouchiche_distance_2014}. One of the more significant results  is by \cite{graham_distance_1978}, where coefficients of the distance matrix characteristic polynomial of a rooted tree are linked to number of occurrences of forests within the tree (analogous to recurrences of identical accessible terms, in the language of \cite{marcolli_mathematical_2024}). This appears to be a disadvantage of the distance matrix over the
adjacency and Laplacian representations, but in fact 
the lack of a closed-form solution for the distance spectrum of a rooted tree is not an obstruction to this work---as mentioned above, the spectrum of the LDM is unique up to 17 leaves (33-noded full binary trees) \citep{frederickamatsen_ubiquity_2011}. In comparison, the spectrum of the adjacency and Laplacian matrix representations on full trees (not just leaves) are unique up to a much smaller dimension: 8 leaves. In fact, the number of trees $n$ with a unique spectrum approaches 0 as $n \rightarrow \infty$. 

This difference has a direct consequence on the modeling of syntactic parameters. In \cite{marcolli-huijbregts_berwick}, 
one is forced to work under a plausible but somewhat restrictive assumption (or conjecture), that the setting of any
syntactic parameter can be learned through positive examples of small size, where small size means syntactic
objects with up to $7$ leaves. While it is plausible that syntactic example that a child needs to be exposed to 
in the course of language learning, in order to correctly identify the values of parameters for that language, is
largely formed of small sentences, the limit of $7$ leaves seems perhaps excessively restrictive. When the
representation of syntactic objects is done through the distance matrix instead, we find instead that all full binary
trees with up to $16$ leaves can be faithfully encoded spectrally. This implies that one can relax this
working hypothesis to a much more easily justifiable one, in addition to it being more natural for syntactic objects
to focus on the vertices that carry the lexical items and syntactic features information. 

\begin{conj}\label{param16} {\rm (Weak determination)}
Every syntactic parameter is determined by positive examples given by syntactic objects with up to $16$
leaves. 
\end{conj}

A more precise formulation of this conjecture and of the setting of parameters on the basis
of evidence with such size description, which we will return to, relies on a notion of {\em locality}
of syntactic parameters, discussed at length in \cite{marcolli-huijbregts_berwick}.
This should be compared with the {\em strong determination} conjecture made in
\cite{marcolli-huijbregts_berwick}, that syntactic objects with up to $7$ leaves would
suffice to determine syntactic parameters (based on faithful spectral representation of
trees using the adjacency matrix spectrum). Passing from adjacency to leaves-distance,
as we are doing in the present paper, shows that the requirement of determination of
parameters by small syntactic objects can be considerably relaxed, as a size of $16$
leaves appears to be certainly sufficient to accommodate positive examples that
set parameters in language learning. 

\smallskip

In Conjecture~\ref{param16} above, we refer specifically to the case of {\em syntactic} parameters,
meaning parameters that depend directly on syntactic features at the leaves of
syntactic objects. When it comes to more general morphological and morphosyntactic cases,
the situation is more delicate. Because of the presence of non-branching vertices in the
morphological trees, and the fact that these vertices can carry additional morphological features
than those present at the leaves, it is preferable to use the vertex-distance-matrix rather than the
leaf-distance-matrix, in order to use spectra to encode the trees. It is known in this
case that the VDM can faithfully encode through its spectrum a non-full binary tree with
up to $16$ {\em vertices} and up to $5$ leaves, see \cite{mckay_spectral_1977}.
An example of a pair of trees with $17$ vertices and $6$ leaves that have the same
spectrum of the VDM matrix is given in Figure~\ref{MorTreesFig}.

This leads to the following modified conjecture about the setting of parameters.

\begin{conj}\label{param5}
Every morphological parameter is determined by positive examples given by morphological 
objects with up to $16$ vertices and up to $5$ leaves. 
\end{conj}
 
This suggests that the filtering of morphological trees according to parameters is
determined by much smaller examples involving at most $5$ morphological
features (or feature bundles) at the leaves (and additional feature bundles at the
non-branching notes with an overall bound).  The fact that such trees have 
additional non-branching vertices, which correspond to additional features
that are subjected to the DM operations of impoverishment/obliteration,
brings the overall number of possible feature bundles involved to a total comparable 
with the number of syntactic features in the case of syntactic objects. As we will discuss 
more in detail, the syntax-morphology correspondence provides a priori overall bounds
on the number of morphological features involved and the sizes of the morphological
trees, even when non-branching vertices are accounted for.

\section{Parameter filtering}

In this section, we detail the filtering step of Externalization, namely the filtering of morphosyntactic 
structures according to language-specific parameters, which do not involve word order (or morphemes
ordering) rules. We begin by discussing the nature of these parameters, by making a distinction
between syntactic, morphological, and morphosyntactic parameters. This distinction may seem
somewhat artificial, in view of the fact that there is flexibility in the boundary between morphology
and syntax, as we discussed in \cite{senturia_algebraic_2025}. We will discuss how to take this flexibility
into consideration, as well as the fact that there is a fundamental difference between syntax and morphology, 
and restrictions on this flexibility are inherently governed exactly by these parameters.
It is still convenient to separate filtering that happens primarily on the
bases of morphological features and that can be carried out within morphological objects and
feature bundles from parameters that involve syntactic features and that affect syntactic objects
and movement (e.g.~{\em wh in situ}). There are then genuinely morphosyntactic parameters that
depend on both syntactic features and morphological objects through the correspondence $\Gamma_{SM}$.
In making this distinction, we also identify, as part of the 
procedure of parameter-filtering, the decomposition of morphosyntactic structures into their 
syntactic and morphological components, and the correspondence matching them, and we
implement the filtering on each of these three types of data. 

\subsection{Parameters as three separate categories}

As mentioned, we separate parameters into three categories: syntactic, morphological and morphosyntactic. As such, we can divide the task of parameter-filtering into three different sets of subfilters. 

The morphosyntactic trees need to be evaluated at the syntactic subtree for the syntactic parameters and at the morphological subtrees for the morphological parameters. The morphosyntactic parameters would need to be evaluated at the level of the correspondence $\Gamma_{SM}$ that determines the compatibility of syntactic and morphological
data and the operations $\gamma_{\cS\cO,\cM\cO}$ that assemble the morphosyntactic trees.

There are two ways to consider the mechanics behind how to evaluate the morphosyntactic trees at the level of their subtrees:
\begin{enumerate}
    \item The parameter filtering mechanism must take as input triples 
    $(T, F, \gamma_{\cS\cO,\cM\cO})$ of a syntactic tree $T \in \mathcal{SO}$, the forest of morphological trees $F \in \cW_\cM$ which will be inserted at their leaves, but {\em have not yet been inserted}, and the operation dictating their insertion.
    \item The parameter filtering mechanism takes as input the fully-assembled, planarized, vocabulary-item-inserted morphosyntactic trees, which the filtering mechanism first and foremost disassembles into the syntactic tree and the morphosyntactic forest.
\end{enumerate}

A first impression would be that these approaches are identical. However, the sets of morphological and syntactic components of a morphosyntactic tree prior to assembly of the morphosyntactic tree are not identical to those components after constructing and then deconstructing those trees, because of the possible action of the Distributed Morphology
operations on the assembly operations $\gamma_{\cS\cO,\cM\cO}$, as analyzed in \cite{senturia_algebraic_2025}.
We recall the relevant facts in \S \ref{DMsec}.

\subsection{Distributed Morphology action}\label{DMsec}

In \cite{senturia_algebraic_2025} we interpreted the operations of Distributed Morphology as acting
on the set of assembly operations $\gamma_{\cS\cO,\cM\cO}$. We give here an alternative but
equivalent description, more similar to the usual way they are described in the linguistic literature,
where we emphasize how the syntactic and morphological subtrees of a morphosyntactic objects
are modified. 

    Let $T$ be a morphosyntactic tree resulting from the insertion process described in Section \ref{sec:morph}, that is, a morphosyntactic tree 
    $$ T = \gamma_{\cS\cO,\cM\cO}(S, M_1,\ldots, M_n) $$
    comprised of a syntactic subtree $S$ whose $n$ leaves now contain morphological feature bundle subtrees
    $M_1, \cdots, M_n \in \widetilde\cM\cO$. After this tree undergoes one or more operation of Distributed Morphology (fission, fusion, impoverishment, and obliteration), it yields some new morphosyntactic tree $T^\prime$ whose  syntactic subtree $S^\prime$ and the morphological subtrees $M'_\ell \in \widetilde\cM\cO$ at the leaves $\ell \in L(S')$
    are necessarily different structures than the original syntactic subtree $S$ and morphological trees $M_i$. The nature of the DM operations is to fundamentally alter, in some way, the morphological substructures of the tree, which in turn has the capacity to change one or more syntactic nodes of the tree as well (in the case of fission and fusion). 

    That is, for the decomposition of $T^\prime$ into its morphological trees $M_\ell'$ and syntactic subtree $S^\prime$, it is necessarily the case that either $S \neq S^\prime \text{ and/or } F \neq F^\prime$ (or both), where
    we write $F=M_1 \sqcup \cdots\sqcup M_n$ and $F' =M'_1 \sqcup \cdots\sqcup M'_{n'}$ for the forests of the
    morphological subtrees. 

    In particular, each operation of Distributed Morphology has the following effect on the syntactic and/or morphological subtrees:
    \begin{enumerate}
        \item {\em Fusion}: the number of connected components of the morphological forest decreases by one, $b_0(F^\prime) = b_0(F) - 1$, and so does the number of leaves of the syntactic subtree $\# L(S^\prime) = \# L(S) - 1$,
              hence $S \neq S^\prime \text{ and } F\neq F^\prime$.
        \item {\em Fission}: number of components of the morphological forest and number of leaves of the syntactic subtree each grow by one, $b_0(F^\prime) = b_0(F) + 1$ and $\# L(S^\prime) = \#L(S) + 1$, hence again $S \neq S^\prime \text{ and } F\neq F^\prime$.
        \item {\em Obliteration}: the number of components of the morphological forest decreases by one, $b_0(F^\prime) = b_0(F) - 1$, so $F\neq F^\prime$, while the syntactic tree stays the same, $S = S^\prime$.\footnote{Depending on the form one decides the insertion of the empty tree into one of the leaves of the syntactic subtree should take, as discussed in \cite{senturia_algebraic_2025}, this can modify the labeling of the underlying syntactic leaf. Then technically the two syntactic substructures before and after this operation are different, but only superficially via a relabeling: the underlying tree structure of $S^\prime$ is not affected.}
        \item {\em Impoverishment}: a components $M$ of the forest  $F$ is targeted by the Impoverishment operation $\bI_{B\subset B_v}$, where $B_v$ is the root feature bundle label of $M$, and $B$ are the subset of features to be impoverished. Suppose that $\bI_{B\subset B_v} : M \mapsto M^\prime$. Then $M\neq M^\prime$ with $M^\prime$ the
        resulting component of $F^\prime$, meaning that  $F\neq F^\prime$, but again $S = S^\prime$.
    \end{enumerate}

In particular, decomposing the morphosyntactic tree into the morphological forest and the syntactic subtree enables the parameter filtering process to take into account any modifications to the morphological  structures that have occurred due to operations of Distributed Morphology. In other words, the morphological feature bundle structures (and potentially the syntactic substructure) are modified as soon as one or more DM operations have taken place, meaning that the morphological forest whose trees are located at the leaves of the syntactic tree after any DM operations is necessarily distinct from the morphological forest originally inserted into those leaves by the insertion operation $\gamma_{\cS\cO,\cM\cO}$. 

As we discussed in \cite{senturia_algebraic_2025} the DM operations of fusion and fission provide flexibility
on the location of the boundary between morphology and syntax, as these operations can be seen as pushing
the boundary upward into syntax or downward into morphology. In Externalization, however, this flexibility becomes
limited in a language-specific way, with more or less flexibility exhibited by different languages (more synthetic or
analytic). In the model of parametric variation that we present here, these differences can be formulated in
terms of a comparison between the filtering by parameters of a morphosyntactic tree and of its image under
the fusion/fission DM operations. Thus, it may happen that a particular morphosyntactic object does not pass
the filtering by parameters of one particular language, but one of its transformations under the DM operations does. 

Even if no operations of Distributed Morphology occurred, there is still a superficial difference that has occurred after the assembly of morphosyntactic objects that renders the syntactic and morphological subtrees distinct from those prior to insertion: the labels of the nodes that are the roots of the morphological tree and the leaves of the syntactic tree have been relabeled according to the correspondence $\Gamma_{SM}$. More specifically, as in \cite{senturia_algebraic_2025}, the roots of the morphological trees are labeled with feature bundles and the leaves of the syntactic trees are labeled with lexical items and syntactic features. When the morphosyntactic trees are assembled via the correspondence $\Gamma_{SM}$ by matching the feature bundles at the roots of the morphological trees with the lexical items and syntactic features at the leaves of the syntactic tree, the resultant morphosyntactic tree labels the new nodes which are at the boundary of the two (where the syntactic leaf $\alpha$ is now a morphological tree's root with feature bundle $B$) with the pair $(\alpha,B)$ a 
point $(\alpha,B)\in \Gamma_{SM}$ of the correspondence. 

In particular, this means that the decomposition of a morphosyntactic tree into the syntactic subtree and the morphological subtrees would maintain these modified labels at the syntax-morphology boundary, meaning that the resultant trees are slightly different than simply taking the syntactic tree and morphological forest prior to morphosyntactic tree assembly. 
The labels $(\alpha,B)$ of the leaves of the syntactic subtree contain information about the morphological trees (their root feature bundles $B$) that are inserted, and of the morphological subtrees' root label, contain the 
 leaf information $\alpha$ of the syntactic leaf they were inserted into. 
 The utility of this labeling is that the syntactic and morphological parameters can then take into account this information when evaluating the syntactic and morphological parameters on these subtrees, including those parameters that are genuinely morphosyntactic (and not just either syntactic or morphological), which depend on the pair $(\alpha,B)$,
 rather than separately on $\alpha$ or $B$.

\subsection{Coproduct and quotients} \label{QuotSec}

As mentioned in Section \ref{sec:syntax}, the coproduct plays a crucial role in the Hopf-algebraic nature of syntactic workspaces and the mathematical formulation of Merge. 
Recall that there are three forms of the coproduct $\Delta$, which we denote by $\Delta^c,\Delta^d, \Delta^\rho$. These are built from the three corresponding quotient types: the contraction quotient $/^c$, the deletion quotient $/^d$, and the remainder quotient $/^\rho$. 
Notably, the deletion coproduct is used in Internal Merge and in the modeling of Merge as a dynamical system, the remainder quotient is used in morphology, and the contraction quotient has been used at the syntax-semantics interface and Externalization (because of the importance of the trace in those settings).

The contraction quotient $T/^c T_v$ shrinks the subtree $T_v$ to its root vertex $v$,
which becomes a new leaf (the trace) labelled by the label $\alpha$ originally carried by the head leaf of $T_v$ 
(possibly with additional labeling by coloring in the filtering by theta roles and by phases). One has $\# L(T/^c T_v)=
\# L(T) - \# L(T_v)+1$. The deletion quotient 
$T/^d T_v$ is obtained by removing $T_v$ and the edge above $v$ and shrinking an edge to eliminate 
the resulting non-branching vertex, so that one obtains a full binary tree with $\# L(T/^d T_v)=\# L(T)-\# L(T_v)$. 
The remainder quotient $T/^\rho T_v$ is obtained by by removing $T_v$ and the edge above $v$, and
keeping the non-branching vertex (so it is a binary tree that is not full). The case of a quotient $T/F_{\underline{v}}$
is analogous with the quotient operation applied to each component $T_{v_i}$ of 
$F_{\underline{v}}=T_{v_1}\sqcup \cdots \sqcup T_{v_r}$. 

The following example illustrates the three cases of quotient explicitly.

\begin{ex}\label{def:3quotient}{\rm
    For $T = \begin{forest} for tree = nice empty nodes
        [[$\alpha$][[$\beta$][[$\gamma$][$\delta$]]] ]       
    \end{forest}$, let $T_v = \begin{forest} for tree = nice empty nodes
        [[$\gamma$][$\delta$]]      
    \end{forest}$ be the substructure to be extracted.
    
    The four possible quotient types are:
    \begin{enumerate}
        \item The {\em contraction quotient}, $/^c$, which contracts the substructure to be removed $T_v$ to the root vertex $v$ (the parent node of $\alpha$ and $\beta$). It is labeled with the strikethrough of the leaf labels contained in the tree that was contracted.   (We refer the reader to \cite{MarXiao} and \cite{MLHB} for a more extensive discussion of the contraction
        coproduct and its properties, and the labeling of the trace leaf, where the symbol \sout{$\{ \gamma \text{ } \delta\}$} should be understood as a labeling by a head function.) 

        $$T/^cT_v = \begin{forest} for tree = nice empty nodes
        [[$\alpha$][[$\beta$][\sout{$\{ \gamma \text{ } \delta\}$}]] ]       
    \end{forest}.$$
    
    \item The {\em full-copy} quotient (see \cite{MLHB}) designed to refine the contraction quotient to account for
    additional aspects of the copy-theory of movement, where instead of a contraction of the extracted $T_v$, a copy of
    the same $T_v$ is kept at its original location but marked as trace of movement.
        
        \item The {\em remainder quotient}, $/^\rho$, removes the substructure $T_v$ by cutting the edge above $v$. Note that this introduces a unary-branching vertex into the tree. We show this in two steps (where the dashed edge signifies the location of the cut, below which the structure is deleted):

        $$T/^\rho T_v = \begin{forest} for tree = {nice empty nodes}
        [[$\alpha$][[$\beta$][, edge = dashed [$\gamma$][$\delta$]]] ]       
    \end{forest} \rightarrow \begin{forest} for tree = nice empty nodes
        [[$\alpha$][[$\beta$]] ]       
    \end{forest}$$
        \item The {\em deletion quotient}, $/^d$, deletes the substructure to be removed $T_v$ in the same way as the remainder quotient (cutting the edge above $v$), but then in addition it collapses, i.e. removes, the remaining unary node, which preserves the binarity of the tree. Note that this does not remove any additional information from the structure, since the internal nodes are unlabeled. We show this in three steps:

        $$T/^dT_v = \begin{forest} for tree = {nice empty nodes}
        [[$\alpha$][[$\beta$][, edge = dashed [$\gamma$][$\delta$]]] ]       
    \end{forest} \rightarrow \begin{forest} for tree = nice empty nodes
        [[$\alpha$][[$\beta$]] ]       
    \end{forest} \rightarrow \begin{forest} for tree = nice empty nodes
        [[$\alpha$][$\beta$]]      
    \end{forest} $$
    \end{enumerate}
    
}\end{ex}

The contraction coproduct, which labels the trace of the structure quotiented out, is used by \cite{marcolli_mathematical_2024} in the syntax-semantics interface where the labelled trace 
is needed for interpretation. In comparison, it is argued that the deletion coproduct pertains to the form of the syntactic structure used during the process of Externalization. This dichotomy is not as strict as it may seem, but it will not be discussed in
any more detail in the present paper.
The use of the coproduct $\Delta^d$ in Externalization simply corresponds to the fact that
the trace is not expressed in Externalization. However, when one wants to describe the process of
parametric filtering in Externalization, it is useful to also consider the coproduct $\Delta^c$, specifically
in the case of the separation of morphological and syntactic subtrees, where the labels at the leaves
need to be preserved for parameter evaluation. 

In \cite{senturia_algebraic_2025}, the third form of the quotient and coproduct, the remainder quotient, is used for deconstructing feature bundle structures in morphology and the morphology-syntax interface, and to formulate the
DM operations of Impoverishment. 

 In Section \ref{sec:VI}, the contraction coproduct will again be used in the process of vocabulary insertion in order to decompose the morphosyntactic trees into syntactic and morphological substructures so that the morphological feature bundle structures can be identified and associated to their corresponding vocabulary items. For now we focus
 on the problem of parameter filtering.

\subsection{Decomposition of morphosyntax into morphology + syntax}\label{sec:decomp}

In order to formulate parameter filtering, we will use the contraction coproduct. In particular, similar to the case of vocabulary insertion, parameter filtering requires morphosyntactic trees to be disassembled into syntactic and morphological subtrees, so that syntactic and morphological parameters can be separately evaluated. This separation
makes it possible to reduce the problem to sufficiently small structures for which spectral encoding is faithful, and also
to separate cases where the spectral encoding by the LDM suffice (syntactic parameters), from those where one needs to use the VDM (morphological parameters). The fact that bundles of morphological features are generally of more limited size than syntactic objects allows for full spectral encoding for both cases, as discussed in \S \ref{LDMSpecSec}.

For the purpose of the following lemma, we consider a morphosyntactic tree $T \in \mathcal{MS}$ where
none of the syntactic leaves is a trace of previous movement. This is not a realistic assumption as syntactic
trees are built by a combination of External and Internal Merge, with the latter creating trace-labelled leaves
when the contraction coproduct is used. This simplification is simply for illustrative examples, as the
extraction term in the coproduct $\Delta^c$ has a simpler form when no previous traces of movement are
present (see \cite{MarXiao}). We comment briefly on the more general case below. 

\begin{lem}\label{SMtermcoprod}
Consider $T \in \mathcal{MS}$, a morphosyntactic tree whose syntactic subtree (considered with leaf labels $(\alpha_\ell, B_\ell)\in \Gamma_{SM}$) we call $T^\prime$ and whose morphological forest $F=\sqcup_\ell M_\ell$ 
(again with root vertex of each $M_\ell$ labeled by $(\alpha_\ell, B_\ell)\in \Gamma_{SM}$). 
Then the coproduct $\Delta^c(T)$ contains exactly one summand that is of the form
$$F \otimes T/^c F = \sqcup_\ell M_\ell \otimes T^\prime \, . $$
That is, this particular term of the coproduct $\Delta^c$ contains in the left channel  the forest of morphological trees
$M_\ell$  with root labels $(\alpha_\ell,B_\ell)\in\Gamma_{SM}$, and contains the right channel $T^\prime$, the syntactic subtree of the morphosyntactic tree, with leaf-labels $(\alpha_\ell,B_\ell)\in\Gamma_{SM}$. 
\end{lem}

\proof Each term of the coproduct $\Delta^c(T)$ is either primitive (no cut) or determined by an
admissible cut $C$ at a collection of edges of $T$, no two of them on the same path from
the root to one of the leaves. There is exactly one such cut located at each of the edges
above the root vertex of one of the $M_\ell$ trees (leaf vertex of the $S$ tree). This term
has in the left-channel of the coproduct the extracted forest, which consists of the 
morphological subtrees $F=\sqcup_\ell M_\ell$ and in the right-channel the tree $S$, with
the leaves marked by the data $(\alpha_\ell, B_\ell)\in \Gamma_{SM}$, where $B_\ell$ is the morphological
feature bundle at the root of $M_\ell$ and $\alpha_\ell\in \cS\cO_0$ the lexical item/syntactic
feature at the leaf of $S$.
\endproof

\smallskip

Note here that the labeling rule for the new leaf $v$ created by the contraction quotient $T/^T_v$
is different from the purely syntactic case: here it does not just carry the head label
$\alpha_\ell$  (which agrees with the head-function prescription as $\alpha_\ell = \alpha_{h_T(\ell)}$ 
for any head function on $T$), but it also carries the associated morphological bundle $B_\ell$ hosted
at the root of $M_\ell$. 

\smallskip

If the syntactic subtree $T^\prime$ has leaves $\ell$ that are marked as traces of previous
movement, then coassociativity of the $\Delta^c$ coproduct impose that all these previous
traces also appear on the left-channel of the coproduct for correct bookkeeping. Thus, in that
case we would have in the left-channel a larger forest $\sqcup_\ell M_\ell \sqcup A$, where $A$
is the set of all the trace leaves. (Note that no traces occur inside the morphological subtrees.) 
In this case, instead of just applying $\Delta^c$ one applied $(\Pi\otimes {\rm id})\circ \Delta^c$
where $\Pi$ is the projection that sends the trace components to $1$ and the
non-trace components $M_\ell$ to themselves (see \cite{MarXiao} for more details on these
projections and on the structure of the coproduct $\Delta^c$).

\smallskip

Then the morphological parameters can be evaluated on the contents of the left channel of $\Delta^c$, 
and the syntactic parameters can be evaluated on the contents of the right channels. We can think of this
process as filtering projectors, defined as linear projectors on the vector space 
$\cV(\cW_{\cM\cS})\otimes \cV(\cW_{\cM\cS})$, with $\cV(\cW_{\cM\cS})$ the linear space 
spanned by the morphosyntactic workspaces. In this form, this filtering projection would
apply to all terms in the coproduct, evaluating to zero any term $F\otimes T/^c F$ where 
$F$ is not fully morphological or $T/^c F$ not fully syntactic. Since
there is only one term that has this separation with a fully morphological forest in the left channel
and s fully syntactic tree in the right channel, the parametric filtering of $\Delta^c(T)$ consists of just the
filtering of $\sqcup_\ell M_\ell \otimes T^\prime$,

We think of parameters as projections $\Pi$ that act on any given generator $T$ by either keeping it 
(mapping it to itself, $\Pi(T)=T$) or rejecting it (mapping it to zero, $\Pi(T)=0$). An object $T$ is kept (it passes
the filter) if it conforms to the rule that the parameter is expressing, and is rejected (it does not pass
the filter) if it violates the rule. With this formulation, we can distinguish syntactic, morphological, and
morphosyntactic parameters according to which parts of the morphosyntactic tree the projection acts on,
as follows.

\begin{defn}\label{parametersPSM}{\rm
In the filtering performed by parameters, we have three kinds of projections 
$\Pi_S$, $\Pi_M$ and $\Pi_{SM}$ where
\begin{enumerate}
\item $\Pi_S$ is of the form $\Pi_S= {\rm id} \otimes \pi_S$, acting only on the syntactic tree
$T^\prime$ in the right channel, with the result
$$ \pi_S(T^\prime)=T^\prime \ \ \  \text{ or } \ \ \  \pi_S(T^\prime)=0 $$
depending only on the datum $(\alpha_\ell)_{\ell\in L(T^\prime)}$ and not on the full
datum $(\alpha_\ell, B_\ell)\in \Gamma_{SM}$.
\item $\Pi_M$ is of the form $\Pi_M=\pi_M \otimes {\rm id}$, 
acting only on the forest $\sqcup_\ell M_\ell$ in the left channel, with the action
$$ \pi_M(M_\ell)=M_\ell  \ \ \  \text{ or } \pi_M(M_\ell)= 0 $$
depending only on the datum $B_\ell$ (not on the full datum $(\alpha_\ell, B_\ell)\in \Gamma_{SM}$)
and with
$$ \pi_M(F)=F \ \ \ \text{ iff } \pi_M(M_\ell)=M_\ell \ \  \forall \ell \in L(T^\prime) $$
and $\pi_M(F)=0$ otherwise.
\item $\Pi_{SM}$ is of the form $\Pi_{SM}=\pi_{M,\Gamma}\otimes \pi_{S,\Gamma}$
where both results
$$ \pi_{S,\Gamma}(T^\prime)=T^\prime \ \ \  \text{ or } \ \ \  \pi_{S,\Gamma}(T^\prime)=0 $$
$$ \pi_{M,\Gamma}(M_\ell)=M_\ell  \ \ \  \text{ or } \pi_{M,\Gamma}(M_\ell)= 0 $$
with $\pi_{M,\Gamma}(F)$ determined as in the case of $\pi_M$, depends on the full
datum $(\alpha_\ell, B_\ell)\in \Gamma_{SM}$ for $\ell\in L(T^\prime)$ and not just
separately on either $\alpha_\ell$ or $B_\ell$.
\end{enumerate}
We refer to these three types of filtering as syntactic parameters, morphological parameters,
and morphosyntactic parameters. 
We write $\Pi=\Pi_{\cL}$ for a choice $\cL$ of a specific language to emphasize that
these projections are language specific and depend on the setting of parameters for
that particular language. We can then similarly write
$$ \Pi_\cL = \pi_{M,\cL}\otimes \pi_{S,\cL} $$
with $\pi_{S,\cL}=\pi_S \circ \pi_{S,\Gamma}$ and $\pi_{M,\cL}=\pi_M \circ \pi_{M,\Gamma}$.
}\end{defn}

\begin{rem}\label{Picomm}{\rm
The three projectors $\Pi_{\cL,S}$, $\Pi_{\cL,M}$ and $\Pi_{\cL,SM}$ commute (since they are diagonal in the
same basis), so we can think of the overall  parametric filtering as a single projector
$$\Pi _\cL= \Pi_{\cL,S} \circ \Pi_{\cL,M} \circ \Pi_{\cL,SM}$$ where the order of composition does not matter.
}\end{rem}

 We will discuss the setting of parameters more in detail in the rest of this paper
(see also further discussion of these topics in the companion paper \cite{marcolli-huijbregts_berwick}).

One can think of the morphosyntactic parameters as evaluated on the operations 
$\gamma_{\cS\cO,\cM\cO}$ that assemble the morphosyntactic trees, as these are 
the only operations that combine all information about the morphosyntactic trees: the syntactic subtree, 
the morphological subtrees, and how the latter are inserted into the former. 

\begin{lem}\label{gammaSOMOLlem}
The parameter filtering projections $\pi_{M,\cL}$ and $\pi_{S,\cL}$ of Definition~\ref{parametersPSM}
select a part $\gamma_{\cS\cO,\cM\cO}^\cL$ of the syntax-morphology operadic gluing map $\gamma_{\cS\cO,\cM\cO}$, which is adapted to the parameter-filtering of the language $\cL$,
\begin{equation}\label{gammaSOMOL}
\gamma_{\cS\cO,\cM\cO}^\cL =\gamma_{\cS\cO,\cM\cO} \circ \pi_{S,\cL}\otimes \pi_{M,\cL}^{\otimes n} :
\cS\cO_n \times \widetilde\cM\cO_{k_1} \times \cdots \times \widetilde\cM\cO_{k_n} \to \cM\cS_{k_1+\cdots+k_n} \, . 
\end{equation}
\end{lem}

\proof
As in Definition~\ref{parametersPSM}, the parametric filtering $\Pi_{SM,\cL}$ acts as $\Pi_{SM,\cL}=\pi_{S,\Gamma,\cL}
\otimes \pi_{M,\Gamma,\cL}$, where both projections depend on the datum 
$(\alpha_\ell, B_\ell)\in \Gamma_{SM}$, since we can describe the action on  
$$ \gamma_{\cS\cO,\cM\cO} : \cS\cO_n \times \widetilde\cM\cO_{k_1} \times \cdots \times \widetilde\cM\cO_{k_n} \to \cM\cS_{k_1+\cdots+k_n} $$ 
by passing to the linear spaces spanned by the syntactic and morphological trees and extending by 
multilinearity
$$  \gamma_{\cS\cO,\cM\cO} : \cV(\cS\cO_n) \otimes \cV(\widetilde\cM\cO_{k_1}) \otimes \cdots \otimes \cV(\widetilde\cM\cO_{k_n}) \to \cV(\cM\cS_{k_1+\cdots+k_n}) $$ 
and mapping
$$ \gamma_{\cS\cO,\cM\cO}  \mapsto \gamma_{\cM\cO,\cS\cO}  
\circ \pi_{S,\cL}\otimes \pi_{M,\cL}^{\otimes n} \, . $$
In this formulation the outcome of parameter filtering are morphosyntactic trees, which
can be described as assembled by the
operation $\gamma_{\cM\cO,\cS\cO}  \circ \pi_{S,\cL}\otimes \pi_{M,\cL}^{\otimes n}$.
\endproof

We will return to this description in \S \ref{vocinsSec}.

It is convenient, to the purpose of modeling vocabulary insertion (see \S \ref{vocinsSec}) that we think
of $\Pi_\cL$ as acting on the syntactic subtree and morphological forests as described above.
We have so far only considered parameters that do not affect ordering (planarization) of trees.
Filtering the separate syntactic and morphological trees will then 
allows us to also separately planarize these trees (with different language-specific
order rules for syntax word order and for morphemes). 
In this form, the output of the parameter filtering is the morphosyntactic tree in this decomposed form: the unique term of the coproduct $\Delta^c$ with
a morphological forest in the left channel and a syntactic tree in the right channel. 
We will show in \S \ref{WordOrdSec} how planarization of trees can be incorporated into the
filtering process, which will further refine the description in Definition~\ref{parametersPSM}
and Lemma~\ref{gammaSOMOLlem}.

The vocabulary insertion step, succeeding this parameter filtering step, will then receive a morphosyntactic 
tree already accepted by parameter fitering of the given language, in this decomposed form. 
In this way, vocabulary insertion is being handed directly the relevant morphological feature bundle structures to be associated to vocabulary items, as well as the language that the vocabulary items need to be specified for. 
This will be described in \S \ref{vocinsSec} in terms of correspondences.

In what follows, we discuss the implementation of  parameter filtering.

\section{Syntactic parameters as hyperplane arrangements} \label{ParHypPlSec}

As we discussed above, morphosyntactic trees generated by the syntactic and morphological workspaces and the morphosyntactic operad-insertion operations $\gamma_{\cS\cO,\cM\cO}$ 
are filtered in Externalization so that specific languages only accept those morphosyntactic trees 
which conform to the parameter settings of that language.

We claim that this operation of parameter filtering can be formulated as a problem of 
separating a set of points in Euclidean space using a configuration of hyperplanes (a hyperplane arrangement). 
In order to proceed, we define the process of embedding the morphosyntactic trees into 
Euclidean space via their spectra.

As above, we restrict our attention here to parameters (syntactic, morphological, or morphosyntactic) that
do no concern word order (planarization of trees). The word order parameters behave differently and need
to be examined separately. Thus, since the parameters we consider do not deal with planar structures,
all the trees (syntactic, morphological, or morphosyntactic) are here assumed to be non-planar.

A parameter (syntactic, morphological, or morphosyntactic) depends on features present at the leaves
(syntactic features, morphological features and feature bundles, or the correspondence relating them),
and on their configurations. 
Thus, we can describe the parametric-filtering process in the following way.

\begin{defn}\label{ParamFeatures}{\rm 
Given a (multi)set $\Phi$ of features and a fixed number $n$ of leaves decorated
by features in $\Phi$, a parameter partitions the set $\fT_{\Phi,n}$ of all possible
binary rooted trees  (full in the syntactic case), with $n$ leaves labelled by $\Phi$, 
into two disjoint subsets: those that adhere to 
that parameter (that pass the filter, are accepted) and those that do not (that are filtered out, are rejected). 
In the case of morphological trees we consider the set $\fT^{\leq 2}_{\Phi,n}$ of at most binary rooted trees 
that also admit non-branching vertices. 
}\end{defn}

The purpose of the spectral encoding of trees is then to reformulate this separation of points
in terms of a well known class of problems, namely the separation of points in Euclidean spaces
via hyperplane arrangements. 

\subsection{Separating points by hyperplane arrangements} \label{HypPlSec}

Suppose one is given a finite set $\cS=\{ x_1, \ldots, x_N \}$ of points in a Euclidean space $\R^N$,
and suppose the points of $\cS$ are assigned one of two possible labels, say a B/W color, so that
the set splits $\cS=\cS_B \sqcup \cS_W$ into the two subsets of black and white colored points. 

Each hyperplane $H\subset \R^n$ that does not contain any of the points of $\cS$
separates out the set $\cS$ into two parts, $\cS=\cS_{H,+}\sqcup \cS_{H,-}$, with $\cS_{H,\pm}=\cS\cap H^\pm$,
where $\R^n\smallsetminus H=H^+\sqcup H^-$. 

\begin{defn}\label{linsep}
The set $\cS$ with an assigned B/W coloring is {\em linearly definable} if there exists a 
hyperplane $H\subset \R^n$ such that $\cS_B=\cS_{H,+}$ and $\cS_W=\cS_{H,-}$
(or $\cS_B=\cS_{H,-}$ and $\cS_W=\cS_{H,+}$). 
\end{defn}

This need not be the case in general: a single hyperplane is in general not sufficient. 
A more flexible notion than linear definability is
{\em separation by hyperplane arrangements}.

\begin{defn}\label{hyparrdef}{\rm
A hyperplane arrangement $A$ in $\R^n$ is a finite union of affine hyperplanes 
$A=H_1\cup \cdots \cup H_r \subset \R^n$. Each hyperplane $H_i\simeq \R^{n-1}$ 
separates the ambient space $\R^n$ into two disjoint half-spaces  
$\R^n \smallsetminus H_i =H_i^+ \sqcup H_i^-$. If $f_i(u_1,\ldots, u_n)$ is the affine map
defining the hyperplane $H_i=\{ (u_1,\ldots, u_n)\in \R^n \,|\, f_i(u_1,\ldots, u_n)=0 \}$, then
$H_i^+=\{ f_i(u_1,\ldots, u_n)>0 \}$ and $H_i^-=\{ f_i(u_1,\ldots, u_n)< 0 \}$. 
For a hyperplane arrangement where all the hyperplanes intersect transversely, the 
complement $\R^n \smallsetminus A$ splits into a union of {\em open cells}
$$ \R^n \smallsetminus A = \bigsqcup_i C_i  $$
where each cell is an intersection of half-spaces $C_i = H_{1,\epsilon_1}\cap \cdots \cap H_{r,\epsilon_r}$
with $\epsilon_i \in \{ \pm \}$. 
}\end{defn}

\begin{defn}\label{nlinsep}
A hyperplane arrangement separating 
a bicolored set $\cS=\cS_B \sqcup \cS_W$ in $\R^n$ is an arrangement 
$A=H_1\cup \cdots \cup H_r$ with the property that $A \cap \cS =\emptyset$
and each cell $C_i$ in $\R^n \smallsetminus A$ contains only points of the same color. 

A bicolored set $\cS=\cS_B \sqcup \cS_W$ in $\R^n$ is {\em r-linearly definable}, if 
there is a hyperplane arrangement $A$ in $\R^n$ consisting or $r$ hyperplanes 
that separates $\cS=\cS_B \sqcup \cS_W$ and no arrangement with fewer than $r$ 
hyperplanes separates it. We call such $A$ a minimal separating hyperplane arrangement.
\end{defn}

Since for any finite set $\cS\in \R^n$ there is some hyperplane arrangement
with at most a single point of $\cS$ in each cell, it is clear that any $\cS=\cS_B \sqcup \cS_W$
can be separated by some hyperplane arrangement. The interesting property is what is the
{\em smallest} $r \in \N$ for which the bicoloring is $r$-linearly definable.

\subsection{Spectral embedding of unlabeled trees} \label{unlabSpSec}

As discussed in \S \ref{SpecSec}, we can associate to each syntactic tree $T$ its 
leaves distance matrix $D_{L(T)}$ and its spectrum $\Lambda_{D_{L(T)}}$. 
To each morphological tree $S$ we assign its vertex distance matrix $D_S$ and
its spectrum $\Lambda_{D_S}$. This gives maps 
$$ \Lambda_{D_L} : \fT_n  \rightarrow {\rm Sym}^n(\R) \ \ \ \text{ and } \ \ \ 
\Lambda_D : \fT^{\leq 2}_{n,N} \rightarrow {\rm Sym}^{N}(\R) \, , $$
with $N$ the number of vertices and $n$ the number of leaves.
The target space is a symmetric space since the spectrum is not an ordered set.
One can lift these to maps with values in $\R^n$ by ordering the $n$ eigenvalues 
of the spectrum $\Lambda_{D_{L(T)}}$ in non-increasing order.

\begin{defn}\label{spencodedef}
The spectral encodings of unlabelled binary rooted trees are given
by the maps
\begin{equation}\label{DSpEmbed}
 \Lambda_{D_L} : \fT_n  \rightarrow \R^n  \ \ \ \text{ and } \ \ \ 
\Lambda_D : \fT^{\leq 2}_{n,N} \rightarrow \R^N \, , 
\end{equation}
with $T \mapsto \Lambda^\downarrow_{D_{L(T)}}$, and $T\mapsto \Lambda^\downarrow_{D_T}$,
respectively, where $\Lambda^\downarrow_{D_{L(T)}}$ and $\Lambda^\downarrow_{D_T}$
are the vectors in $\R^n$ given by the $n$ eigenvalues of the respective spectra, listed in
non-increasing order,  $\lambda_1\geq \lambda_2 \geq \ldots \geq \lambda_n$.
\end{defn}

We take the non-increasing ordering as our default choice of ordering. We will discuss
in \S \ref{leaflabelgroupSec} how different orderings can be used. 

\begin{rem}\label{faithemb}{\rm
As we have recalled in \S \ref{SpecSec}, it is known that a syntactic tree $T$ with $n=\# L(T)\leq 16$
is faithfully encoded by the spectrum $\Lambda_{D_{L(T)}}$ and a morphological tree $S$ with
$n=\# L(S)\leq 5$  and $N=\# V(S)\leq 16$
is faithfully encoded by the spectrum $\Lambda_{D_S}$, in the sense that
the {\em tree topology} is uniquely determined by the spectral data.}
\end{rem}

There is an important point to clarify here: the distance matrices only encode {\em undirected} and {\em unlabelled}
graphs. So in particular, while it does encode the tree topology, it does not encode the labeling of the leaves.
It also does not encode planar embedding of trees, hence the restriction to the case of parameters that do not
affect word order.  We discuss word order parameters in \S \ref{WordOrdSec}.

In the case of morphological trees, where non-branching vertices are present, it is also necessary to
identify the root of the tree, which can be done by the labeling of the vertices (which as in the case of
leaves-labeling for syntactic trees is an additional datum): the inclusion rule on the labeling of a
vertex and its children identifies the root vertex.

\subsection{Spectral embedding and labelled leaves} \label{labSpSec}

In order to accommodate the different assignments of labels at the leaves, 
one can consider the set $\Phi^{L(T)}$ of all maps $\varphi: L(T) \to \Phi$, which give
all possible assignments of features in the set $\Phi$ to the leaves of the 
tree $T$. For $\# L(T)=n$, we can identify $\Phi^{L(T)}\simeq \Phi^n$.
The set of all trees $\fT_{\Phi,n}$ consists of copies $\fT_{\varphi,n}$, for each 
$\varphi\in \Phi^{L(T)}$, of the set $\fT_{[n],n}$ of abstract full binary rooted trees
with $n$ leaves labelled by $[n]:=\{ 1, \ldots, n \}$. Similarly, for the case of
$T\in \fT^{\leq 2}_n$, except that we also need to account for the labeling of the
internal vertices in this case. 

For any $\varphi\in \Phi^{L(T)}$, we can consider a copy of the same spectral
embedding  map \eqref{DSpEmbed}, 
\begin{equation}\label{DSpEmbed2}
 \Lambda_{D_L,\varphi} : \fT_{\varphi,n}  \rightarrow \R^n  \ \ \ \text{ and } \ \ \ 
\Lambda_{D,\varphi} : \fT^{\leq 2}_{\varphi,n,N} \rightarrow \R^N \, .
\end{equation}

\subsection{Parameters and hyperplane arrangements} \label{paramhypSec}

We first focus here on discussing the case of syntactic objects, rather than morphological objects,
which simplifies the discussion of labeling.

We denote by $\fH^n$ the set of affine hyperplane arrangements in $\R^n$.
We assume that parameters depend on features assigned at leaves so we write $\wp_\Phi$
for a parameter determined by the set of features $\Phi$. 
We can then describe parameters (syntactic, morphological, and morphosyntactic)  
in the following equivalent ways: 

\begin{defn}\label{paramdefn} {\rm Let $n$ be the number of leaves, and $n_{\rm max}$ as in Remark~\ref{nmaxrem}.
\begin{enumerate}
\item A (non-word-order) syntactic parameter $\wp_\Phi$ depending on a (multi)set $\Phi$ of syntactic features 
consists of a collection $\{ \wp_{\cL,\Phi,n} \}$ for $\cL$
ranging over languages and for $n\leq n_{max}$, where $\wp_{\cL,\Phi,n}$ is a bicoloring of the
sets $\Lambda_{D_L,\varphi}(\fT_{\varphi,n}) \subset \R^n$, 
\begin{equation}\label{param01sep}
 \Lambda_{D_L,\varphi}(\fT_{\varphi,n}) = \Lambda_{D_L,\varphi}(\fT_{\varphi,n})_0 \sqcup \Lambda_{D_L,\varphi}(\fT_{\varphi,n})_1 
\end{equation} 
where $\Lambda_{D_L,\varphi}(\fT_{\varphi,n})_{\cL,0}=\Lambda_{D_L,\varphi}(\fT_{\varphi,n,\cL,0})$
and $\Lambda_{D_L,\varphi}(\fT_{\varphi,n})_{\cL,1}=\Lambda_{D_L,\varphi}(\fT_{\varphi,n,\cL,1})$ with
$\fT_{\varphi,n,\cL,0}$ the subset of trees in $\fT_{\varphi,n}$ that are not viable syntactic objects 
in the language $\cL$ and $\fT_{\varphi,n,\cL, 1}$ is the subset of those that are valid in $\cL$. 
\item The syntactic parameter $\wp_\Phi$ consists of a collection 
$\wp_{\cL,\Phi,n}$ of maps, for all $n\leq n_{max}$,
\begin{equation}\label{syntparmap}
\wp_{\cL,\Phi,n}: \Phi^n \to \fH^n 
\end{equation}
that assign to $\varphi \in \Phi^n$ a minimal hyperplane arrangement 
$A_{\cL,\varphi} \in \fH^n$ that separates the bicoloring
\begin{equation}\label{bicolsep}
\Lambda_{D_L,\varphi}(\fT_{\varphi,n}) =  \Lambda_{D_L,\varphi}(\fT_{\varphi,n})_{\cL,0} \sqcup \Lambda_{D_L,\varphi}(\fT_{\varphi,n})_{\cL,1} \, . 
\end{equation}
\end{enumerate}  }
\end{defn}

\begin{rem}\label{nmaxrem}{\rm
Here $n_{max}$ is the largest size of syntactic objects that is
needed to fully determine the acceptability of syntactic objects for the
parameter $\wp_{\cL,\Phi}$. We are assuming here that $n_{max}\leq 16$,
while in \cite{marcolli-huijbregts_berwick}  the stronger assumption is
made that $n_{max}\leq 7$. }
\end{rem}

\begin{defn}\label{rsimple}
A parameter $\wp_\Phi$ is $r$-simple (or $r$-linearly definable) in $\cL$ if for the language $\cL$ if for all $n\leq n_{max}$
and for all $\varphi\in \Phi^n$, the minimal hyperplane arrangement $A=\wp_{\cL,\Phi,n}(\varphi)$ of \eqref{syntparmap}
has size at most $r$, namely $A=H_1\cup \cdots \cup H_k$ for some $1\leq k\leq r$, and $r$ is the smallest
integer with this property. 
If $r=1$, we just say that $\wp_\Phi$ is $\cL$-simple (or linearly definable in $\cL$).  
\end{defn}

Given any parameter $\wp_\Phi$, there is a collection $\underline{r}(\wp_\Phi)=\{ r_\cL \}_{\cL}$ of integers
$r_\cL \in \N$ such that $\wp_\Phi$ is $r_\cL$-simple in the language $\cL$. This is guaranteed
by the fact that there always exists a minimal hyperplane arrangement that separates the bicoloring
of the set $\fT_{\varphi,n}$ as in \eqref{bicolsep}. 

\begin{defn}\label{rdefSp}
We refer to the set $\underline{r}(\wp_\Phi)\subset \N$
as the {\em linear definability spectrum} of the parameter $\wp_\Phi$.
The integer 
\begin{equation}\label{rPhi}
 r_{\wp_\Phi}=\max_\cL r_\cL 
\end{equation}  
is the {\em linear definability bound} of the parameter $\wp_\Phi$.
It is the smallest integer such that the minimal hyperplane arrangement $\wp_{\cL,\Phi,n}(\varphi)$
of \eqref{syntparmap} has size at most $r_{\wp_\Phi}$ in every language $\cL$.
\end{defn} 

\begin{rem}\label{paramdefMor}{\rm 
The case of morphological parameters is analogous, replacing the sytactic trees $\fT_{\varphi,n}$ with
the morphological trees $\fT^{\leq 2}_{\varphi,n,N}$ and the LDM with the VDM.
The case of morphosyntactic parameters is then a combination of these two
cases where the (multi)set of features $\Phi$ involved consists of a (multi)set of
syntactic features (leaf-labels) and a (multi)set of morphological feature-bundles (leaf-labels and additional 
features at non-branching vertices) with the root labels related to the syntactic features
by the correspondence $\Gamma_{SM}$. A more detailed discussion of the syntax-morpohlogy
correspondence is given in \S\S \ref{VIcorrSec} and \ref{fincondSec}. }
\end{rem}

\begin{rem}\label{simpcomppar}{\rm 
In this formulation, 
parameters that would be {\em simple}
in every $\cL$ (i.e. such that $r_{\wp_\Phi}=1$) 
are the most elementary ones
that correspond to separation by a single hyperplane, 
so that the possible $\pm$ values of the parameter
would exactly correspond to the splitting into two
half spaces $H^\pm$ of the complement of a single
hyperplane, with the accepted trees on one side and 
the rejected ones on the other.

Parameters that have $r_{\wp_\Phi} > 1$ can be thought of as {\em composite},
in the sense that one needs $r_{\wp_\Phi}$ hyperplanes to set the parameter
(in at least some languages). Each hyperplane can be viewed as being itself 
an elementary parameter (though its linguistic interpretation may not be
directly transparent), which would suggest considering $\wp_\Phi$ not as
a fundamental variable but as a composite of $r_{\wp_\Phi}$ underlying
actual parameters. 
}\end{rem}

Although this is just a preliminary observation that we do not expand
on in this paper, this distinction may be relevant in further investigating
dependencies and relations between parameters.

\subsection{Comparing leaf labelings} \label{leaflabelgroupSec}

In the formulation given above, one needs to separately consider
each assignment $\varphi$ of labels in $\Phi$ to the set of leaves
and for each such assignment consider the separation \eqref{param01sep}
and a minimal hyperplane arrangement that realizes this separation
in the spectral embedding. 

For computational reasons, it would be more convenient to be
able to consider a single spectral embedding and hyperplane
arrangement search that works for all $\varphi$ simultaneously,
meaning that realizes the separation
$$ \cup_\varphi \Lambda_{D_{L,\varphi}} = (\cup_\varphi \Lambda_{D_L,\varphi}(\fT_{\varphi,n})_0) \sqcup (\cup_\varphi \Lambda_{D_L,\varphi}(\fT_{\varphi,n})_1) \, . $$

To be able to do this, we would need to be able to assign points in the same $\R^n$ to
all the elements of $\cup_\varphi \Lambda_{D_{L,\varphi}}$. 

At first it seems that one needs $n!$ points, with $n$ the number of leaves, 
and that one should be able to obtain as many points by permuting the
coordinates of the spectral encoding map \eqref{DSpEmbed}, namely
considering all the other possible orderings of the $n$ eigenvalues.
However, this does not quite achieve the right matching of sets of points
for two reasons.

\begin{enumerate}
\item The spectrum of the distance matrices in general has repeated eigenvalues.
For example, it is known (see Corollary~7 of \cite{KColl}) 
that the eigenvalue $\lambda=-2$ occurs in the spectrum $\Lambda_{D_{L(T)}}$
of a full binary rooted tree and number of times equal to the number of cherry
subtrees of $T$ (i.e.~the number of vertices of $T$ that are adjacent to two leaves).
Thus, one does not obtain $n!$ points by permuting the eigenvalues, but a smaller
number that depends on the multiplicities.
\item The trees themselves have symmetries (especially when considered without
any planar embedding), so there aren't really $n!$ different
assignments of labels at the leaves, as several among them would coincide 
due to the tree symmetries. 
\end{enumerate}

These two facts in fact can combine to still give, at least for sufficiently small
values of $n$, a viable way to combine the hyperplane arrangement construction
across the different possible label assignments $\varphi$. 

For example, for the two different tree topologies on $4$ leaves one has
LDM spectra
$$  T_1 = \Tree[ [ $\alpha$ $\beta$ ] [ $\gamma$ $\delta$ ] ]  
\ \ \ \ \ \   \Lambda^\downarrow_{D_{L(T_1)}} = ( 10, -2, -2, -6 ) $$
$$  T_2= \Tree[ $\alpha$ [ $\beta$ [ $\gamma$ $\delta$ ] ] ]  
 \ \ \  \ \ \  \Lambda^\downarrow_{D_{L(T_2)}} = ( 9.55, -2, -2.73,  -4.81 ) $$
where the respective LDMs are given by
$$ D_{L(T_1)} = \begin{pmatrix} 0 & 2 & 4 & 4 \\  2 & 0 & 4 & 4 \\  4 & 4 & 0 & 2 \\  4 & 4 & 2 & 0 \end{pmatrix}
 \ \  \text{ and } \ \ 
D_{L(T_2)} = \begin{pmatrix} 0 & 2 & 3 & 4 \\ 2 & 0 & 3 & 4 \\  3 & 3 & 0 & 3 \\  4 & 4 & 3 & 0 \end{pmatrix} \, . $$
Since $T_2$ has only simple eigenvalues, there are $4!=12$ points in $\R^4$ that can be obtained
by permuting the $(\lambda_1,\lambda_2, \lambda_3,\lambda_4)$ coordinates, while in the case of $T_1$,
that has two coincident $-2$ eigenvalues (two cherry subtrees), there are only $6$ different points
obtainable in this way. On the other hand, in the case of $T_2$, the assignment of labels at the leaves
can be counted as a choice (out of $4$) of the $\alpha$ feature at the top leaf, and a choice 
(out of the remaining $3$) of the $\beta$ label at the next leaf
(with the remaining unordered set of two features assigned to the cherry), hence $12$ choices, 
while in the case of $T_1$ there are more symmetries leading to just $3$ different choices of
a pair out of $4$
$$ \Tree[ [ $\alpha$ $\beta$ ] [ $\gamma$ $\delta$ ] ]  \ \  \ \ \ \ \ \  \Tree[ [ $\alpha$ $\gamma$ ] [ $\beta$ $\delta$ ] ] 
\ \   \ \ \ \ \ \ 
\Tree[ [ $\alpha$ $\delta$ ] [ $\gamma$ $\beta$ ] ]   $$
Thus, we see that in both cases we have exactly the right number of points in $\R^4$ obtained under
permutations of the coordinates of the point $\Lambda^\downarrow_{D_{L(T)}}$ to accommodate
the genuinely distinct label assignments at the leaves. Thus, all the possibilities would in this
case be faithfully encoded as a set of $15$ different points in $\R^4$. 

This means that we can choose a bijection between this set of points in $\R^4$ and the
different tree topologies with different leaf-labels assignments. Using this bijection, a 
parameter $\wp_\Phi$, with $\Phi=\{ \alpha,\beta,\gamma,\delta \}$, would for each language $\cL$
color each of these $15$ points in $\R^4$ with either $0$ or $1$ (the bicoloring $\wp_{\cL,\Phi.4}$).
We can then look for a single hyperplane arrangement that would separate these points according 
to this $\wp_{\cL,\Phi.4}$ bicoloring. The resulting evaluation of the linear definability spectrum
and bound will not depend on the chosen bijection, since different choices are related by
an overall permutation of the coordinates that would not change the number of hyperplanes
involved. 

More generally it is more difficult to check the matching of the number of points with
the number of distinct labelings, but for our purposes here we only need to verify it
for sufficiently small trees. In fact, we take here the more restrictive hypothesis as in
\cite{marcolli-huijbregts_berwick} that trees with at most $n=7$ leaves would suffice for
setting all syntactic parameters. This means $3$ different tree topologies for $n=5$,
$6$ for $n=6$ and $11$ for $n=7$. We can analyze these cases explicitly.

\subsubsection{Other examples of small structures}\label{smallcompSec}

As an illustration, we consider other syntactic objects with very small size (in number of leaves),
namely $n=3$ and $n=5$ leaves. 
(There is only one option, including labeling, for $n=2$ so we do not discuss that case.)

For $n=3$ there is a single tree topology and $3$ different leaf-labeling assignments. 
The LDM and its spectrum are given by
$$ \begin{pmatrix} 0 & 2 & 3 \\ 2 & 0 & 3 \\ 3 & 3 & 0  \end{pmatrix}  \ \ \  \Lambda^\downarrow =(5.358, -2, -3.358  ) $$
In this case there are $6$ different points given by permutations of the coordinates of $\Lambda^\downarrow$
but only $3$ different leaf assignments. Thus, one can choose a subset of the available points to use to
encode all the labelings.

For $n=5$ we have three different tree topologies.
$$ T_1=\Tree[ [ $x$ $x$ ] [ $x$ [ $x$ $x$ ] ] ] \ \ \ \ T_2=\Tree[ $x$ [ [ $x$ $x$ ] [ $x$ $x$ ] ] ] \ \ \ \  T_3=
\Tree[ $x$ [ $x$ [ $x$ [ $x$ $x$ ] ] ] ] \, . $$
The first has 
$$ \binom{5}{2} \cdot 3 = 30 $$
different labelings of the leaves, while the LDM gives 
$$ D_{L(T_1)} = \begin{pmatrix} 0 & 2 & 5 & 5 & 4 \\
2 & 0 &  5 & 5 & 4 \\  5 & 5 & 0 & 2 & 3 \\  5 & 5 & 2 & 0 & 3 \\ 4 & 4 & 3 & 3& 0 
\end{pmatrix}  \ \ \   \Lambda_{D_{L(T_1)}}^\downarrow =( 15.227, -2, -2, -3.053, -8.174 )\, , $$
so again there is a greater number $5!/2=60$ of different points obtained by permutations of coordinates,
so that a choice of half of them suffices to accommodate the different labelings. 
The second case has $5 \cdot 3=15$ different possible labeling of the leaves while the LDM gives
$$ D_{L(T_2)} = \begin{pmatrix} 
0 & 4 & 4 & 4& 4 \\
4 & 0 & 2 & 4 & 4 \\
4 & 2 & 0 & 4 & 4 \\
4 & 4 & 4 & 0 & 2 \\
4 & 4 & 4 & 2 & 0
\end{pmatrix}  \ \ \   \Lambda_{D_{L(T_2)}}^\downarrow =( 14.433, -2, -2, -4.433, -6 ) $$
which gives $5!/2=60$ points with permuted coordinates, so that again there are sufficiently
many points for choosing a subset of $15$ to encode the different leaf labelings. 
In the third case there are again $5\cdot 4 \cdot 3= 60$ possible assignments of labels
at the leaves, while we have
$$ D_{L(T_3)} = \begin{pmatrix} 0 & 5 & 5 & 4 & 3 \\
5 & 0 & 2 & 3 & 4 \\ 5& 2 & 0 & 3 & 4 \\  4 & 3 & 3 & 0 & 3 \\  3 & 4 & 4 & 3 & 0
\end{pmatrix}  \ \ \   \Lambda_{D_{L(T_3)}}^\downarrow =( 14.496, -2, -2.604, -3.195, -6.696 )\, . $$
So there are $120$ points with permuted coordinates where a choice of a subset of $60$ can
be used to accommodate the different leaf labelings.

\smallskip

This method can simplify the computational search for a minimal hyperplane arrangement,
but it introduces arbitrariness in the choice of the permuted spectral coordinates to assign to
different leaf labelings. This arbitrariness would have to be eliminated by optimizing over all
choices in the determination of the minimal size of the hyperplane arrangement, so that the
resulting computational cost does not seem to really differ from the method described
above that considers each leaf labeling separately. The idea of using symmetries on the
spectral coordinates will become very useful to encode assignments of planar structures,
and accommodating word order parameters, as we discuss in \S \ref{WordOrdSec}.

\section{Including word order parameters and planarization} \label{WordOrdSec}

One may assume that there exists an optimal independent choice of parameters in which  word order
parameters are fully decoupled from the remaining parameters, which pertain to other aspects of syntax and
morphology. Such assumption would imply that filtering by all the other parameters can be done completely
independently of planarization, which is separately determined by the word order parameters. 

Without making this stronger assumption, one would have to instead accommodate the
fact that some parameters may simultaneously filter out some tree topologies and select
among the possible planar embeddings. 

We show in this section that, with the setting considered above, where parameter
filtering is implemented by hyperplane arrangements separating points representing
trees through a spectral embedding, it is possible to also accommodate  word order
parameters that simultaneously select for both tree topologies and planarization,
so that we do not need to assume complete decoupling of word order parameters
from other syntactic parameters.

The starting point is the known property of the spectrum $\Lambda_{D(L(T))}$
of the leaf distance matrix of a binary rooted tree, \cite{graham_pollack_1971}. 

\begin{rem}\label{Spposneg}{\rm
Let $T$ be a non-planar full binary rooted tree with $n$ leaves.
The leaf distance matrix $D(L(T))$ is invertible. The spectrum $\Lambda_{D(L(T))}$   
contains a single positive eigenvalue and $n-1$ negative eigenvalues (counted with
multiplicities). }\end{rem} 

Let $\fT^{pl}_n$ denote the set of all planar full binary rooted trees
on $n$ leaves, with $\# \fT^{pl}_n=C_{n-1}$, the Catalan number. 

We can use this fact to obtain the following spectral embedding.

\begin{lem}\label{specrepplanar}
Let $T$ be a non-planar full binary rooted tree with $n$ leaves. Let $\Pi(T)$ denote
the set of all the $2^{n-1}$ possible planar embeddings of $T$. We write $T^\pi$,
the planar binary rooted tree obtained by planarizing $T$ using the planar embedding 
$\pi\in \Pi(T)$. Fix a choice of a bijection $\epsilon: \Pi(T) \to \{ \pm \}^{n-1}$, with
$\epsilon(\pi)=(\epsilon_{\pi,1},\ldots,\epsilon_{\pi,n-1})$ with each $\epsilon_{\pi,i} = +$ or 
$\epsilon_{\pi,i} = -$. The spectral encoding \eqref{DSpEmbed} extends to a spectral
encoding
\begin{equation}\label{DSpEmbPlanar}
\Lambda_{D_L,\Pi}: \fT^{pl}_n \to \R^n 
\end{equation}
with $T^\pi \mapsto \Lambda^{\epsilon(\pi)}_{D_{L(T)}}$, where $\Lambda^{\epsilon(\pi)}_{D_{L(T)}}$
is the vector in $\R^n$ of coordinates
$$ \Lambda^{\epsilon(\pi)}_{D_{L(T)}}=( \lambda_1, \epsilon_{\pi,1} \lambda_2, \ldots, \epsilon_{\pi, n-1} \lambda_n) $$
where the $\lambda_i>0$, for $i=1,\ldots,n$ satisfy
$$ (\lambda_1, -\lambda_2, \ldots, -\lambda_n)=\Lambda^\downarrow_{D_{L(T)}}\, . $$
The map $\Lambda_{D_L,\Pi}$ is 1-to-1 for all $n\leq 16$. 
\end{lem}

\proof Since the matrix $D(L(T))$ is invertible, all the eigenvalues are nonzero, so the set
$\{ (\lambda_1, \pm \lambda_2, \ldots, \pm \lambda_n) \}\subset \R^n$ contains $2^{n-1}$
distinct points. The choice of the bijection $\epsilon: \Pi(T) \to \{ \pm \}^{n-1}$ labels each one
of these points uniquely with one of the possible choices of planar embedding $\pi\in  \Pi(T)$.
The spectrum $\Lambda^\downarrow_{D_{L(T)}}$ uniquely encodes the non-planar tree $T$,
for number of leaves $n\leq 16$, as we have discussed earlier, so the set of points 
$\{ \Lambda_{D_L,\Pi}(T^\pi) \,|\, \pi\in  \Pi(T) \}$ bijectively encodes the set $\{ T^\pi \,|\, \pi\in  \Pi(T) \}$
and the set $\Lambda_{D_L,\Pi}(\fT^{pl}_n) \subset \R^n$ bijectively encodes the set $\fT^{pl}_n$, for any
$n\leq 16$. 
\endproof

We then have the following more general formulation of syntactic parameters that
includes the word order cases, presented in the same two equivalent formulations
previously discussed for the non-word-order case in Definition~\ref{paramdefn}.
Note that this allows for the possibility that the same parameter may involve a
choice of planarization (word order) and also a filtering of the abstract tree topology 
(non-word-order), so we do not have to assume these two types of parameters are
necessarily decoupled, although that was convenient to simplify some of our previous
discussions.

\begin{defn}\label{wordordparamDef} {\rm
\begin{enumerate}
\item A syntactic parameter $\wp_\Phi$, depending on a set $\Phi$, affecting word order 
consists of a collection $\{ \wp_{\cL,\Phi,\Pi, n} \}$ of bicolorings of the set $\Lambda_{D_L,\Pi}(\fT^{pl}_n)$.
\item The syntactic parameter $\wp_\Phi$ consists of a collection of maps $\wp_{\cL,\Phi,\Pi, n}: \Phi^n \to \fH^n$
to hyperplane arrangements, that maps each assignment $\varphi \in \Phi^n$ of features at the leaves to
a minimal hyperplane arrangement  that separates the bicoloring of $\Lambda_{D_L,\Pi}(\fT^{pl}_n)$.
\end{enumerate} }
\end{defn}

The same notion of $r$-linear definability we introduced above applies to these cases.

\section{Encoding morphological feature bundles with spectra} \label{morphencodeSec}

As we have discussed in \S \ref{sec:decomp}, 
the syntactic and morphological parameters need to be evaluated on the syntactic subtree and morphological feature bundle forest, respectively. The internal nodes of the syntactic subtrees are already unlabeled, so nothing more needs to be encoded there. However, the leaves of the syntactic subtree (coming from the right channel of the unique term of the contraction coproduct) contain labels from the correspondence $\Gamma_{SM}$. Similarly, the morphological feature bundle forests have those same labels at the roots, they have sets of features as labels at the other internal nodes, and they have individual features as labels at the leaves. Thus, all these additional data need to be also encoded to obtain
a good embedding for syntactic and morphological objects. We have discussed already in \S \ref{ParHypPlSec}
how to encode syntactic objects, with their leaf labelings by syntactic features, as points in Euclidean spaces
and realize syntactic parameters as hyperplane arrangements.

We consider morphological trees, where the leaves and the
internal vertices are labelled by morphological features and feature bundles (set theoretic
unions of morphological features). We also need to take into account the fact that morphological
trees include what we referred to in \cite{senturia_algebraic_2025} as extended morphological
objects, which are binary rooted trees that are not full, and may contain non-branching vertices
(with only one instead of two descendant branches). This introduces some differences that we
need to take into account in how to perform a similar spectral embedding that allows for the
evaluation of morphological parameters.

Unlike the syntactic structures, (extended) morphological feature bundle structures are distinct in two ways:

\begin{enumerate}
    \item Every node is labeled, not just the leaves.
    \item Unary branches are permitted, due to the action of the coproduct $\Delta^\rho$. 
 \end{enumerate}

(1) above indicates the need to encode labelings of internal nodes in addition to leaves. Moreover, 
(2)  implies that these encodings of internal node labels are indeed necessary, because unlike the case of morphological objects, extended morphological objects' internal node labels are not necessarily entirely determined by the labels of the children (as unary-branching nodes can add additional features to the labeling set without that feature being housed at a morphological leaf).

Thus, these two properties combined 
strongly suggested that the right type of spectral embedding for (extended) morphological
objects should be based on the vertex distance matrix instead of the leaves distance matrix.

\begin{figure}[h]
\begin{center}
\includegraphics[scale=0.4]{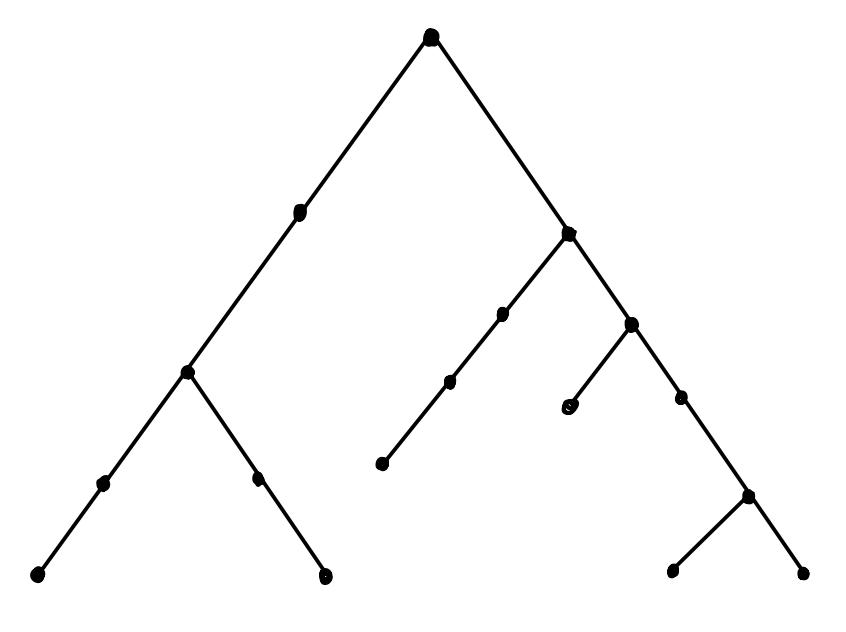}  
\includegraphics[scale=0.4]{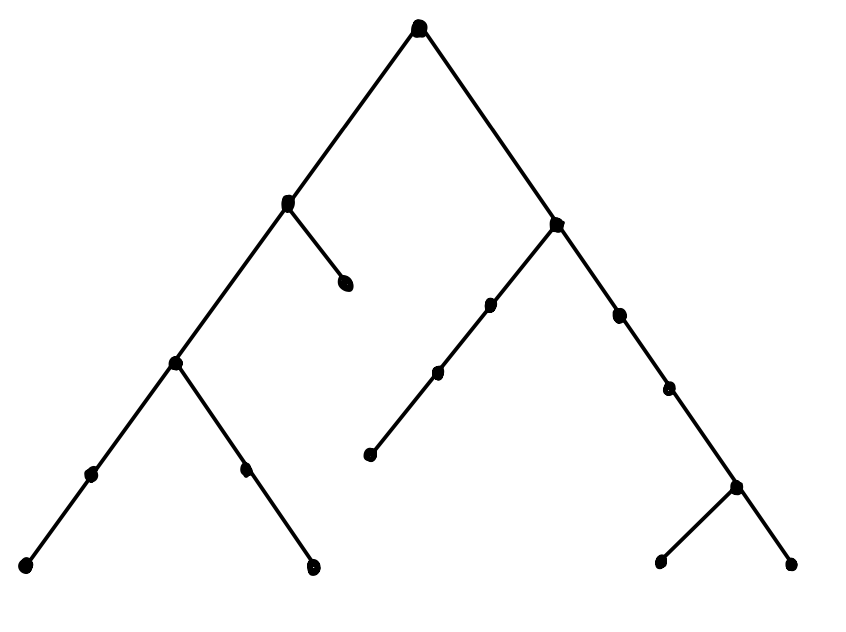} 
\caption{An example of two smallest size non-isomorphic non-full binary rooted trees with
the same spectrum of the vertex distance matrix. \label{MorTreesFig}}
\end{center}
\end{figure}

Figure~\ref{MorTreesFig} illustrates a smallest example of two non-isomorphic non-full binary rooted trees
that have the same spectrum of the VDM, as shown in \cite{mckay_spectral_1977}.
Any other example of the same smallest size is obtained from these by repositioning 
of the root vertex. These examples have $17$ vertices but only $6$ leaves. 

\begin{rem}\label{activeleavesM}{\rm 
The fact that the spectrum of the VDM (unlike the case of the LDM spectrum for full
binary rooted trees) fails to uniquely determine the tree already at $6$ leaves implies
that this model of realization of parameters has an interesting linguistic implication
on the difference between parameters that are syntactic and parameters that are
morphological. In the morphological case, this suggests that only less than $6$ ``active"
features (meaning features that are present at the leaves) can participate in 
a morphological parameter. 
}\end{rem}

Note however that feature bundles at the non-branching 
nodes can host additional morphological features that are not present at the leaves, due to the DM operations,
so that the example above could have at least $6$ additional features present
that have undergone impoverishment, and possibly a larger number. (It may also have a smaller
number in case of some features that are repeated.) 

One may worry that there would be in fact
no upper bound to the number of additional features that can be hosted at a
given number of non-branching vertices, since very large feature bundles
might have undergone impoverishment, but in fact an a priori bound exists, 
which is determined by the fact that the
morphological trees considers have to be suitable subtrees of morphosyntactic
trees, which means that the largest feature bundle $B$, the one hosted at the root,
has to satisfy the property that $(\alpha, B)\in \Gamma_{SM}$, where $\alpha\in \cS\cO_0$
is a syntactic feature and $\Gamma_{SM}$ is the correspondence matching possible
pairing of syntactic features and morphological bundles. For any $\alpha\in \cS\cO_0$
the number of possible feature bundles $B$ with $(\alpha, B)\in \Gamma_{SM}$ is finite.
This does not prevent the morphological objects $M$ themselves from being
unbounded, since one can have repeated features at different leaves (the DM operation 
of fission, for example, can create such cases). As we will argue more in detail in
\S \ref{fincondSec}, it is reasonable to assume that a stronger finiteness
condition holds for morphology that does not hold for syntax, namely that a
fixed syntactic feature and abstract vocabulary item $\alpha\in \cS\cO_0$ can
only pair with a finite set of morphological objects $M$. This notion of finiteness
is another way of phrasing the finiteness of the lexicon in contrast with the
countably infinite possibilities for phrases. 
In particular, this gives an overall fixed upper bound (since the set $\cS\cO_0$ itself
is finite) on the number of possible non-branching vertices and additional
feature hosted at those vertices, not represented at the
leaves. 

This overall finiteness of the morphological objects that are compatible with
syntactic objects is a significant difference between morphology and syntax,
where there is no upper bound on the size of syntactic objects. 

\begin{defn}\label{morPhiparams}{\rm
For a morphological parameter that depends on a set $\Phi$ of morphological features,
the assignments of features to the nodes of the morphological objects to be filtered
is now given by functions
$$ \varphi: V(T) \to \cP(\Phi) $$
that assign to a node a feature bundle, as subset of the set $\Phi$ of features,
hence an element in the power set $\cP(\Phi)$. 
It is the subset of maps satisfying $\Phi(v) \subseteq \Phi(w)$ when $w$ dominates $v$.
Equivalently $\varphi \in \cP(\Phi)^N$
where $N$ is the number of vertices of $T$. We still want to maintain
the property that only single features occur at the leaves, so we need to
restrict this set to only those $\varphi: V(T) \to \cP(\Phi)$ where
$$ \varphi |_{L(T)} : L(T) \to \Phi \, , $$
namely where the element $\varphi(\ell)\in \cP(\Phi)$, for $\ell \in L(T)$ is
a singleton (single feature rather than feature bundle), $\varphi(\ell)\in \Phi$. 
}\end{defn}

The spectral embedding for morphological trees and the filtering
by morphological parameters can then be described in the following way.

\begin{defn}\label{paramMordefn} {\rm 
\begin{enumerate}
\item A morphological parameter $\wp^{mor}_\Phi$ depending on a set $\Phi$ of morphological features 
consists of a collection $\{ \wp_{\cL,\Phi,n,N} \}$ for $\cL$
ranging over languages and for $N\leq N_{max}$ (number of vertices) and
$n\leq n_{max}$ (number of leaves), where $\wp_{\cL,\Phi,n,N}$ is a bicoloring of the
sets $\Lambda_{D,\varphi}(\fT^{\leq 2}_{\varphi,n,N}) \subset \R^N$, 
\begin{equation}\label{param01sep}
 \Lambda_{D,\varphi}(\fT^{\leq 2}_{\varphi,n,N}) = \Lambda_{D,\varphi}(\fT^{\leq 2}_{\varphi,n,N})_0 
 \sqcup \Lambda_{D,\varphi}(\fT^{\leq 2}_{\varphi,n,N})_1 
\end{equation} 
where $\Lambda_{D,\varphi}(\fT^{\leq 2}_{\varphi,n,N})_{\cL,0}=\Lambda_{D,\varphi}(\fT^{\leq 2}_{\varphi,n,N,\cL,0})$
and $\Lambda_{D,\varphi}(\fT^{\leq 2}_{\varphi,n,N})_{\cL,1}=\Lambda_{D,\varphi}(\fT^{\leq 2}_{\varphi,n,N,\cL,1})$ with
$\fT^{\leq 2}_{\varphi,n,N,\cL,0}$ the subset of (non full) binary trees in $\fT^{\leq 2}_{\varphi,n,N}$ 
that are not viable morphological objects in the language $\cL$ and $\fT^{\leq 2}_{\varphi,n,N,\cL, 1}$ 
is the subset of those that are valid in $\cL$. 
\item The morphological parameter $\wp^{mor}_\Phi$ consists of a collection 
$\wp_{\cL,\Phi,n,N}$ of maps, for all $n\leq n_{max}$,
\begin{equation}\label{syntparmap}
\wp_{\cL,\Phi,n,N}: \cP(\Phi)^N \to \fH^N
\end{equation}
that assign to a map $\varphi: V(T) \to \cP(\Phi)^N$, with $\varphi|_{L(T)}: L(T)\to \Phi$,
a minimal hyperplane arrangement 
$A_{\cL,\varphi} \in \fH^N$ that separates the bicoloring
\begin{equation}\label{bicolsep}
\Lambda_{D,\varphi}(\fT^{\leq 2}_{\varphi,n,N}) =  \Lambda_{D,\varphi}(\fT^{\leq 2}_{\varphi,n,N})_{\cL,0} \sqcup \Lambda_{D,\varphi}(\fT^{\leq 2}_{\varphi,n,N})_{\cL,1} \, . 
\end{equation}
\end{enumerate}  }
\end{defn}

\smallskip

These observation suggests the following remark.

\begin{rem}{\rm
In the model of parameters developed here, syntactic parameters might exist that 
require large structures (up to $n=16$ leaves) to be set, although empirical evidence 
seems to suggest much smaller structures should suffice. On the other hand, morphological 
parameters should be fully determined by only extended morphological trees with
up to $5$ leaves (and at most $15$ vertices). 
}\end{rem}

This would then have the implication that all morphological parameters should be able to 
be instantiated on morphological feature bundles with no more than five features actually 
present, and all morphological parameters should be instantiated on trees smaller than 
or equal to $15$ nodes. This size bound guarantees the unique identification of
the tree given the datum of the spectrum, for trees of that size, hence the equivalence
between the parameter setting problem and the problem of separability of points
in Euclidean spaces by hyperplane arrangements.

Not all arbitrary sets of features will be viable. As in the case
of syntax, the algebraic generative process will overgenerate, including non-viable
structures that need to be filtered out. The correspondence $\Gamma_{SM}$
does part of the filtering, by only allowing those bundles of features that can
be matched to some syntactic feature. The formulation we are giving here of
the morphological parameters also filters out objects that would have leaves
labels that are not single features, as our parameter filtering only applies to
assignments of individual features at leaves.

\subsection{Separating hyperplanes and filtering larger structures}
Having described the encodings of both syntactic and morphological structures as
points in Euclidean spaces, we can now return to the formulation we gave
in \S \ref{ParHypPlSec} of separation of points by hyperplane arrangements 
and how parameters can be related to a minimal separating hyperplane arrangement, 
for each given assignment of features at the leaves of the syntactic or morphological objects. 
That completes the formulation of parameter setting that we consider for syntactic,
morphological, and morphosyntactic parameters. We have
also shown in \S \ref{WordOrdSec} how to incorporate word order structures and
word order parameters. We refer the readers to the companion paper 
\cite{marcolli-huijbregts_berwick} for a discussion of specific examples
of syntactic parameters dealing with word order, and some related properties.
A discussion of the computability properties of separating hyperplane
arrangements is also given separately in \cite{marcolli-huijbregts_berwick},
along with estimates one can obtain from the hyperplane arrangement
description on the overall number of parameters. 

Another aspect of filtering by parameters that is discussed in 
\cite{marcolli-huijbregts_berwick} and that we will not explicitly
recall here is the notion of {\em locality}, which allows to extend
the filtering by parameters from smaller structures, in the range
where the spectral method discussed here applies, to larger
structures to which it does not apply directly. The key idea in
propagating the effect of parameter setting to structures of
arbitrary size relies on a model of parameters that is local.

This locality property should be interpreted in the following way.
A syntactic or morphological parameter depends on a 
(small) set $\Phi$ of features, for which one obtains (via
the spectral encoding and hyperplane arrangements) a
separation between the trees of (small) size at most $n_{max}$
with elements of $\Phi$ at the leaves.
Given an arbitrary syntactic (or morphological) object
$T$ or arbitrary size, $\#L(T)=N$ (possibly much larger
than $n_{max}$), and involving a larger set of features at the
leaves, the decision of whether $T$ conforms or not with
the given parameters (whether it is filtered out or accepted)
depends only on whether the accessible terms $T_v \subset T$
that are size smaller than $n_{max}$ with leaves labelled by $\Phi$,
as well as the quotient terms $T/F_{\underline{v}}$ of size
at most $n_{max}$ with $\Phi$-labelled leaves are accepted 
by the parameter. 

This means that checking whether a syntactic or morphological
tree of large size is acceptable by the parameters of a given
language can be implemented inductively using the coproduct,
with sufficiently many iterations until all the pieces of the
iterated coproduct decomposition are of the size where
the spectral embedding is faithful and 
parameter adherence can be checked as hyperplane separation.
A more detailed account of locality and this recursive procedure
for parameter filtering on larger structures is given in the
companion paper \cite{marcolli-huijbregts_berwick}.

This locality principle suffices to propagate to arbitrary structures
the determination of a parameter on the basis of small structures 
during learning. Once again the key algebraic property that makes
this generalization possible is the coproduct operation that
produces from $T$ the terms $T_v$ and $T/F_{\underline{v}}$.

\subsection{Planarization in Morphology}

We have discussed how to incorporate, for syntactic parameters, the word order
parameters that filter possible planarizations of the syntactic trees, so that we
do not have to postulate a complete separation of word-order and other
syntactic parameters. Morphology also has language-dependent 
order structures (morpheme ordering) that requires a choice of planarization of
the morphological objects describing our structured feature bundles. 

As in the case of parameter filtering of the nonplanar structures, we assume in this model that planarization is
independently realized in the syntactic and morphological regions of morphosyntactic objects. This assumption
reflects the fact that morphology can have different planarizations/morpheme-ordering rules than the word order parameters affecting the syntax of a given language.

Thus, it suffices to have a mechanism for encoding the planar embeddings of morphological
trees in the spectral data, as we did for syntactic trees. Because of the presence of extended
morphological objects (trees with non-branching vertices), we need to use the spectrum of
the VDM for the encoding of morphological trees, instead of the LDM that we used for
syntactic trees. The VDM has size $N\times N$ with $N=\# V(T)$ rather than $n=\# L(T)$.  
We have seen that morphological parameters that select the hierarchical structures of
the feature bundles can be realized as separation by hyperplane arrangements in
the space $\R^N$, using the embedding of the morphological trees (of sufficiently
small size) via the spectrum of the VDM. On the other hand, the choice of planar embedding
of a non-full binary rooted tree only depends on the branching vertices, not on all nodes.

\begin{prop}\label{PlanarMorphProp}
For an extended morphological object $M$ with $N$ internal vertices and $n$ leaves,
where $n\leq 5$ and $N\leq 15$, all the possible different planar embeddings can be 
encoded in the points $(\lambda_1, \pm \lambda_2, \ldots, \pm \lambda_n)$ in $\R^n$,
where $(\lambda_1, - \lambda_2, \ldots, - \lambda_n)= \Lambda^\downarrow_{D_L(M)}$.
\end{prop}

\proof First note that, even though $M$ is not a full binary rooted tree, it is still
true that the LDM has a single positive eigenvalue and $n-1$ negative eigenvalues,
where $n=\# L(M)$. Thus, there are strictly positive $\lambda_i>0$, for $i=1,\ldots, n$
such that $(\lambda_1, - \lambda_2, \ldots, - \lambda_n)= \Lambda^\downarrow_{D_L(M)}$.
Next observe that in a non-full binary rooted tree it is still true, as in the case of full
trees, that the number of branching vertices (vertices with two descendant branches)
is equal to $n-1$, where $n$ is the number of leaves. In fact, the total number of
vertices is $N=n+n_1+n_2$ where $n$ is the number of leaves, $n_1$ the number
of non-branching vertices and $n_2$ the number of branching vertices. The number
of edges is $N_E=n_1 + 2 n_2$. The Euler characteristic gives $V-E=1$ so $n_2=n-1$.
Thus, for $M$ there are again $2^{n-1}$ possible planar embeddings, as in the case
of full binary trees, and these can be encoded using the $2^{n-1}$ points
$(\lambda_1, \pm \lambda_2, \ldots, \pm \lambda_n)$ in $\R^n$, as we did for
syntactic trees. 
\endproof

This implies that a morphological parameter that deals with morpheme ordering
is insensitive to those features targeted by impoverishment or obliteration that
only remain as traces in the feature bundle (as unstructured union of features)
at some internal node but are not present at leaves where they are instantiated
in morphemes. Only the features present at the leaves can influence 
morpheme ordering, unlike the filtering for hierarchical structures of feature
bundles that can be in principle influenced also by those features that are
hosted only at some internal nodes but obliterated and hence not present at 
the leaves.

\begin{defn}\label{morphordparamDef} {\rm
\begin{enumerate}
\item A morphological parameter $\wp^{mor}_\Phi$, depending on a set of features $\Phi\subset \cM\cO_0$, 
affecting morpheme ordering, consists of a collection $\{ \wp_{\cL,\Phi,\Pi, n} \}$ of 
bicolorings of the set $\Lambda_{D_L,\Pi}(\fT^{\leq 2, pl}_{n,N})$,
where $n$ is the number of leaves and $N$ is the number of internal vertices ($n\leq 5$ and $N\leq 15$).
\item The morphological parameter $\wp^{mor}_\Phi$ consists of a collection 
of maps $\wp_{\cL,\Phi,\Pi, n}: \Phi^n \to \fH^n$
to hyperplane arrangements, that maps each assignment $\varphi \in \Phi^n$ of features at the leaves to
a minimal hyperplane arrangement  that separates the bicoloring of $\cup_N \Lambda_{D_L,\Pi}(\fT^{pl}_{n,N})$.
\end{enumerate} }
\end{defn}

This leads to another interesting prediction about the difference between syntax and
morphology: in syntax we have seen that the word order parameters and the other
syntactic parameters need not be decoupled, in the sense that the same hyperplane
arrangement in $\R^n$ with $n=\# L(T)$ can simultaneously filter planar structures
and topological tree structures (all realized by different points in the same Euclidean 
space $\R^n$). On the other hand, we have seen here that in the case of morphology,
the encoding of the different planar embeddings naturally takes place in $\R^n$ where
$n$ is the number of leaves (non-branching nodes do not contribute to planarization
and the number of branching nodes is $n-1$), but the filtering for different tree topologies
has to take place in $\R^N$ where $N=\# V(T)$ is the number of vertices (non-branching
nodes contribute to different topologies). Thus, the morphological parameters
that select for the hierarchical structure of the feature bundle (the topology of
the morphological tree) and those that select for the morpheme ordering
(through planarization of the morphological tree) live in different spaces hence
occur as decoupled. In principle, it is possible to chose an embedding of the
smaller space $\R^n$ into the larger space $\R^N$ to do a simultaneous
filtering, but just as we discussed for the case of the different labelings of the
leaves of syntactic objects, the dependence on this choice of embedding
of the smaller space introduce an arbitrariness that is not natural and then needs
to be optimized over. This makes it more natural to consider ordering and
structural parameters as decoupled in morphology, but not necessarily in syntax.

\section{Vocabulary insertion}\label{sec:VI}

As summarized in Section \ref{sec:morph}, we developed in \cite{senturia_algebraic_2025}, \cite{SM26}, a
mathematical model for a system that takes as input the syntactic objects of \cite{marcolli_mathematical_2024} and turns these into fully-formed morphosyntactic trees, with feature bundles realized as hierarchical structures located at what were formally the leaves of the syntactic tree. Furthermore, operations of Distributed Morphology are implemented as manipulations on these hierarchical feature bundle structure. We observed in \S \ref{DMsec} 
that these DM manipulations necessarily modify the morphological feature bundle forest, and can also modify the syntactic structure, within the larger morphosyntactic structure.

The next step in the modeling of morphology, which was not implemented in \cite{senturia_algebraic_2025} but is indeed the final step in externalizing these morphosyntactic trees, is Vocabulary Insertion. 

The process of Vocabulary Insertion associates the feature bundles housed in leaves of the syntactic trees to vocabulary items, that is, morphemes of a specific language. Thus, in order to incorporate in our model this part of the process of Externalization, we present here a mathematical formulation of Vocabulary Insertion. Consider some morphosyntactic tree that has passed the filters of morphosyntactic parameters described in the previous sections. 
Not only the tree topology has been selected in a language-specific way, but a planar structure for both the syntactic part and the morphological part has been selected (also in a language-specific way), so that the resulting morphosyntactic object is endowed with a planarization that is language-specific. We can still identify in such a morphosyntactic
object a well defined syntactic subtree $T^\prime$ and a forest $F=M_1\sqcup \cdots \sqcup M_n$ of morphological feature bundle subtrees located at the $n$ leaves of $T^\prime$. Formalizing Vocabulary Insertion requires three things: identifying the morphological forest $F$ in the morphosyntactic object, associating each connected component $M_i$ of the forest with the vocabulary item that corresponds to the feature bundle at the root of $M_i$, combined by $\Gamma_{SM}$
with the features the leaves of $T^\prime$, keeping into account the hierarchical structure of these morphological feature 
bundles as represented by the tree structure of $M_i$, and then inserting these vocabulary items in place of each corresponding  morphological tree $M_i$ at the leaves of the syntactic substructure $T^\prime$.

These three steps are handled as follows. Let $T$ be a (planar) morphosyntactic tree resulting from the process described in Section \ref{sec:morph}, that is, a morphosyntactic tree comprised of a (planar) syntactic subtree $T^\prime$ with $n$ leaves and a (planar) forest $F=M_1\sqcup \cdots \sqcup M_n$ of morphological feature bundle subtrees.

\begin{enumerate}
    \item The {\em contraction coproduct} $\Delta^c$, already familiar from \cite{marcolli_mathematical_2024} as an integral part of the mathematical structure of syntax (and reviewed in Section \ref{sec:decomp} above), which can be extended to the case of planar trees and forests, identifies and separates the morphological and syntactic subtrees of $T$: there is a unique term of $\Delta^c(T)$ that is necessarily of the form
$F \otimes T'$, where the leaves of $T'$ retain the labeling $(\alpha_i, B_i)$ with $B_i$ the morphological
feature bundle associated to the root of the $M_i$ component of the forest $F$.    
Note that the coproduct does not have to actually be implemented in the vocabulary insertion step, as it has already occurred (on the nonplanar tree) at the first step to parameter filtering. Both sides of this term of the coproduct are
filtered by parameters as described, and separately planarized (according to syntax/morphology specific rules).
The (planarized) morphological forest with the matching of root morphological feature bundle and syntactic leaf-feature, 
is the input to the vocabulary insertion stage, with the assembly of the
fully externalized morphosyntactic tree as the final result.

    \item Another correspondence, which we call $\Gamma_{SMV,\cL}$, operates similarly to the 
    correspondence $\Gamma_{SM}$ of \cite{senturia_algebraic_2025} (but now depending on the 
    specific language $\cL$). It checks the possibilities of vocabulary insertion for a given (planarized) extended 
    morphological object $M \in \widetilde{\cM\cO}^{pl}_\cL$, filtered by morphological and morphosyntactic
    parameters for the language $\cL$. We will denote by ${\rm Morph}_\cL$ the finite set of possible
    morphemes of the language $\cL$, and we write $\cV\cI_\cL$ for the set of vocabulary items. 
    The correspondence $\Gamma_{SMV,\cL}$ consists of the possible matching $((\alpha,B),M,\mu,v)$ 
    consisting of a morphological feature bundle $B$,  
    satisfying $(\alpha,B)\in \Gamma_{SM}$, where 
    $\alpha\in\cS\cO_0$ consists of a lexical item and syntactic feature, while 
    $M\in \tilde{\cM\cO}$ is a (planar) extended morphological object with root labelled by $B$,
    constrained by a finiteness condition determined by the syntactic feature  $\alpha\in\cS\cO_0$.
    If $M$ has $r$ leaves, then the morphological features at the leaves are matched to explicit
    exponents $\mu=(\mu_1,\ldots,\mu_r)$, consistently with a map that assigns morphological 
    features to morphemes, and also consistently with the matching of the lexical data of $\alpha\in\cS\cO_0$ 
    with the vocabulary item $v$. (The item $v$ can be equivalently represented as the 
    planar tree $M$ with the $\mu_i$ at the leaves and the root decorated by $v$.)
    A detailed account of the properties of this correspondence will be given in \S \ref{MVcorrSec}.
           
    \item A modification of the insertion operation $\gamma_{\cS\cO,\cM\cO}$ from \cite{senturia_algebraic_2025}, which we call $\gamma_{\cS\cO,\cV\cI, \cL}$ will construct a new (planar) morphosyntactic tree containing these vocabulary items by starting from the (planar) syntactic tree $T^\prime$ from the right channel of the relevant term of the contraction coproduct, and inserting into each leaf the vocabulary item identified in the previous step by $\Gamma_{SMV,\cL}$. If there are multiple possible vocabulary items identified by $\Gamma_{SMV,\cL}$ for any single morphological subtree, then the insertion via $\gamma$ will form not a single tree, but a formal sum over all possible tree insertion combinations of each leaf.
\end{enumerate}

The result of this Vocabulary Insertion process is a (planar) tree, consisting of the (planar) syntactic subtree (of the morphosyntactic tree) whose leaves contain vocabulary items. In the following subsections, 
we describe each of these three steps in more detail.

Note that the DM operations act on the morphosyntactic trees $$T=\gamma_{\cS\cO,\cM\cO}(T'; M_1, \ldots, M_n)$$
prior to their filtering by parameters and parameter-ruled planarization, and prior to vcabulary insertion. For example,
there are language-specific limits to the flexibility of the syntax-morphology boundary affected by fusion/fission, so
that only some of the results of DM operation will pass the parametric filtering for a given language $\cL$, with
some languages allowing greater flexibility than others. Similarly, the effects of obliteration and impoverishment
operations are filtered out in some languages and allowed in others, so such operations necessarily take place
prior to parametric filtering.

\subsection{Coproduct step} \label{VIcoprodSec}

We now define the morphological and syntactic subtrees of the morphosyntactic tree and the unique  term of the contraction coproduct that isolates the morphological forest.

Our starting point is the result of the filtering by parameters, for a 
specific language $\cL$. Our description of filtering by parameters requires starting with an
initial (nonplanar) morphosyntactic object $T$ assembled as
$$ T = \gamma_{\cS\cO,\cM\cO}(T^\prime; M_1, \ldots, M_n) \, , $$
via an operadic insertion, 
from an $n$-leaved syntactic object $\fT^\prime\in\fT_{\cS\cO_0,n}$ and a morphological forest $F = M_1\sqcup \cdots \sqcup M_n \in \cW_\cM$ consisting of $n$ morphological feature bundle structures (extended morphological objects).
We assume that the object $T$ has possibly undergone a number of DM operations at this stage. 
Since, as we described, the filtering is achieved by separate spectral encoding of $T^\prime$ and of the $M_i$,
the coproduct $\Delta^c$ is used to achieve the separation of $F$ and $T^\prime$ as the unique term of the
form $F \otimes T/^c F$ in $\Delta^c(T)$, where the left channels contains only morphological vertices, as
we discussed in \S \ref{sec:decomp}. The tree $T/^c F$ can be identified with the tree $T^\prime$, with
the leaves labelled by the pairs $(\alpha_i, B_i)\in \Gamma_{SM}$ with $\alpha_i \in \cS\cO_0$ the leaf-labels of 
$T^\prime$ seen as a syntactic object in $\fT_{\cS\cO_0}$ and $B_i$ the morphological feature bundle
labeling the root of $M_i$. 

The left and right channel of the term $F \otimes T^\prime$ are then subject to filtering by
parameters of the language $\cL$ as described in the previous sections, and endowed with
planar structures by the same process. For simplicity of notation we will only write explicitly 
the choice of planar structure when we directly need it. 

We write $\tau_{MS,\cL}(T):=F\otimes T^\prime$, with this choice of leaf-labels,  
for the resulting term (if it survived parametric filtering), where now both 
$F=M_1 \sqcup \cdots \sqcup M_n$ and $T^\prime$ are endowed with 
a language specific planarization. Note that a planarization of $F$ does
not just mean that each $M_i$ is endowed with a choice of a planar
structure, but also that now the components $M_i$ of $F$ are {\em ordered},
with the ordering dictated by the ordering of the leaves of the planarized $T^\prime$.
We set $\tau_{MS,\cL}(T)=0$ if any one of $T^\prime$ or $M_i$ does not pass the
parametric filtering of language $\cL$. 

We refer to $\tau_{MS,\cL}(T)$ as {\em filtered morphosyntactic term}.
The contents of its left channel, the (planarized) forest of morphological objects, will be linked to vocabulary items via the correspondence $\Gamma_{VI}$ defined in the next subsection.

\subsection{Correspondences} \label{VIcorrSec}

We now discuss the assignment of vocabulary items to morphological structures.
In \cite{senturia_algebraic_2025}, the notion of a {\em correspondence} was introduced in order to associate the lexical items/syntactic features housed in syntactic leaves to morphological feature bundles. We first recall 
more precisely how the syntax-morphology correspondence of \cite{senturia_algebraic_2025} works.

In general mathematical formalism a correspondence between two spaces $X$ and $Y$
is a subset $\Gamma \subset X\times Y$ that generalizes the case of the graph $\Gamma(f)$
of a function $f: X \to Y$. This just means that correspondences are a more general way to
relate the two spaces, than an ordinary function (for example, a multivalued, or partially defined
function). More general forms of correspondences can be considered, in which one just has
a space $\Gamma$ with maps $X \leftarrow \Gamma \rightarrow Y$, but for our purposes
the stricter notion with $\Gamma \subset X\times Y$. Note that this is a special case of the
more general notion since, being inside the product implies that the restrictions to
$\Gamma$ of the two projections $\pi_X: X\times Y \to X$ and $\pi_Y: X\times Y \to Y$ give
maps 
$$ X \stackrel{\pi_X}{\leftarrow} \Gamma \stackrel{\pi_Y}{\rightarrow} Y \, .  $$

\subsection{Syntax-morphology correspondence} \label{SMcorrSec}

The syntax-morphology feature correspondence regulates which morphological
objects can match which syntactic features, and combine to form a morphosyntactic structure,
which in turn can serve as input to the Distributed Morphology operations. 
We recall the following definition from \cite{senturia_algebraic_2025}. 

\begin{defn}\label{SMcorr}{\rm
The a syntax-morphology correspondence 
encoding the matching rules for syntactic features and morphological 
feature bundles is a subset
$$ \Gamma_{SM} \subset  \cS\cO_0 \times \cP({\cM\cO_0}) $$ 
whose elements are the allowed pairs $(\alpha, B)$ with $\alpha\in \cS\cO_0$
and $B\in \cP({\cM\cO_0})$ with $\cP$ the power set. 
}\end{defn}

It turns out that
this is actually a slightly simplified picture, which was fine for the purpose of
the general discussion in \cite{senturia_algebraic_2025}, but which we need to
refine here to address more precisely the ``finiteness condition" that we
mentioned earlier in the paper and that, we have seen, is needed in the 
treatment of parameter filtering for morphological objects. We discuss
this in \S \ref{fincondSec} below. We first start by recalling the details for this slightly
simplified version, as in \cite{senturia_algebraic_2025}.

\begin{defn}\label{GammaSMlist}{\rm
Let $\pi_\cS$ denote the projection 
$$ \pi_\cS: \cS\cO_0 \times \cP({\cM\cO_0})  \twoheadrightarrow \cS\cO_0\, , $$
and let $\pi_\cM$ denote the other projection
$$ \pi_\cM: \cS\cO_0 \times \cP({\cM\cO_0})   \twoheadrightarrow \cP({\cM\cO_0}) \, . $$

There are some basic assumptions that one can make about this correspondence
that reflect what one expects in the pairing of syntactic heads to morphological structure.

\begin{enumerate}

\item The projection $\pi_\cS$ remains surjective when
restricted to $\Gamma_{SM}$,
$$ \pi_\cS |_{\Gamma_{SM}} : \Gamma_{SM} \twoheadrightarrow \cS\cO_0 \, . $$
This means that every $\alpha\in \cS\cO_0$ has at least one possible associated $B\in \cP({\cM\cO_0})$.
However, this $B$ may be $\emptyset \in \cP({\cM\cO_0})$ sometimes, for example in the following
case (or in the no-trace form of the DM obliteration operation discussed in \cite{senturia_algebraic_2025} 
and \cite{SM26}). 

\item We can separate the set $\cS\cO_0$ into subsets $\cS\cO_0=\cS\cO_{0,u}\sqcup \cS\cO_{0,a}$
where $\cS\cO_{0,u}$ consists of syntactic features that have no morphological counterpart, namely
elements of the form $(\alpha,\emptyset)$ in the correspondence $\Gamma_{SM}$, with $\cS\cO_{0,u}$
characterized by 
$$ \pi_\cS|_{\Gamma_{SM}}^{-1} (\cS\cO_{0,u}) = \cS\cO_{0,u} \times \{ \emptyset \} 
\subset \cS\cO_0 \times \cP({\cM\cO_0}) \, . $$
Its complement $\cS\cO_{0,a}=\cS\cO_0 \smallsetminus  \cS\cO_{0,u}$ consists of the 
morphologically-active heads, namely those $\alpha$ that admit pairs $(\alpha,B)\in \Gamma_{SM}$
with $B\neq \emptyset$. 
\item We can separate $\cS\cO_{0,a}$ into a subset $\cS\cO_{0,a,u}\subset \cS\cO_{0,a}$
of those $\alpha$ where both $(\alpha,\emptyset)$ and some $(\alpha,B)$ with $B\neq\emptyset$ are in
$\Gamma_{SM}$ and the complement $\cS\cO_{0,a}\smallsetminus \cS\cO_{0,a,u}$ of those $\alpha$
for which $\pi_\cS|_{\Gamma_{SM}}^{-1}(\alpha)$ only contains pairs $(\alpha,B)$ with $B\neq\emptyset$.
The first subset consists of heads where Obliteration can take place, according to the model of 
\cite{senturia_algebraic_2025}.
\end{enumerate}
}\end{defn}

\smallskip

The finite set $\cS\cO_0$ consists of lexical items and syntactic features. Not all heads in
a syntactic tree are lexical:  some are functional  heads (Extended Projection) so they carry features,
but have no associated lexical items. Functional heads like T, C, D, and Voice carry morphological features,
tense, person, number, gender ($\varphi$-features), and case: for example 
(T, [+past, u$\varphi$:]) or (D,[+def,+pl]).  Some functional heads carry no morphological features: 
functional head that are universally morphologically null include Relator/Predication heads that 
mediate a subject-predicate nexus, Linkers/Junctors like inside coordination, 
Phase/Edge Head in successive cyclic movement (traces of movement). Such heads with no
morphological features do not map to vocabulary insertion. The morphological features are not
directly attached to the heads carrying lexical items, rather to functional heads, so vocabulary
insertion involves a structure with the relevant lexical and functional heads. In this respect, the
correspondence we describe above provides a simplified picture, where we have grouped the
whole structure involved into the morphological part (which can be done prior to the Externalization
step through the flexibility of the morpho-syntactic boundary discussed in \cite{senturia_algebraic_2025}).

\smallskip

This indicates that the matching conditions listed above between features $\alpha\in \cS\cO_0$ and morphological
feature bundles $B\in \cP(\cM\cO_0)$ are incomplete as stated: the compatibility should also involve
the shape of the structured morphological feature bundle 
(extended morphological object) $M\in \widetilde{\cM\cO}$ that serves as a template for the structure
of morphemes realizing a lexical head $\alpha$ and related functional 
heads in Externalization in a specific language. This 
compatibility between $\alpha$ and $M$ (rather than between $\alpha$ and $B$)
is partly accounted for by a refinement of the correspondence $\Gamma_{SM}$ subject to a 
finiteness condition, introduced briefly in \cite{senturia_algebraic_2025} and discussed below
in \S \ref{fincondSec}, as an intermediate step to the (language-specific way) 
correspondence involved in vocabulary insertion, discussed in \S \ref{MVcorrSec}.

\subsection{The finiteness condition}\label{fincondSec}

In fact, as we mentioned above, there is an aspect in the description of the correspondence $\Gamma_{SM}$ 
about which we need to be more precise. This correspondence, as we have seen, regulates which morphological
objects $M\in \cM\cO$ (or in the larger set of extended morphological objects $M\in \widetilde{\cM\cO}$) can be
grafted by the operation $\gamma_{\cS\cO,\cM\cO}$ at the leaves of a syntactic object $T\in \cS\cO$.
This is prescribing a compatibility between a given $\alpha\in \cS\cO_0$ and a certain subset of
compatible objects $M\in \widetilde{\cM\cO}$. We described it here above (as well as in 
\cite{senturia_algebraic_2025} and \cite{SM26}) as a compatibility between the label $\alpha\in \cS\cO_0$
and the label $B\in \cP(\cM\cO_0)$ at the root of the object $M\in \widetilde{\cM\cO}$. However, there
is a reason why this does not fully capture the required properties for this correspondence. 

On the side of morphology, the labeling of the internal vertices of the morphological objects
is by the set-theoretic union (unstructured feature bundle) of the labels at the two vertices 
below, with single morphological features at the leaves. Necessarily, since the set $\cM\cO_0$
of possible morphological features is finite, as the size of the morphological objects 
$M\in \cM\cO$ grows to $\# L(M)> \# \cM\cO_0$ some of the features at the leaves will have
to be repeated, leading the same label $B$ at the leaf to be represented by a countably
infinite number of objects $M\in \cM\cO$. For example, the fission and fusion operations of Distributed
Morphology can cause the same morphological feature to be carried by more than one leaf.

If we treat the correspondence $\Gamma_{SM}$ strictly just as a compatibility condition
$\Gamma_{SM} \subset  \cS\cO_0 \times \cP({\cM\cO_0})$, every matching pair $(\alpha,B)$
would still allow a countably infinite set of choices of $M\in \cM\cO$ that can be grafted to
a syntactic leaf labelled by $\alpha$. 
This is clearly not how the interface between morphological feature bundles and
syntactic features is supposed to operate. One can just assume that all but a small number  
of these possibilities will be filtered out as nonviable. However, it is easy to directly incorporate
this selection at the level of the correspondence itself.

What the correspondence $\Gamma_{SM}$ should in fact regulate is which
$M\in \widetilde{\cM\cO}$ can be compatible with a given $\alpha\in \cS\cO_0$, not
just which root labels $B \in \cP({\cM\cO_0})$. This can be achieved by a minor
modification to the definition of $\Gamma_{SM}$ that we recalled above.

We can refine the correspondence $\Gamma_{SM}$ to a correspondence,
which we can call $\hat\Gamma_{SM}$ described as follows.

\begin{defn}\label{hatGammaSM}{\rm 
The correspondence $\hat\Gamma_{SM}$ is a subset
\begin{equation}\label{hatGammaSM}
\hat\Gamma_{SM} \subset \cS\cO_0 \times \widetilde{\cM\cO} 
\end{equation}
with a projection
$$ \hat\pi_{SM}: \hat\Gamma_{SM} \to \Gamma_{SM} $$
with $\Gamma_{SM} \subset  \cS\cO_0 \times \cP({\cM\cO_0})$ as above,
given by the restriction to $\hat\Gamma_{SM}$ of the projection
$$ \pi_{\cM\cO,\cP({\cM\cO_0})}: \widetilde{\cM\cO}  \to \cP({\cM\cO_0}) $$
that assigns to a (extended) morphological object $M$ the label $B\in \cP({\cM\cO_0})$
of its root vertex,
$$  \hat\pi_{SM}= {\rm id} \times \pi_{\cM\cO,\cP({\cM\cO_0})} \, |_{\hat\Gamma_{SM}}\, . $$

We assume that the correspondence $\hat\Gamma_{SM}$ 
satisfies a compatible version of the conditions listed in \S \ref{SMcorrSec},
\begin{enumerate}
\item The restriction $\pi_\cS |_{\hat\Gamma_{SM}} : \hat\Gamma_{SM} \to\cS\cO_0$
of the projection $\pi_\cS: \cS\cO_0 \times \widetilde{\cM\cO}\to \cS\cO_0$ is surjective.

\item For the subset $\cS\cO_{0,u}$ the preimage is 
\begin{equation}\label{funcheads}
 \pi_\cS|_{\hat\Gamma_{SM}}^{-1} (\cS\cO_{0,u}) = \cS\cO_{0,u} \times \{ 1 \} \subset \cS\cO_0 \times \widetilde{\cM\cO} \, , 
\end{equation}
where $1$ is the unit of the $\cM\cO$ magma (the empty tree).
\end{enumerate}

We also require an additional finiteness condition as follows:
\begin{enumerate}
\setcounter{enumi}{3}
\item Every $\alpha \in \cS\cO_0$ has a finite preimage in $\hat\Gamma_{SM}$ under
the projection $\pi_\cS|_{\hat\Gamma_{SM}} : \hat\Gamma_{SM} \to\cS\cO_0$, namely we have finite cardinality
$$ \# (\pi_{\cS}^{-1}(\alpha) \cap \hat\Gamma_{SM}) < \infty \, . $$
\end{enumerate}
A tree $M\in \pi_{\cS}|_{\hat\Gamma_{SM}}^{-1}(\alpha)$ has root label $B=\pi_{\cM\cO,\cP({\cM\cO_0})}(M)$ 
with $(\alpha, B)\in\Gamma_{SM}$. The projection $\hat\pi_{SM}: \hat\Gamma_{SM} \to \Gamma_{SM}$
also has finite fibers, $\# \hat\pi_{SM}^{-1}(\alpha,B) < \infty$. 
}\end{defn}

For $\alpha \in \cS\cO_{0,a}$, the condition
$(\alpha,M)\in \hat\Gamma_{SM}$ implies $(\alpha,B)\in \Gamma_{SM}$ and a
compatibility of $\alpha$ with $M$, with the hierarchical tree structure of $M$
seen as a template for the organization of morphemes for vocabulary insertion.

The finiteness condition has the effect of limiting to a finite number of
possibilities the morphological trees $M\in \widetilde{\cM\cO}$ that can be 
matched to a syntactic feature $\alpha$ by the map $\gamma_{\cS\cO,\cM\cO}$,
even if we allow the possibilities of having more than one leaf of $M$ carry
the same morphological feature $\phi\in \cM\cO_0$.

\subsection{Morphology-Vocabulary correspondence}\label{MVcorrSec}

The morphology-vocabulary correspondence matches vocabulary items with 
extended morphological objects that have been planarized and specified for a given 
language. It can be considered in fact to be a family of functions, parametrized by 
the language corresponding to the particular vocabulary items.

Vocabulary items are, by nature, encoding language-specific information. We consider 
vocabulary insertion as occurring after the language-specific process of parameter-filtering,
where morphosyntactic objects are retained or filtered out depending on adherence with
the values, for a given language $\cL$, of morphosyntactic parameters, as we have
discussed in the previous sections of this paper.

There is another significant difference between the morphology-vocabulary correspondence 
and the syntax-morphology correspondence
$\Gamma_{SM}$ introduced in \cite{senturia_algebraic_2025} and recalled above. 
Elements $(\alpha,B)\in \Gamma_{SM}$
express a compatibility condition between syntactic features $\alpha\in \cS\cO_0$ and 
morphological feature bundles $B \in \cP(\cM\cO_0)$, where $B$ is a purely set theoretic information
(a set of morphological features), whereas the morphology-vocabulary correspondence we
describe here provides compatibility constraints between extended morphological objects (hierarchical
structures of feature bundles) and vocabulary items in a given language $\cL$. The morphological
objects $M$ in this correspondence are not set-theoretic data but structural data (trees). Compatibility
with a set theoretic feature bundle $B$ follows as a consequence, since the morphological object
root vertex is labelled by such set theoretic label $B$. As we discussed above, there is in fact an
intermediate step, where the syntax-morphology correspondence $\Gamma_{SM}$ is enhanced 
to a correspondence $\hat\Gamma_{SM}$ between syntactic features and morphological objects
that establishes a finiteness criterion on the morphological data in morphosyntactic tree that
syntax itself is not subject to. Indeed, since 
extended the generative process described in \cite{senturia_algebraic_2025} for morphological 
workspaces can a priori freely produce every possible unary- and binary-branching feature 
bundle structure, most of these structures will in fact not be viable in any language, and
will not have associated vocabulary items. Such structures are filtered out directly
by the refinement $\hat\Gamma_{SM}$ of the correspondence $\Gamma_{SM}$.

To model the morphology-vocabulary correspondence,
we utilize a variation of the correspondence $\hat\Gamma_{SM}$, which we call $\hat\Gamma_{MV,\cL}$.
We refer to it as {\em morphology-vocabulary correspondence}, to emphasize its role in modeling
vocabulary insertion, even though in fact it also necessarily depends on 
the set $\cS\cO_0$ of lexical items and syntactic features that marks the leaves of syntactic objects,
through its relation to the correspondence $\hat\Gamma_{SM}$ described above. We will discuss
this point more in detail in \S \ref{vocinsSec}.
A significant difference with respect to $\Gamma_{SM}$ and $\hat\Gamma_{SM}$ is that $\Gamma_{MV,\cL}$ is
language dependent, so we have a different correspondence $\Gamma_{MV,\cL}$ for each
language $\cL$. 

As above, we denote by $\cV\cI_\cL$ the set of vocabulary items of the language $\cL$
and by ${\rm Morph}_\cL$ the set of morphemes of $\cL$. There is a map 
\begin{equation}\label{muLmap}
\mu_\cL : \cV\cI_\cL \to {\rm Morph}_\cL^\star
\end{equation}
that assigns to a vocabulary
item the string of morphemes it is externalized as.  

The morphological objects involved in this correspondence may have been
modified by DM operations, which in the formulation of \cite{senturia_algebraic_2025}
involve the coproduct $\Delta^\rho$ hence they generate non-branching vertices,
so they are in general extended morphological objects in $\widetilde{\cM\cO}$, subject
to the finiteness constraint. We have this immediate consequence of the finiteness
condition.

\begin{lem}\label{finMO}
The finiteness condition for $\hat\Gamma_{SM}$, discussed in \S \ref{fincondSec} gives,
for $\alpha \in \cS\cO_0$ a finite set
\begin{equation}\label{tilMOalpha}
 \widetilde{\cM\cO}_\alpha =\{ M \in \widetilde{\cM\cO} \,|\, 
(\alpha,M) \in \hat\Gamma_{SM} \} = \pi_\cS|_{\hat\Gamma_{SM}}^{-1}(\alpha)  \, , 
\end{equation}
so that we obtain a finite subset 
\begin{equation}\label{tilMOfin}
 \widetilde{\cM\cO}_{\rm fin} := 
\bigcup_{\alpha \in \cS\cO_{0, a} }
 \widetilde{\cM\cO}_\alpha \subset  \widetilde{\cM\cO} 
\end{equation} 
 which consists of the viable (extended) morphological objects that can be paired
 to lexical items and syntactic features in $\cS\cO_0$.
 \end{lem}
 
Since vocabulary insertion is language-specific, with $\cV\cI_\cL$ depending on the
language $\cL$, the correspondence $\Gamma_{MV,\cL}$ should involve only those
(extended) morphological objects that have passed the filtering for the specific language $\cL$.
As we discussed in the previous sections, this filtering should also involve the $\cL$-specific
ordering  rules, namely the planarization of the morphological objects. We denote by
$$ \widetilde{\cM\cO}^{pl}_{{\rm fin}, \cL} \subset \widetilde{\cM\cO}^{pl}_{\rm fin} $$
the subset of the set $\widetilde{\cM\cO}^{pl}_{\rm fin}$ of pairs $(T,\pi)$, 
with $T\in \widetilde{\cM\cO}_{\rm fin}$ and $\pi$ a planar embedding, that are accepted
by the filters for language $\cL$. 

\begin{defn}\label{defMVcorr}{\rm 
The {\em morphology-vocabulary correspondence} $\hat\Gamma_{MV,\cL}$ is then
a subset
\begin{equation}\label{GammaMVL}
 \hat\Gamma_{MV,\cL}\subset \widetilde{\cM\cO}^{pl}_{{\rm fin},\cL} \times \cV\cI_\cL 
\end{equation} 
that selects which (extended) morphological objects can be matched to vocabulary items in the
given language $\cL$. We make the following assumptions we make make about the correspondence
$\hat\Gamma_{MV,\cL}$:
\begin{enumerate}
\item Every vocabulary item $v\in \cV\cI_\cL$ has a unique corresponding morphological object 
$M_v \in \widetilde{\cM\cO}^{pl}_{{\rm fin},\cL}$,  with root labelled by a pair $(\alpha,B)\in \Gamma_{SM}$,
that is, the correspondence is the graph of a function, 
$$ \hat\Gamma_{MV,\cL}=\Gamma(f_{MV,\cL}) $$
\begin{equation}\label{fMVL}
 f_{MV,\cL}: \cV\cI_\cL \to \widetilde{\cM\cO}^{pl}_{{\rm fin},\cL}\, \ \ \  f(v)=(M_v, \pi_v) \, , 
\end{equation}  
where $\pi_v$ is the planar embedding,

\item The map $f_{MV,\cL}^{pl}$ and the map $\mu_\cL : \cV\cI_\cL \to {\rm Morph}_\cL^\star$ of \eqref{muLmap}
satisfy the compatibility expressed by the commutative diagram
\begin{equation}\label{stringVocDiag}
 \xymatrix{   \widetilde{\cM\cO}_{{\rm fin},\cL}^{pl}  \ar[r]^\ell & \cM\cO_0^\star  \\
\cV\cI_\cL  \ar[u]^{f_{MV,\cL}^{pl}} \ar[r]_{\mu_\cL} & {\rm Morph}_\cL^\star  \ar[u]_{ f_{{\rm Morph},\cL} }  } 
\end{equation}
where $\ell:  \widetilde{\cM\cO}_{\rm fin}^{pl} \to  \cM\cO_0^\star$
is the map that assigns to a planar tree $M$ with $n$ leaves the string $(\phi_1, \ldots, \phi_n)$ of its 
leaf-labels in the order induced by the planar embedding, and 
$f_{{\rm Morph},\cL}: {\rm Morph}_\cL \to \cM\cO_0^\star$ is the map that assigns
to morphemes of $\cL$ the corresponding morphological features, 
extended to a map of monoids. 
\end{enumerate}
}\end{defn}

Note here that we have a language-specific map $f_{{\rm Morph},\cL}: {\rm Morph}_\cL \to \cM\cO_0^\star$ from
morphemes to strings of morphological features, but in general not a map
$f_{{\rm Morph},\cL}: {\rm Morph}_\cL \to \cM\cO_0$, except in the case of agglutinative languages,
which have morphemes with single features (monosemous morphemes), while fusional languages
have morphemes that carry several morphological features (cumulative morphemes).

\subsection{Insertion procedure} \label{vocinsSec}

We first observe that we can refine the map \eqref{fMVL}
to take into account the three-way compatibility between 
abstract lexical items with syntactic features in $\cS\cO_0$,
morphological objects in $\widetilde\cM\cO$ and vocabulary
items of a specific language in $\cV\cI_\cL$, so that
instead of a correspondence checking the validity of pairings $(v,M_v)$
as in \eqref{GammaMVL}, one checks full compatibility of
data $((\alpha_v ,B_v), M_v, v)$, where 
the $\alpha_v$ datum corresponds to $f(v)$ selecting a morphological 
object in $\widetilde{\cM\cO}_{\alpha_v}$,
in the notation of \eqref{tilMOalpha}. 

We can explicitly express these compatibilities in terms of maps
and diagrams of maps. 

\begin{prop}\label{fSMVLlem}
The map $f_{MV,\cL}$ of \eqref{fMVL} extends to a map
\begin{equation}\label{fSMV}
f_{SMV,\cL}:  \cV\cI_\cL \to \cM\cO^{pl,\cL}_a(\Gamma) \, ,
\end{equation}
where $\cM\cO^{pl,\cL}_a(\Gamma)$ is a subset (corresponding
to heads in $\cS\cO_{0,a}$) of a fibered product
\begin{equation}\label{MOfibprod}
 \cM\cO^{pl,\cL}(\Gamma):=   \hat\Gamma_{SM} 
 \times_{\widetilde{\cM\cO}_{\rm fin}} \widetilde{\cM\cO}^{pl}_{{\rm fin},\cL} \, .
\end{equation}
This maps a vocabulary item $v\in \cV\cI_\cL$ to a pair $(\alpha_v,M_v)$ where
$\alpha_v\in \cS\cO_0$ is the abstract lexical item and syntactic feature associated
to that vocabulary item and $M_v$ is its morphological structure. 
\end{prop}

\proof
We have
$$ \xymatrix{ \cV\cI_\cL \ar[r]^{f_{MV,\cL}\quad} \ar[dr]_{\eta_{MV,\cL}} & \widetilde{\cM\cO}^{pl}_{{\rm fin},\cL} \ar[d]_\eta \\
& \widetilde{\cM\cO}_{\rm fin} } $$
where the vertical arrow 
\begin{equation}\label{upsMO}
 \eta: \widetilde{\cM\cO}^{pl}_{{\rm fin},\cL} \to \widetilde{\cM\cO}_{\rm fin} 
\end{equation} 
is the composition of the map that 
forgets the planar embedding of trees with the inclusion of sets of 
nonplanar trees $$ \widetilde{\cM\cO}_{{\rm fin},\cL} \hookrightarrow \widetilde{\cM\cO}_{\rm fin}\, ,  $$
and $\eta_{MV,\cL}=\eta \circ  f_{MV,\cL}$

Also consider the correspondence $\hat\Gamma_{SM}$ of \eqref{hatGammaSM}, which by
\eqref{tilMOalpha} we can write as
$$ \hat\Gamma_{SM} \subset \cS\cO_0 \times \widetilde{\cM\cO}_{\rm fin} \, , $$
with the projection $$ \pi_\cM: \hat\Gamma_{SM}  \to \widetilde{\cM\cO}_{\rm fin}\, . $$
We can then form the fibered product \eqref{MOfibprod}
$$
 \cM\cO^{pl,\cL}(\Gamma):=   \hat\Gamma_{SM} 
 \times_{\widetilde{\cM\cO}_{\rm fin}} \widetilde{\cM\cO}^{pl}_{{\rm fin},\cL}
$$
fibered over the maps $\pi_\cM$ and $\eta_{MV,\cL}$. The elements 
$(\alpha,M)\in \cM\cO^{pl,\cL}(\Gamma)$ represent compatible choices
of data $(\alpha,B)\in \Gamma_{SM}$ and $M\in \widetilde{\cM\cO}^{pl}_{{\rm fin},\cL}$,
where the compatibility is established 
through the relation between $\Gamma_{SM}$ and $\hat\Gamma_{SM}$ discussed above,
and where the morphological object is planarized and compatible with the filtering by
morphosyntactic parameters of the language $\cL$. To keep track
explicitly of these compatibilities, we write elements of $\cM\cO^{pl,\cL}(\Gamma)$
in the form $((\alpha,B),(M,\pi))$ rather than just $(\alpha,M)$.

Consider the locus $\pi_\cS^{-1}(\cS\cO_{0,u})\subset \hat\Gamma_{SM} = \cS\cO_{0,u}\times \{ 1 \}$ 
as in \eqref{funcheads}. These are the synatctic heads that do not carry morphological features.
Let 
\begin{equation}\label{LexPart}
\cM\cO^{pl,\cL}_a(\Gamma):=\cM\cO^{pl,\cL}(\Gamma) \smallsetminus \pi_{SM}^{-1}(\pi_\cS^{-1}(\cS\cO_{0,u}))
\end{equation}
where 
$$ \pi_{SM}: \cM\cO^{pl,\cL}(\Gamma) \to \hat\Gamma_{SM} $$
is the first projection of the fibered product \eqref{MOfibprod}. 

We obtain in this way an extension of the map $f_{MV,\cL}$ of \eqref{fMVL} to a map as in \eqref{fSMV},
where a vocabulary item $v\in \cV\cI_\cL$ is mapped to an 
abstract lexical item, namely a pair $(\alpha_v,M_v)$ of a syntactic feature $\alpha_v\in \cS\cO_0$ 
and a compatible morphological structure $M_v$.  
\endproof

As previously observed, we can put what we call here an abstract lexical item in the form $(\alpha_v,M_v)$,
where there is only one syntax-vertex $v$ carrying the $\alpha_v$ label and the rest of the structure
$M_v$ is morphological, using the fact that, prior to Externalization, it is possible to move the
morphology-syntax boundary through the fusion/fission DM operations and always reduce to this
kind of representation. A more general treatment can be formulated that would replace the simple
pair $(\alpha_v,M_v)$ by a morphosyntactic object including lexical and functional syntactic heads
with the respecting morphological features. In terms of economy of the model description it is 
convenient to work with this presentation of abstract lexical items.

\begin{prop}\label{fSMVbij}
The map $f_{SMV,\cL}$ of \eqref{fSMV} is a bijection.
\end{prop}
 
\proof Suppose given a pair $(\alpha,B)\in \Gamma_{SM}$ where $\alpha\in \cS\cO_{0,a}$
is a morphologically active head,  with its syntactic feature compatible with the 
bundle $B$ of morphological features. Also suppose that $M \in \widetilde\cM\cO_\alpha$,
with root labelled by $B$, 
is $M=\eta(M,\pi)$ with $(M,\pi)\in \widetilde{\cM\cO}_{{\rm fin},\cL}$. Then
these data $((\alpha,B),(M,\pi))\in \cM\cO^{pl,\cL}(\Gamma)$ satisfy all the
requirements for word formation in the language $\cL$, for the abstract lexical item $(\alpha,M)$.
Thus, they define an associated vocabulary item $\fv=\fv((\alpha,B),(M,\pi))\in \cV\cI_\cL$. This
determines a map 
\begin{equation}\label{Vocmap}
{\rm Voc}_{\cL}  : \cM\cO^{pl,\cL}_a(\Gamma) \to \cV\cI_\cL\, , 
\end{equation}
with the property that $f_{SMV,\cL} \circ {\rm Voc}_{\cL}  = {\rm Voc}_{\cL}  \circ f_{SMV,\cL} ={\rm id}$.
\endproof

\begin{defn}\label{mapLex}{\rm
Define
\begin{equation}\label{Lex}
{\rm Lex}^\cL: \cV\cI_\cL \to \cS\cO_{0, a}=\cS\cO_0\smallsetminus \cS\cO_{0,u}  \, , \ \ \ \  {\rm Lex}^\cL: \fv \mapsto \alpha_{\fv} 
\end{equation}
for the first component of the map $f_{SMV,\cL}$ of \eqref{fSMV}, that extracts from
concrete language-specific vocabulary items $\fv$ the $\alpha_{\fv} \in \cS\cO_{0, a}$
in the associated abstract lexical item representation $(\alpha_{\fv}, M_{\fv})$.
}\end{defn}

In \cite{senturia_algebraic_2025}, we showed that morphosyntactic objects
 $T\in \cS\cM$ can be described as operadic insertion
 \begin{equation}\label{operadMS}
 T = \gamma_{\cS\cO,\cM\cO}(S; \{ M_\ell \}_{\ell\in L(S)} ) 
\end{equation} 
of (extended) morphological trees $M_\ell \in \widetilde{\cM\cO}$ at the leaves of 
a syntactic tree $S\in \cS\cO$, under the compatibility conditions 
$(\alpha_\ell, B_\ell)\in \Gamma_{SM}$ and $M_\ell \in \widetilde\cM\cO_{\alpha_\ell}$.

\begin{prop}\label{plOperadins}
The description \eqref{operadMS} of morphosyntactic trees lifts to a similar 
description
\begin{equation}\label{operadMSpl}
(T,\pi_T) = \gamma^{pl}_{\cS\cO,\cM\cO}((S,\pi_S); (M_1,\pi_1), \ldots, (M_n,\pi_n) ) 
\end{equation}
with $(S,\pi_S)\in \cS\cO^{pl,\cL}$ and $(M_i ,\pi_i) \in \widetilde{\cM\cO}^{pl,\cL}_{\alpha_i}$,
and the $M_i$ ordered according to the ordering of the leaves of $S$ in the planar embedding,
and with compatibility at the insertion points by 
$$((\alpha_\ell,B_\ell),(M_\ell,\pi_\ell))\in \cM\cO^{pl,\cL}_a(\Gamma)\, , $$
for all $\alpha_\ell \in \cS\cO_{0,a}$.
The leaves $\ell$ of $T$ with label 
$\alpha_\ell \in \cS\cO_{0,u}$, not accounted for by the matching rule $\cM\cO^{pl,\cL}_a(\Gamma)$,
receive an insertion of $M_\ell =1$ (the formal empty tree) and just retain the label $\alpha_\ell$.
\end{prop}

\proof This refines what we have already observed in Lemma~\ref{gammaSOMOLlem}. 
The operadic grafting of roots of morphological trees to leaves of syntactic trees,
which is performed for nonplanar trees in \eqref{operadMS} and in \cite{senturia_algebraic_2025}
can also be formulated for planar trees. Here the choice of planarization $\pi_\ell$ for the
morphological objects $M_\ell$ is dictated by the morphological and morphosyntactic
parameters of the language $\cL$ and the planar structure $\pi_S$ of the syntactic tree $S$
is dictated by the syntactic and morphosyntactic parameters of the language $\cL$, through
their separate process of filtering discussed in the previous sections of this paper. 
What we need to check to verify the statement is that
the planar structure of $T$ that is induced by inserting the planar $(M_\ell, \pi_\ell)$ to the
leaves of the planar tree is indeed the planar structure dictated by the morphosyntactic
parameters of $\cL$, but this is indeed the case since the filtering of morphosyntactic
objects by parameters of $\cL$ happens, in our model, precisely by separately filtering
the $M_\ell$ and the $S$ parts and constraining the correspondence as described
by $\cM\cO^{pl,\cL}_a(\Gamma)$.
\endproof

For syntactic objects, consider the map constructed as \eqref{upsMO} for their morphological  counterparts,
\begin{equation}\label{upsSO}
\eta_\cS: \cS\cO^{pl,\cL} \to \cS\cO \, .
\end{equation}
For $\cS\cO_n$ the set of syntactic objects $S$ with $n$ leaves, $\# L(S)=n$, let
$$ \cS\cO_n^{pl,\cL}:= \eta_\cS^{-1} (\cS\cO_n) \, . $$
There is a map
\begin{equation}\label{alphamap}
\underline{\alpha}:  \cS\cO_n^{pl,\cL} \to \cS\cO_0^n 
\end{equation}
that assigns to a syntactic tree $(T,\pi_T)\in \cS\cO_n^{pl,\cL}$ the string $(\alpha_1, \ldots, \alpha_n)$
of the lexical items and syntactic features at the leaves, listed according to the ordering
of the leaves of $T$ in the planar embedding $\pi_T$. 

Consider the map
\begin{equation}\label{MOGammaSO0}
\alpha_\Gamma: \cM\cO^{pl,\cL}(\Gamma) \to \cS\cO_0
\end{equation}
given by the composition $\alpha_\Gamma =\pi_0|_{ \hat\Gamma_{SM} } \circ \pi_\Gamma$, 
$$  \hat\Gamma_{SM} 
 \times_{\widetilde{\cM\cO}_{\rm fin}} \widetilde{\cM\cO}^{pl}_{{\rm fin},\cL} \stackrel{\pi_\Gamma}{\longrightarrow}
 \hat\Gamma_{SM}  \stackrel{\pi_0|_{\hat\Gamma_{SM}} }{\longrightarrow} \cS\cO_0 $$
 with $\pi_0|_{ \hat\Gamma_{SM} }$ the projection 
 $$ \pi_0: \cS\cO_0 \times \widetilde{\cM\cO}_{\rm fin} \to \cS\cO_0 $$
 restricted to $ \hat\Gamma_{SM}$. For each $n\geq 1$ we can form
 a fibered product
 \begin{equation}\label{MSnfibprod}
 \cM\cO^{pl,\cL}(\Gamma)^n \times_{\cS\cO_0^n} \cS\cO_n^{pl,\cL}
 \end{equation} 
with respect to the maps $\alpha_\Gamma^n$ and $\underline{\alpha}$.

\begin{prop}\label{VinsertProp}
The description \eqref{operadMSpl} of morphosyntactic trees $(T,\pi_T)\in \cM\cS^{pl,\cL}$
determines a bijection
\begin{equation}\label{MSfibprod}
\cM\cS^{pl,\cL} \cong 
\bigsqcup_{n\in \N} \cM\cO^{pl,\cL}(\Gamma)^n \times_{\cS\cO_0^n} \cS\cO_n^{pl,\cL} \, .
\end{equation}
The set $\cE(\cS\cO^{pl,\cL})$  of externalizaton-ready syntactic objects 
can be identified with the set
\begin{equation}\label{ESOL}
\cE(\cS\cO^{pl,\cL}) =\bigsqcup_n (\cV\cI_\cL^k  \times \cS\cO_{0,u}^{n-k})\times_{\cS\cO_0^n} \cS\cO_n^{pl,\cL} \, ,
\end{equation}
where $k$ is the number of the $n$ leaves of the syntactic tree that carry morphological feature bundles and $n-k$ the
number of those that do not. 
The set $\Sigma^\cL\subset {\rm Morph}_\cL^*$ of externalized $\cL$-sentences 
is the image of the set $\cE(\cS\cO^{pl,\cL})$ 
under the map
\begin{equation}\label{sentencesL}
\fs: \cE(\cS\cO^{pl,\cL}) \to {\rm Morph}_\cL^* \, , \ \ \  \fs = \mu_\cL \circ \pi_{a,\cL} \, , 
\end{equation}
where $\pi_{a,\cL}=\sqcup_n \pi_{a,\cL,n}$ with
\begin{equation}\label{pilex}
\pi_{a,\cL,n} : (\cV\cI_\cL^k  \times \cS\cO_{0,u}^{n-k})\times_{\cS\cO_0^n} \cS\cO_n^{pl,\cL}
\to \cV\cI_\cL^k \, ,
\end{equation}
\begin{equation}\label{muL}
\mu_\cL : \cV\cI_\cL^\star \to {\rm Morph}_\cL^* 
\end{equation}
extending the map $\mu_\cL$ of \eqref{stringVocDiag}
to a monoid homomorphism.
\end{prop}

\proof The externalizaton-ready syntactic objects $\cE(\cS\cO^{pl,\cL})$ are the syntactic
trees (planarized and filtered according to parameters of the language $\cL$),  
with actual vocabulary items in $\cV\cI_\cL$, in place of abstract lexical items, at
the leaves. We can equivalently view them as morphosyntactic trees in $\cM\cS^{pl,\cL}$,
where the morphological data $(M_\ell,\pi_\ell)$ at the leaves and the associated compatible
abstract lexical items $\alpha_\ell$ have been replaced by actual vocabulary items $v_\ell\in \cV\cI_\cL$,
seen as strings of morphemes through the compatible maps of \eqref{stringVocDiag}. 
Thus, the externalizaton-ready syntactic objects $\cE(\cS\cO^{pl,\cL})$ are the images of
the morphosyntactic trees in $\cM\cS^{pl,\cL}$, identified with the elements of the set 
\eqref{MSfibprod}, under the map that replaces the morphological factor $\cM\cO^{pl,\cL}(\Gamma)^n$
with the vocabulary insertion factor $\cV\cI_\cL^k$ (only at the $k\leq n$ lexical heads). 
At the heads where the morphological term in $\cM\cO^{pl,\cL}(\Gamma)^n$ is already trivial, 
one is just left with the syntactic feature in $\cS\cO_{0,u}$. Thus, the resulting set is again
a union of fibered products, but this time of the form \eqref{ESOL}. The externalization-ready
syntactic objects are externalized as sentences, namely strings of vocabulary items of the
language $\cL$, instantiated as a string of morphemes for phonological realization. 
The order in the string is the order of the elements of $\cV\cI_\cL^k$ (the $n-k$ functional heads
are not externalized) given by the ordering induced by the planar structure of the 
externalizaton-ready tree in $\cE(\cS\cO^{pl,\cL})$.
\endproof 

\begin{cor}\label{gammainsert}
One can also describe the set $\cE(\cS\cO^{pl,\cL})$  of externalizaton-ready syntactic objects 
directly as a matching of syntactic objects to vocabulary items induced by the operadic 
insertion $\gamma_{\cS\cO,\cM\cO}$ through the commutative diagram
$$ \xymatrix{
\cE(\cS\cO^{pl,\cL})_n & \cM\cS_n^{pl,\cL} \ar[l]_{\pi_{a, \cL} \times {\rm id}} \ar[r]^\eta  & \cM\cS_n \\
\cS\cO^{pl,\cL}_n \times (\cV\cI^k \times \{ 1 \}^{n-k})
\ar[u]^{\gamma^{\cE,\cL}_{\cS\cO,\cV\cI}}  &       \cS\cO^{pl,\cL}_n \times (\widetilde{\cM\cO}^{pl,\cL})^n
 \ar[l]^{{\rm id}\times {\rm Voc}_{\cL}^k \times {\rm id}^{n-k}} \ar[u]_{\gamma^{pl,\cL}_{\cS\cO,\cM\cO}} \ar[r]_{\quad\eta} 
 & \cS\cO_n \times \widetilde\cM\cO^n 
 \ar[u]_{\gamma_{\cS\cO,\cM\cO} }
 } $$
\end{cor}

\proof The map $\gamma^{pl,\cL}_{\cS\cO,\cM\cO}$ is the refinement (taking into account
the selection of planar structure in the parametric-filtering) of the map $\gamma^\cL_{cS\cO,\cM\cO}$
constructed in Lemma~\ref{gammaSOMOLlem}. The maps $\eta$, ${\rm Voc}_{\cL}  $, $\pi_{a,\cL}$,
are as previously defined in this section. The commutativity of the right-part of the diagram follows
directly from the definition of $\gamma^{pl,\cL}_{\cS\cO,\cM\cO}$, while in the left-side
$\gamma^{\cE,\cL}_{\cS\cO,\cV\cI}$ is defined by the diagram, meaning that it is the map, if one exists,
that makes the diagram commutes. Such map does indeed exist, because the map ${\rm Voc}_{\cL}  $
can be inverted by $f_{SMV,\cL}$, so that 
$$ \gamma^{\cE,\cL}_{\cS\cO,\cV\cI}=   (\pi_{a,\cL}\times {\rm id})  \circ \gamma^{pl,\cL}_{\cS\cO,\cM\cO}
\circ ({\rm id}\times f_{SMV,\cL}^k \times {\rm id}^{n-k})\, . $$
\endproof

The result of Proposiiton~\ref{gammainsert} means that the externalization-ready (planar) trees $T$ in 
$\cE(\cS\cO^{pl,\cL})$ can be described as assembled
$$ T=\gamma^{\cE,\cL}_{\cS\cO,\cV\cI}(S; \underbrace{v_1,\ldots, v_k}_{\text{heads in } \cS\cO_{0,a}}; 
\underbrace{1, \ldots, 1}_{\text{heads in } \cS\cO_{0,u}}) $$
through the insertion map $\gamma^{\cE,\cL}_{\cS\cO,\cV\cI}$
of a syntactic tree $S$ and $k$ vocabulary items $v_\ell$ at the leaves marked by 
lexical $\alpha_\ell\in \cS\cO_0$. The leaves marked by functional $\alpha\in \cS\cO_{0,u}$
retain only the label $\alpha_\ell$ (which is not externalized, as discussed in Proposition~\ref{VinsertProp}),
as the contribution of the formal empty tree $1$ does not add any vocabulary item there.

The map $\gamma^{\cE,\cL}_{\cS\cO,\cV\cI}$ is what one would usually refers to as {\em vocabulary insertion}.

 \subsection*{Acknowledgment} This work was supported by NSF grants DMS-2506176, DMS-2104330, 
 by Caltech's Center of Evolutionary Science, and by Caltech's T\&C Chen Center for Systems Neuroscience.

 \bigskip
 \bigskip
 
\newpage

\begin{thebibliography}{99}

\bibitem{aouchiche_distance_2014}
Aouchiche, M. and Hansen, P. (2014).
\newblock Distance spectra of graphs: {A} survey.
\newblock {\em Linear algebra and its applications}, 458:301--386.
\newblock Publisher: Elsevier.

\bibitem{Baker} Baker, M. (1985) {\em The Mirror Principle and Morphosyntactic Explanation},
Linguistic Inquiry, Vol.16, N.3, 373--415. 

\bibitem{ceolin_2021}
A. Ceolin, C. Guardiano, G. Longobardi, M. A. Irimia, L. Bortolussi, and A. Sgarro, 
{\em At the boundaries of syntactic pre-history}, Phil. Trans. Roy. Soc. B 376, 20200197 (2021).

\bibitem{chung_spectralgraph_1997}
Chung, F. (1997).
\newblock {\em Spectral {Graph} {Theory}}.
\newblock American Mathematical Society.

\bibitem{KColl} Collins, K.L. (1993)
\newblock Factoring distance matrix polynomials,
\newblock Discrete Math. 122 (1993), no. 1-3, 103–112.


\bibitem{crisma_what_2025}
Crisma, P., Fabbris, G., Longobardi, G., and Guardiano, C. (2025).
\newblock What are your values? {Default} and asymmetry in parameter states.
\newblock {\em Journal of Historical Syntax}, 9(2-10):1--26.

\bibitem{damnjanovic_assigned_2022}
Damnjanović, I. (2022).
\newblock Assigned rational functions of a rooted tree.

\bibitem{fodor_setting_2001}
Fodor, J.~D. (2001).
\newblock Setting syntactic parameters.
\newblock In Baltin, M. and Collins, C., editors, {\em The {Handbook} of
  {Contemporary} {Syntactic} {Theory}}. Blackwell.

\bibitem{frederickamatsen_ubiquity_2011}
FrederickA.Matsen, I.~V. and Evans, S.~N. (2011).
\newblock Ubiquity of synonymity: almost all large binary trees are not
  uniquely identified by their spectra or their immanantal polynomials.
\newblock {\em Algorithms for Molecular Biology : AMB}, 7:14 -- 14.

\bibitem{godsil_algebraicgraph_2001}
Godsil, C. and Royle, G. (2001).
\newblock {\em Algebraic {Graph} {Theory}}, volume 207 of {\em Graduate {Texts}
  in {Mathematics}}.
\newblock Springer.

\bibitem{graham_distance_1978}
Graham, R.~L. and Lovász, L. (1978).
\newblock Distance matrix polynomials of trees.
\newblock {\em Advances in Mathematics}, 29(1):60--88.
\newblock Elsevier.

\bibitem{graham_pollack_1971} 
R. L. Graham and H. 0 . Pollak (1971).
On the addressing problem for loop switching. Bell System Tech. J . 50 (1971) 2495--2519.

\bibitem{GuaLongo} Guardiano, C.,  Longobardi, G. (2005) {\em Parametric Comparison and Language Taxonomy}, 
in ``Grammaticalization and Parametric Variation". Oxford University Press, pp.~149--174.

\bibitem{KrizMay} Igor Kriz and J. Peter May. {\em Operads, Algebras, Modules and Motives}, Ast\'erisque 
No. 233. Soci\'et\'e Math\'ematique de France, 1995.

\bibitem{Longo2001} Giuseppe Longobardi, {\em Formal Syntax, Diachronic Minimalism, and Etymology: The History of French, Chez}, Linguistic Inquiry (2001) 32 (2): 275--302.

\bibitem{Longo2003} Giuseppe Longobardi, {\em Methods in parametric linguistics and cognitive history}, 
Linguistic Variation Yearbook, Vol.~3 (2003) N.~1, 101--138. 

\bibitem{LongoGua} Longobardi, G., Guardiano, C. (2009) {\em Evidence for syntax as a signal of historical relatedness}. Lingua 119, 1679--1706. 

\bibitem{longo_treves}
Giuseppe Longobardi, Alessandro Treves, {\em Grammatical Parameters from a Gene-like Code to Self-Organizing Attractors: a research program}, preprint, 2024.

\bibitem{marcolli_mechanism_2024} Marcolli, M. (2024).
\newblock The {Mechanism} of {Externalization}, 
\newblock talk at the workshop
``Mathematical Models of Generative Linguistics", Merkin Center, Caltech, June 2024.

\bibitem{marcolli_mathematical_2024}
Marcolli, M., Chomsky, N., and Berwick, R.~C. (2025).
\newblock Mathematical {Structure} of {Syntactic} {Merge}: {An} {Algebraic}
  {Model} for {Generative} {Linguistics}, 
  \newblock MIT Press, 2025.
  
  \bibitem{marcolli_hypermagmas_2025}
Marcolli, M., Huijbregts, R., and Larson, R.~K. (2025).
\newblock Hypermagmas and colored operads: heads, phases, and theta roles, 
\newblock  arXiv:2507.06393

\bibitem{marcolli_theta_2025}
Marcolli, M. and Larson, R.~K. (2025).
\newblock Theta {Theory}: operads and coloring, 
\newblock arXiv:2503.06091.

\bibitem{MarXiao} M.~Marcolli, E.~Xiao, {\em Hochschild Cocycle and Universality of Merge}, arXiv:2611.20305.

\bibitem{MLHB} Marcolli, M.,Larson, R.~K., Huijbregts, R., Berwick, R.~C., {\em No tampering condition
in generative linguistics and combinatorial decompositions}, in preparation

\bibitem{marcolli-huijbregts_berwick} Marcolli, M., Huijbregts, R., Berwick, R.~C. 
\newblock {\em Modeling Externalization},
\newblock in preparation 

\bibitem{marcolli_syntactic_2016}
Marcolli, M. (2016).
\newblock {\em Syntactic parameters and a coding theory perspective on entropy and
  complexity of language families}.
\newblock {\em Entropy}, 18(4):110.

\bibitem{mckay_spectral_1977}
McKay, B. (1977).
\newblock {\em On the spectral characterisation of trees}.
\newblock {\em Ars Combin}, 3:219--232.

\bibitem{park_prevalence_2017}
Park, J.~J., Boettcher, R., Zhao, A., Mun, A., Yuh, K., Kumar, V., and
  Marcolli, M. (2017).
\newblock {\em Prevalence and recoverability of syntactic parameters in sparse
  distributed memories}.
\newblock In Geometric Science of Information: Third International
  Conference, (GSI 2017), Paris, November 7--9, 2017,
  Proceedings 3, pages 265--272. Springer.

\bibitem{port_karidi_marcolli-2022}
Port, Alexander; Karidi, Taelin; Marcolli, Matilde (2022) 
{\em Topological analysis of syntactic structures}. 
Math. Comput. Sci. 16, no. 1, Paper No. 2, 68 pp.

\bibitem{roberts_parameter_2019}
I.~Roberts, {\em Parameter Hierarchies and Universal Grammar}, Oxford
University Press, 2019.

\bibitem{senturia_spectra_2022}
Senturia, I. (2022).
\newblock On the {Spectra} of {Syntactic} {Structures}.

\bibitem{senturia_algebraic_2025}
Senturia, I. and Marcolli, M. (2025).
\newblock The {Algebraic} {Structure} of {Morphosyntax}.
\newblock arXiv:2507.00244.

\bibitem{SM26} 
Senturia, I. and Marcolli, M. (2025).
\newblock A new algebraically-motivated characterization of morphosyntax.
\newblock in preparation.

\bibitem{shu_syntactic_2017}
Shu, K. and Marcolli, M. (2017).
\newblock {\em Syntactic structures and code parameters}.
\newblock Mathematics in Computer Science, 11:79--90.
\newblock Publisher: Springer.

\bibitem{shu_phylogenetics_2017}
Shu, K., Ortegaray, A., Berwick, R., and Marcolli, M. (2017).
\newblock {\em Phylogenetics of {Indo}-{European} language families via an
  algebro-geometric analysis of their syntactic structures}.
\newblock Math. Comput. Sci. 15 (2021), no. 4, 803--857.

\bibitem{spielman_sagt_2019}
Spielman, D. (2019).
\newblock Spectral and {Algebraic} {Graph} {Theory} [{Forthcoming}].
\newblock Manuscript.

\end{thebibliography}

\end{document}